\documentclass{article}

\PassOptionsToPackage{numbers,square,sort&compress}{natbib}

\usepackage[main, final]{neurips_2026}

\usepackage[utf8]{inputenc} 
\usepackage[T1]{fontenc}    
\usepackage{hyperref}       
\usepackage{url}            
\usepackage{booktabs}       
\usepackage{amsfonts}       
\usepackage{nicefrac}       
\usepackage{microtype}      
\usepackage[table]{xcolor}
\usepackage{xcolor}
\usepackage{graphicx}       
\usepackage{subcaption}     
\usepackage{multirow}       
\usepackage{amsmath}        
\usepackage{float}          
\usepackage{bm}             
\usepackage[capitalize,noabbrev]{cleveref}
\usepackage{wrapfig}        
\usepackage{algorithmic}    

\newcommand{\algcomment}[1]{\hfill {\footnotesize\itshape #1}}
\usepackage{algorithm}
\usepackage{tikz}
\usetikzlibrary{calc}
\usepackage{enumitem}
\usepackage{amssymb}
\usepackage{makecell}
\usepackage{bbding}

\definecolor{cyanblue}{RGB}{5, 184, 196}   
\definecolor{softblue}{RGB}{74, 144, 226}   
\definecolor{pired}{RGB}{245, 94, 102}      
\definecolor{myroyalblue}{RGB}{112,158,250}   
\definecolor{royalgreen}{RGB}{95, 199, 147} 
\title{Trustworthy and Efficient \\ Map-Free LiDAR Localization via\\ Scan-Pose Alignment and Flow-Matching}

\author{%
Haoze Chang$^{1,2}$\hspace{4mm}
Dunqiang Liu$^{1,2}$\hspace{4mm}
Minghang Zhu$^{1,2}$\hspace{4mm}
Wen Li$^{3}$\hspace{4mm}\\
\textbf{Sheng Ao}$^{1,2}$\hspace{4mm}
\textbf{Siqi Shen}$^{1,2}$\hspace{4mm}
\textbf{Chenglu Wen}$^{1,2}$\hspace{4mm}
\textbf{Cheng Wang}$^{1,2}$\thanks{Corresponding author.}\\
$^1$ Fujian Key Laboratory of Urban Intelligent Sensing and Computing, \\
Xiamen University, Xiamen, China.\\
$^2$ Key Laboratory of Multimedia Trusted Perception and Efficient Computing, \\
Ministry of Education of China, Xiamen University, Xiamen, China.\\
$^3$ School of Engineering Mathematics and Technology, University of Bristol\\
hzchang@stu.xmu.edu.cn\phantom{10}cwang@xmu.edu.cn
}

\begin{document}

\maketitle

\begin{abstract}
  Reliable map-free LiDAR relocalization requires not only accurate and efficient pose estimation but also trustworthy confidence estimation for detecting localization failures. However, estimating reliability to ensure trustworthy LiDAR relocalization remains largely unexplored. Also, existing LiDAR pose regression methods suffer from accuracy and efficiency trade-off. To address these limitations, we propose \textbf{SPAR } for confidence estimation and \textbf{VeLoc} for efficient pose regression. \textbf{SPAR} is a localization-method agnostic confidence estimator that reformulates localization reliability as scan-pose alignment. Given a query scan and a predicted pose, SPAR measures their compatibility in a learned embedding space and explicitly optimizes confidence scores to correlate scan with pose. \textbf{VeLoc} is proposed as an efficient and accurate pose regressor based on flow-matching for efficient pose refinement. Experiments on the Oxford and NCLT datasets demonstrate that the proposed framework achieves a favorable balance between efficiency and accuracy for LiDAR relocalization while enabling reliable localization failure detection across different localization backbones. The code is available at \mbox{\url{https://github.com/HaozeChang/VeLoc-SPAR}}.
\end{abstract}

\section{Introduction}
\label{sec:intro}

\begin{figure}[htbp] 
    \centering 
    \includegraphics[width=0.48\linewidth]{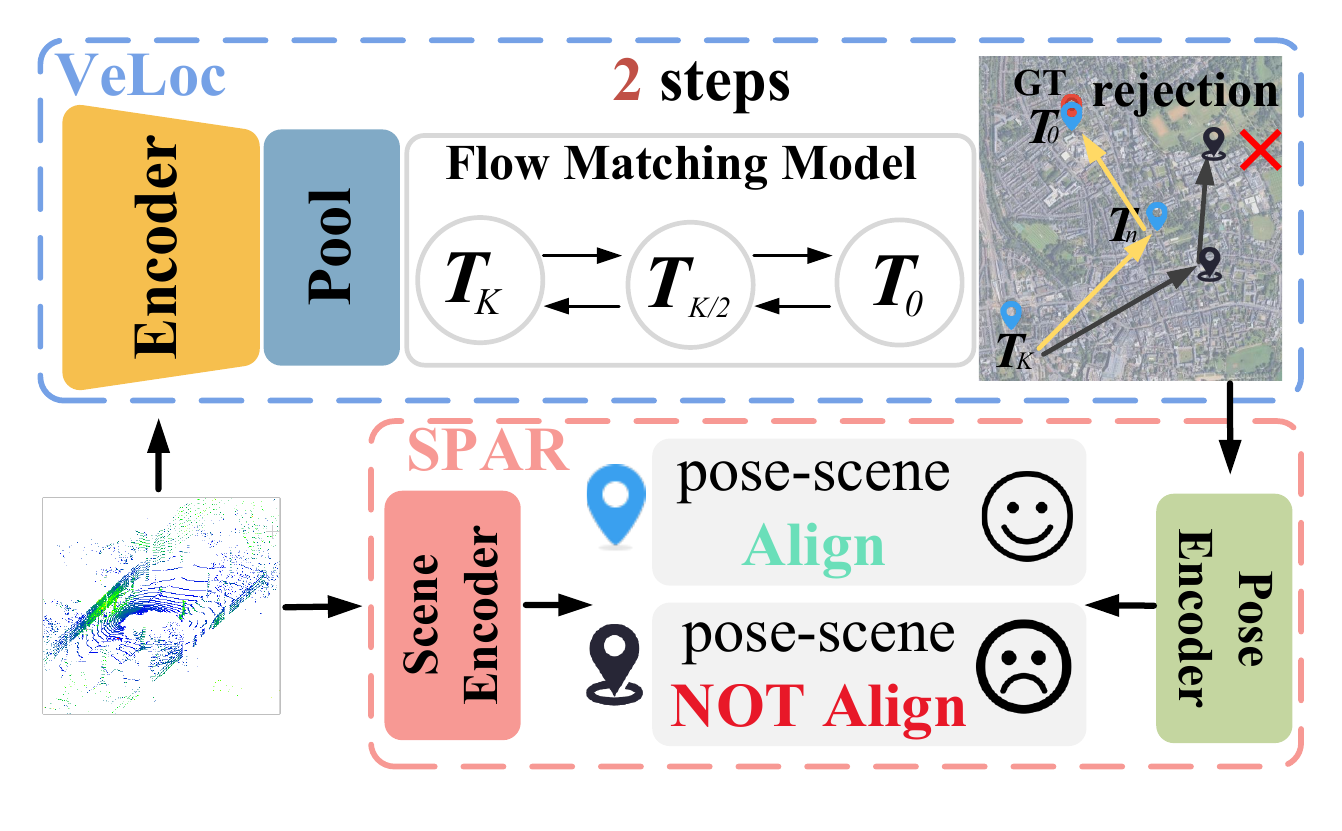}
    \vskip -0.13in
    \caption{\textbf{Model overview.} 
    Our method \textcolor[RGB]{34, 139, 34}{\textbf{VeLoc}} achieves competitive performance compared to the SOTA baselines with faster speed. Also, our \textcolor[RGB]{239, 117, 117}{\textbf{SPAR}} module effectively rejects outliers.}
    \label{fig:teaser}
\end{figure}

LiDAR relocalization, defined as estimating 6-DoF pose from a LiDAR scan, is crucial for computer vision and robotics tasks \cite{zhao2025survey,guo2020deep,spinnet,spinnet-tpami,buffer}. 
Existing approaches can be categorized into map-based retrieval methods and map-free implicit methods \cite{chalvatzaras2022survey}. 
Map-based methods maintain a scan database for retrieval \cite{uy2018pointnetvlad} and result in burdensome map maintenance and storage overheads \cite{komorowski2021minkloc3d}.
Consequently, implicit localization methods, which can be categorized into SCR \cite{li2023sgloc,leader} and APR \cite{yu2022lidar}, are increasingly preferred \cite{yin2024survey}. 

Despite SCR achieving higher precision via correspondence estimation and RANSAC \cite{yang2025raloc}, it suffers from lower computational efficiency. 
Conversely, APR directly regresses poses, offering a simpler inference pipeline, lower runtime overhead, and better compatibility with other end-to-end tasks.
However, current methods suffer from two limitations as follows.

First, current methods largely lack trustworthy evaluation of the reliability of pose predictions.
We analyze the error distribution of leading methods like \cite{li2023sgloc} and find out that pose estimations are highly accurate 95\% of the time with errors under 4.8 meters. 
However, in the worst 1\% of cases, the error drastically rises to over 11 meters, causing catastrophic deviations.
Prior works mainly evaluate performance via average errors and lack such analysis.
Such metrics inherently mask the rare but severe failures that are critical to safe autonomy. 
This issue necessitates an efficient uncertainty estimation method for outlier rejection.
However, current uncertainty estimation approaches suffer from practical limitations including theoretical fragility and high computational costs \cite{Wiles_2021_CVPR,zangeneh2024conditional,mena2021survey}. 
Thus, how to design a localization-method agnostic confidence estimation method that can effectively reject outliers within only one forward pass becomes an important question.

\begin{wraptable}{r}{0.55\columnwidth}
    \centering
    \scriptsize
    \renewcommand{\arraystretch}{0.88}
    \setlength{\tabcolsep}{2pt}
    \caption{\textbf{Accuracy-efficiency trade-off analysis.} 
    We compare both APR and SCR methods on NCLT dataset.}
    \label{tab:validating_iteration}
    \resizebox{\linewidth}{!}{
    \begin{tabular}{>{\centering\arraybackslash}m{2.4cm} c c c c}
    \toprule
    \textbf{Methods} & \textbf{Type} & \textbf{Trans. [m]} & \textbf{Rot. [$^{\circ}$]} & \textbf{Latency [ms]} \\
    \midrule

    \textbf{DiffLoc}\cite{li2024diffloc}
    & APR
    & \cellcolor{royalgreen!50}{\makebox[1em][c]{\textcolor{green!50!black}{\CheckmarkBold}}\textbf{1.19}}
    & \cellcolor{royalgreen!50}{\makebox[1em][c]{\textcolor{green!50!black}{\CheckmarkBold}}\textbf{2.31}}
    & \cellcolor{royalgreen!25}{\makebox[1em][c]{\textcolor{red!70!black}{\XSolidBold}}\textbf{34.29}} \\

    \textbf{DiffLoc(2-steps)}\cite{li2024diffloc}
    & APR
    & \cellcolor{royalgreen!5}{\makebox[1em][c]{\textcolor{red!70!black}{\XSolidBold}}\textbf{8.68}}
    & \cellcolor{royalgreen!5}{\makebox[1em][c]{\textcolor{red!70!black}{\XSolidBold}}\textbf{7.00}}
    & \cellcolor{royalgreen!50}{\makebox[1em][c]{\textcolor{green!50!black}{\CheckmarkBold}}\textbf{9.44}} \\

    \textbf{SGLoc}\cite{li2023sgloc}
    & SCR
    & \cellcolor{royalgreen!25}{\makebox[1em][c]{\textcolor{green!50!black}{\CheckmarkBold}}\textbf{1.83}}
    & \cellcolor{royalgreen!25}{\makebox[1em][c]{\textcolor{red!70!black}{\XSolidBold}}\textbf{3.54}}
    & \cellcolor{royalgreen!5}{\makebox[1em][c]{\textcolor{red!70!black}{\XSolidBold}}\textbf{62.33}} \\
    \bottomrule
    \end{tabular}
    }
\end{wraptable}

Second, current methods fall short of achieving a favorable balance between accuracy and efficiency.
As shown in \cref{tab:validating_iteration}, although DiffLoc and SGLoc achieve impressive accuracy, they suffer from slow inference speed. 
In contrast, restricting DiffLoc to two steps causes a dramatic performance drop, indicating that diffusion strongly relies on multi-step denoising, which inevitably weakens the efficiency advantage of APR. 
These observations motivate us to seek a few-step formulation that retains the benefit of refinement for accuracy while preserving a compact and efficient inference pipeline.

Based on the observations above, we fully analyze the current localization and uncertainty estimation pipelines.
For uncertainty estimation, inspired by VLM \cite{wu2025symmetrical,wang2025dynamic}, which explicitly learn a joint embedding space to measure cross-modal compatibility via symmetric contrastive learning, we reformulate confidence estimation as measuring the compatibility between the query scan and the predicted pose in a learned embedding space. 
Unlike heuristic methods that derive uncertainty without direct supervision or stochastic sampling from empirical statistics, our formulation yields an uncertainty estimation that is grounded in scan-pose correspondence.
For efficiency and accuracy trade-off, we formulate iterative refinement in relocalization as progressively modifying the current pose estimate by modeling how the pose should gradually update toward its next state. 
The resulting accuracy-efficiency imbalance motivates us to model a few-step velocity field that better balances them. 
We therefore formulate iterative refinement as learning a conditional velocity field along a straight correction path, which aligns naturally with flow-matching.

In this paper, we propose SPAR, a plug-and-play uncertainty estimation module that enables robust failure detection, and VeLoc, a flow-matching-based APR framework that achieves efficient and accurate LiDAR relocalization, as shown in \cref{fig:teaser}.
SPAR is designed as a dual-stream architecture with a queue of poses for negative samples.
A sparse voxel-based GeoNet extracts geometric scan features, while multi-scale RFF encoders map poses into high-dimensional embeddings.
Additionally, a novel compound loss and a coarse-to-fine strategy are designed for scan-pose alignment and score-error correlation.
Furthermore, we propose VeLoc, introducing flow-matching into the pose regression. 
The input scan is projected into range images and processed using a ViT with DINO weights. 
Subsequently, a static-object-aware pool module (SOAP) \cite{li2024diffloc}is deployed for moving objects removal.
The contributions of our work are summarized as follows:
\begin{itemize}[itemsep=0.1in, topsep=0pt, parsep=0pt]
    \item First, we propose SPAR, a post-processing module based on embedding alignment to estimate the localization uncertainty. Our approach serves as a localization-method agnostic module that can effectively reject outliers after trained on relocalization scenes. 

    \item Second, we propose VeLoc, a conditional flow-matching-based APR framework, which achieves competitive localization accuracy while reducing the localization inference latency by $3\times$ compared to the SOTA baselines.

    \item Third, we design a novel compound loss and a coarse-to-fine strategy tailored for scan-pose alignment. Experiments demonstrate that our design enforces a strong negative correlation between confidence scores and localization errors.
\end{itemize}

\section{Related Work}
\label{sec:relawork}

\subsection{Absolute Pose Regression and Generative Refinement}
APR directly regresses the 6-DoF pose from the input in an end-to-end manner \cite{posenet}. 
Beyond \cite{posenet} for image localization, some image localization works focus on estimating the uncertainty of the regression results\cite{huang2019prior,zangeneh2024conditional,zangeneh2025quantifying,kendall2016modelling} simultaneously.
Based on \cite{posenet}, PointLoc \cite{pointloc} extends the pipeline to point clouds, employing a PointNet-style backbone\cite{qi2017pointnet++} to handle unstructured data. 
Beyond PointLoc, various works have been proposed to improve regression accuracy \cite{pointloc,dfnet,moreau2022lens,wang2023robustloc,wang2020atloc,yu2023nidaloc,yu2022lidar,wang2023hypliloc}.
Subsequent approaches enhance pose regression by incorporating auxiliary mechanisms, such as feature fusion \cite{wang2023hypliloc}, neuro-inspired memory \cite{yu2023nidaloc}, and spatio-temporal constraints \cite{yu2022stcloc}.
Meanwhile, LiDAR-based odometry such as \cite{li2019net,wang2021pwclo,liu2023regformer} also shares a similar regression pipeline and thus provides helpful insights for APR.
Recently, generative models have been explored as refinement mechanisms for regression tasks. 
Diffusion model was initially proposed as a powerful generative model \cite{sohl2015deep, ho2020denoising,song2019generative, dhariwal2021diffusion}. 
Grounded in Langevin dynamics, diffusion model effectively mitigates the training instability in GANs\cite{arjovsky2017towards}. 
Recent works explore leveraging diffusion models as regressors for discriminative tasks \cite{baranchuk2021label, chen2023diffusiondet}.
However, the inherent multiple denoising steps lead to slow inference speed\cite{songdenoising, salimansprogressive}. 
To address this bottleneck, flow-matching models\cite{lipmanflow, liuflow} have emerged as a promising direction, enabling efficient inference by modeling velocity to construct straight-line trajectories \cite{lee2023minimizing,liu2023instaflow}.

\subsection{Uncertainty Estimation}
Uncertainty estimation has received increasing attention but remains largely underexplored in LiDAR-based relocalization. 
Existing image-based methods estimate uncertainty with auxiliary branches~\cite{Wiles_2021_CVPR,jiang2025centra} or predefined pose-error distributions~\cite{zangeneh2024conditional,zangeneh2025quantifying,chen2024leveraging}. 
Many of these estimates are empirically designed and lack strong theoretical grounding~\cite{mena2021survey}. 
Generic techniques such as Monte Carlo (MC) dropout and deep ensembles are impractical for deployment, as they require multiple forward passes, and ensembles further require training multiple models. 
In LiDAR-based relocalization, DiffLoc~\cite{li2024diffloc} first uses sample variance as an uncertainty metric. 
However, variance can be poorly calibrated under tightly clustered samples and requires multiple predictions at inference time. 
Another branch of work estimates reliability from retrieval confidence. 
For example, HR-APR~\cite{liu2024hr} uses the similarity score of the Top-1 retrieved result as an uncertainty indicator. 
This perspective suggests that uncertainty can be inferred from how well a query matches its reference representation. 
This naturally connects uncertainty estimation to contrastive learning, which has been widely used for cross-modal alignment~\cite{Sun_2024_CVPR,jing2024fineclip} and large-scale geolocalization~\cite{vivanco2023geoclip,Shatwell_2025_ICCV}. 
However, although conventional contrastive frameworks~\cite{chen2020simple,he2020momentum} excel at discrete discrimination, they are inherently ill-suited for continuous regression. 
To bridge this gap, recent advances in continuous contrastive learning~\cite{barbano2023contrastive,zha2023rank} exploit global ranking to learn representations tailored to regression tasks.

\section{Method}
\label{sec:method}

\subsection{SPAR Module}
\begin{figure}[htbp] 
    \centering 
    \includegraphics[width=\textwidth]{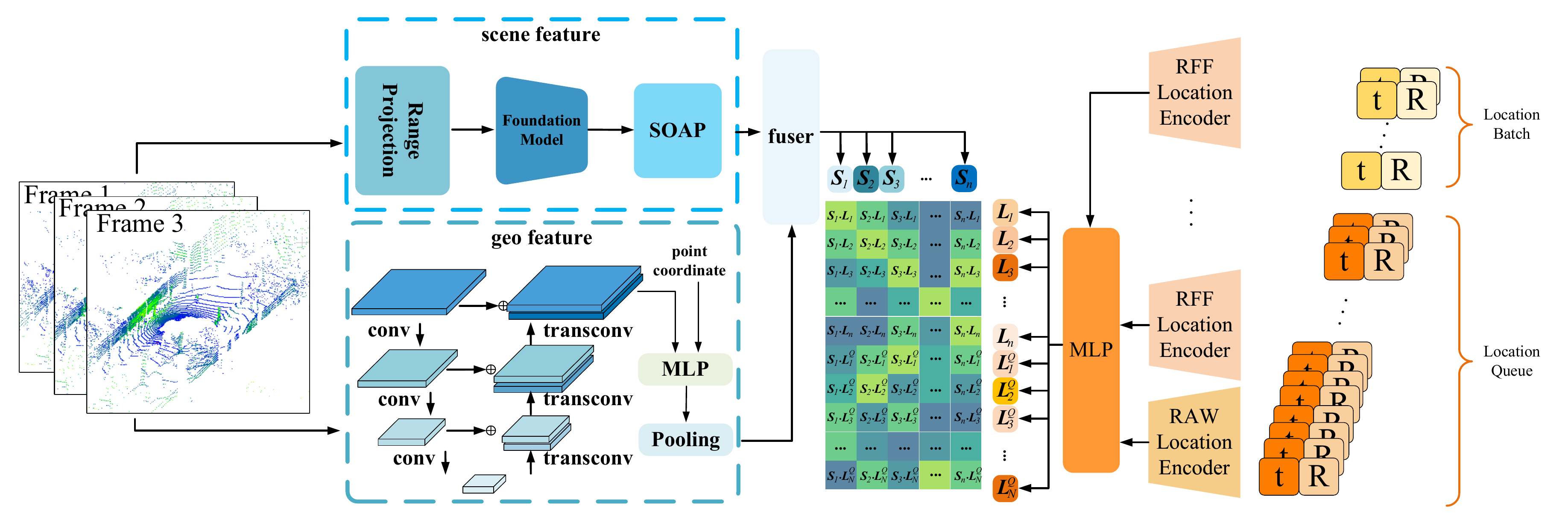} 
    \caption{
    \textbf{SPAR module overall architecture.}
    The framework adopts a dual-stream design.  
    \textcolor[RGB]{65, 105, 225}{The scan stream (blue)} extracts and fuses scene feature and sparse voxel-based geometric feature.
    \textcolor[RGB]{204, 85, 0}{The pose stream (orange)} encodes pose data using RFF and raw encoders.
    A pose memory queue stores past poses to expand the negative sample pool. 
    Per-point features are fused with normalized coordinates via an MLP, followed by global max pooling.
    }
    \label{fig:spar_overview}
\end{figure}

To estimate the reliability of estimated pose, we propose \textbf{SPAR} (\textbf{S}can-\textbf{P}ose \textbf{A}lignment \textbf{R}eliability Estimator) module, which is designed as a dual-stream architecture to extract features from scene and pose, respectively, with a queue of past poses to expand the negative sample pool. 
The schematic overview is illustrated in \cref{fig:spar_overview}.

\paragraph{Scan encoder.}
The scan encoder consists of a scene feature branch and a geometric feature branch. 
Relying solely on range images (scene feature branch) is insufficient for distinguishing spatially adjacent scans due to their limited granularity and highly similar appearance. 
To address this limitation, we introduce a lightweight sparse voxel-based network GeoNet (geometric feature branch) to extract robust structural representations from point cloud voxels. 
The GeoNet adopts a U-Net structure with skip connections to fuse deep and shallow geometric features. 
Furthermore, we adopt a coordinate-aware pooling module at the output to preserve geometric details.
Specifically, we explicitly inject the normalized coordinates $\mathbf{c} \in \mathbb{R}^3$ into the feature space before the final global pooling. 
This augmented tensor is then processed by an MLP to generate a position-aware feature embedding.
Finally, we employ a gated fusion module which generates a soft mask to integrate the semantic information from the scene branch and the structural information from the geometry branch. 

\paragraph{Pose encoder.}
We use MLP architecture as pose encoder and find that standard MLPs typically lack the ability to capture high-frequency variations between different poses \cite{tancik2020fourier}. 
To mitigate this limitation, we leverage Random Fourier Features (RFF) \cite{tancik2020fourier} to map the input poses into higher-dimensional embeddings. 
Specifically, our encoder consists of $N$ location capsules and a raw encoding capsule. 
For the $i$-th capsule, the input pose $\mathbf{p} \in \mathbb{R}^6$ is first mapped via Gaussian encoding with a specific frequency scale $\sigma$, followed by an MLP to extract parametric features. 
For $\sigma$, we employ a fixed interval schedule from $2^0$ to $2^{10}$ to ensure discrimination for both global and local pose differences. 
Simultaneously, the raw capsule directly processes the original coordinates to preserve linear information. 
Finally, all features are concatenated and fused via a projection head.
To learn a robust feature representation during training, a sufficiently large negative pool is a standard and essential component in contrastive learning~\cite{he2020momentum}. 
However, the number of in-batch negatives is inherently constrained by the batch size, which limits sample diversity during training. 
To address this issue, we employ a pose queue $\mathcal{Q}$ to store past samples as additional negatives. 
At each forward pass, the queued poses are concatenated with the current in-batch samples to enlarge the negative pool. 
After each iteration, the queue is updated in a first-in-first-out (FIFO) manner, where newly generated negative samples are enqueued while the oldest samples are dequeued.

\paragraph{Training Pipeline}
\label{sec:train_pipeline}
SPAR employs a coarse-to-fine training strategy as outlined in \cref{alg:training}.
For each training sample, $S_i$ denotes the LiDAR scan, $I_i$ its range image, and $P_i$ the ground-truth pose. 
For a candidate pose $P_{i,j}$, we define its geometric error as $e_{i,j}=\mathrm{ADD}(P_{i,j},P_i;S_i)$ evaluated in scaled coordinates.
In each phase, a contrastive loss and a rank loss are employed for embedding alignment and for enforcing a negative correlation between scores and errors, respectively.
We adopt an ADD-inspired formulation \cite{hinterstoisser2012model} to jointly account for rotational and translational discrepancies.
See Appendix \ref{app:training_setup} for more details.

In the coarse inter-scan stage, each batch contains $B$ samples with $T$ frames per sample. 
We freeze the range-image encoder and randomly select one frame from each sample. 
The selected poses, together with historical poses in a FIFO queue, form the candidate pool for scan-pose alignment. 
Random frame selection avoids populating the queue with densely spaced poses from consecutive frames.
In the fine intra-scan stage, we perturb the ground-truth pose for the last frame in each sample to generate hard negatives and fuse range-image and voxel features. 
InfoNCE aligns each scan with its ground-truth pose, while the ranking loss orders the perturbed candidates according to their ADD errors.

The $\mathcal{L}_{\text{infonce}}^{\text{inter}}$  \cite{radford2021learning,he2020momentum} is employed to align scan and pose embeddings in the first phase.
We design a novel loss $\mathcal{L}_{\text{rank}}^{\text{inter}}$ that can be formulated as $\mathcal{L}_{\text{rank}}^{\text{inter}} = 1 -  \rho(\mathbf{S}_i^-, \mathbf{T}_i^-)$
where $\rho(\cdot, \cdot)$ denotes the Pearson coefficient. 
$\mathbf{S}_i^-$ contains the similarity scores of in-batch negative candidates, and $\mathbf{T}_i^-$ contains their ADD-based affinities $\exp(-e_{i,j}^2/(2\sigma_{\mathrm{ADD}}^2))$, where $\sigma_{\mathrm{ADD}}$ is a bandwidth parameter. Queued poses are used only in the contrastive loss.
Crucially, we exclude the ground truth (GT) sample from the ranking loss calculation to mitigate optimization conflicts in both phases.
The second phase refines local discrimination by freezing low-frequency capsules and synthesizing noisy candidates.  
The $\mathcal{L}_{\text{infonce}}^{\text{intra}}$ can be formulated as:
\begin{equation}
\label{eq:ce}
\mathcal{L}_{\text{infonce}}^{\text{intra}} = - \frac{1}{B} \sum_{i=1}^{B} \log \frac{\exp(s(I_i, P_{i,0}))}{\sum_{k=0}^{K-1} \exp(s(I_i, P_{i,k}))},
\end{equation}
where $P_{i,0}=P_i$ is the ground-truth pose and $P_{i,k}$, $k=1,\ldots,K-1$, are perturbed candidates for the $i$-th scan.

Simultaneously, $\mathcal{L}_{\text{rank}}^{\text{intra}}$ imposes a pairwise ordering constraint as:
\begin{equation}
\label{eq:rerank}
\mathcal{L}_{\text{rank}}^{\text{intra}} = - \frac{1}{|\mathcal{K}|} \sum_{(j,k) \in \mathcal{K}} \log \sigma \left( s_{i,j} - s_{i,k} \right),
\end{equation}
where $\sigma(\cdot)$ is the sigmoid function. 
$\mathcal{K}$ contains ordered pairs of negative candidates $(j,k)$ satisfying $e_{i,k}-e_{i,j}>\tau$, with $\tau=0.05$.
$s_{i,j}$ represents the similarity score $s(I_i, P_{i,j})$.

\begin{algorithm}[ht]
\small
\caption{Training procedure for SPAR}
\label{alg:training}
\begin{algorithmic}[1]
    \STATE {\bfseries Input:} Pose $\mathbf{P}$, Scan $\mathbf{S}$ $\in$ Dataset $\mathcal{D}$, Range Image $\mathbf{I}$ of scan $\mathbf{S}$, Encoders $\Phi_{\text{loc}}, \Phi_{\text{img}}, \Phi_{\text{geo}}$, Queue $\mathcal{Q}$, Similarity matrix $\mathbf{Z}$, Relative point-wise error $\mathbf{E}$
    \IF{Stage == 'inter-scan'}
        \STATE {\bfseries Stage 1: inter-scan training.} \textbf{Freeze} $\Phi_{\text{img}}$ \algcomment{freeze the range image encoder}
        \FOR{each batch $(\mathbf{P}, \mathbf{S}, \mathbf{I}) \in \mathcal{D}$}
            \STATE Sample $t \sim \mathcal{U}[0, T-1]; \quad \mathbf{f}_{\text{img}} \leftarrow \Phi_{\text{img}}(\mathbf{I}_{t})$ \algcomment{randomly sample a frame}
            \STATE $\mathbf{P}_{\text{set}} \leftarrow [\mathbf{P}_{\text{t}}; \mathcal{Q}]$; \textbf{Update} $\mathcal{Q}$; \algcomment{enqueue current pose}
            \STATE $\mathbf{Z} \leftarrow \text{Sim}(\mathbf{f}_{\text{img}}, \Phi_{\text{loc}}(\mathbf{P}_{\text{set}}))$ \algcomment{compute similarity matrix}
            \STATE $\mathbf{Z}^{-},\mathbf{E}^{-} \leftarrow \text{InBatchNegatives}(\mathbf{Z},\mathbf{P}_{t},\mathbf{S}_{t})$ \algcomment{exclude GT and queued poses}
            \STATE $\mathcal{L} \leftarrow \mathcal{L}_{\text{InfoNCE}}(\mathbf{Z}) + \lambda \mathcal{L}_{\text{Rank}}(\mathbf{Z}^{-}, \mathbf{E}^{-})$; \textbf{Update} trainable SPAR parameters
        \ENDFOR
    \ELSE
        \STATE {\bfseries Stage 2: intra-scan training.} \textbf{Freeze} $\Phi_{\text{img}}$ and low-freq capsules in $\Phi_{\text{loc}}$ \algcomment{freeze low-freq components}
        \FOR{each batch $(\mathbf{P}, \mathbf{S}, \mathbf{I}) \in \mathcal{D}$}
            \STATE $\mathbf{P}_{\text{neg}} \sim \mathcal{N}(\mathbf{P}_{\text{gt}}, \sigma); $ \algcomment{Generate perturbed poses around GT}
            \STATE $\mathbf{f}_{\text{scan}} \leftarrow \text{Fuse}(\Phi_{\text{img}}(\mathbf{I}), \Phi_{\text{geo}}(\mathbf{S}))$ \algcomment{fuse scan-level features}
            \STATE $\mathbf{s} \leftarrow \text{Sim}(\mathbf{f}_{\text{scan}}, \Phi_{\text{loc}}([\mathbf{P}_{\text{gt}}; \mathbf{P}_{\text{neg}}])); \quad \mathbf{E}_{\text{neg}} \leftarrow \text{ADD}(\mathbf{P}_{\text{neg}})$ \algcomment{score perturbed poses}
            \STATE $\mathcal{L} \leftarrow \mathcal{L}_{\text{InfoNCE}}(\mathbf{s}) + \mathcal{L}_{\text{Rank}}(\mathbf{s},[\mathbf{0};\mathbf{E}_{\text{neg}}])$; \textbf{Update} unfrozen parameters \algcomment{ranking internally excludes GT}
        \ENDFOR
    \ENDIF
\end{algorithmic}
\end{algorithm}

\subsection{VeLoc}

\begin{figure}[htbp] 
    \centering 
    \includegraphics[width=\textwidth]{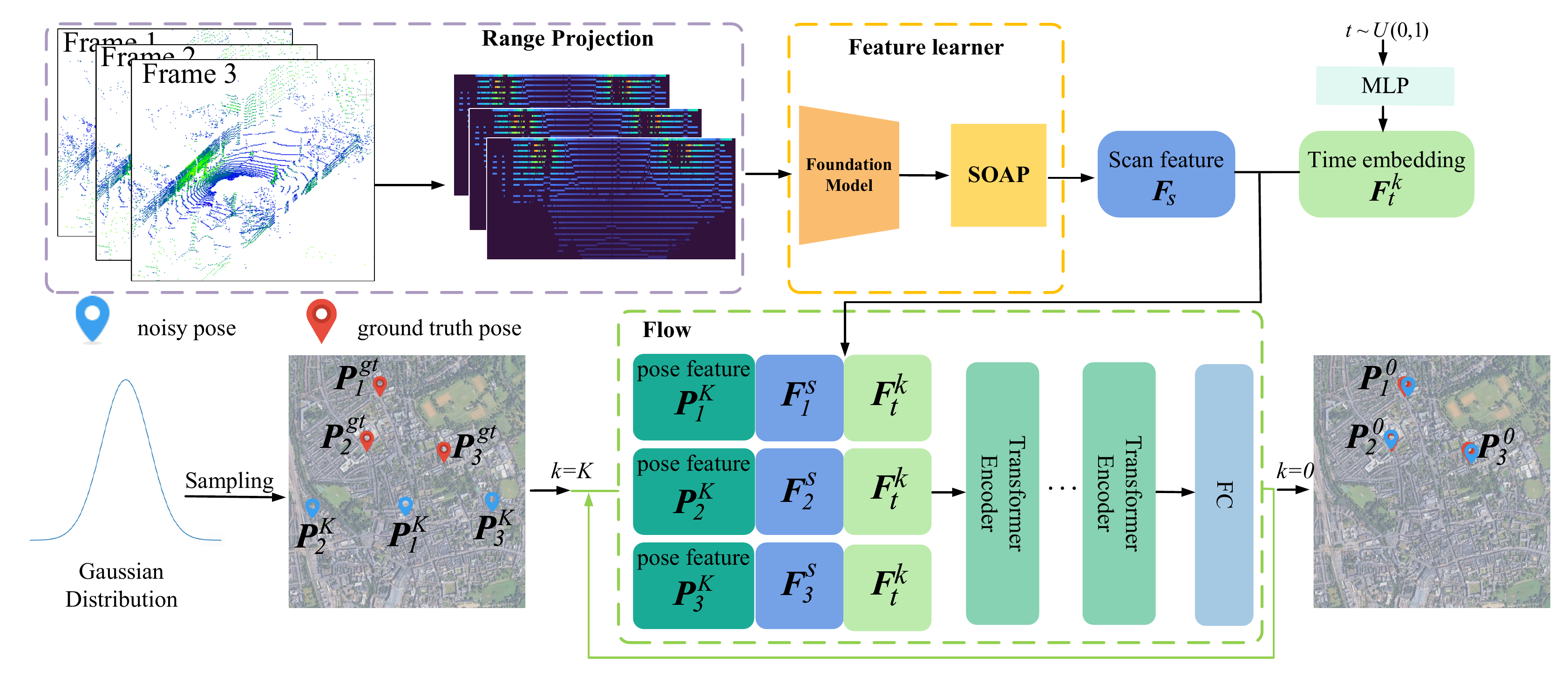} 
    \caption{
      \textbf{VeLoc overall architecture.}
      Input LiDAR frames are first projected into range images. 
      The \textcolor[RGB]{204, 85, 0}{feature learner} module comprises a foundation model and a SOAP module. 
      The pose regression task takes the scan features $\mathbf{F}_{i}^{\text{s}}$, a shared time embedding $\mathbf{F}_t^{\text{k}}$, and noisy poses $\mathbf{P}_{i}^{K}$ sampled from a Gaussian distribution as input. 
      A \textcolor[RGB]{34, 139, 34}{Transformer-based flow network} generates the final pose $\mathbf{P}^{0}_{i}$.}
    \label{fig:VeLoc_overview}
\end{figure}

To realize accurate and efficient localization, we propose VeLoc, following the paradigm of APR methods which consists of a feature learner and a pose regressor as illustrated in \cref{fig:VeLoc_overview}.

\paragraph{Feature representation.}
To leverage the structural regularity and computational efficiency of 2D-conv in unstructured point clouds, we project the point cloud $\mathcal{P} = \{(x_i, y_i, z_i)\}_{i=1}^N$ to range image grid of size $H \times W$.
We sort the candidates by range depth and retain the point with the minimum depth when multiple points are projected to the same pixel.
Then, we leverage the representation ability of foundation models trained on large-scale datasets following prior works \cite{li2024diffloc,oquab2023dinov2}. 
To bridge the domain gap between range and RGB images, we replace the embedding layer with convolution stem and feed the output to a ViT with DINO parameters. 
Finally, we incorporate the SOAP module in DiffLoc\cite{li2024diffloc} to suppress artifacts from moving objects\cite{tang2020searching}. 
We represent the pose as $y=[t,r]\in\mathbb{R}^6$, where $r$ is the axis-angle rotation obtained by applying the logarithm map to the quaternion. 
This avoids unit-norm constraints of quaternion and gimbal lock issues of Euler angles. 
Flow-matching is performed in the Euclidean $\mathbb{R}^6$ space without enforcing the $SO(3)$ geometry, providing an efficient approximation for autonomous driving scenarios.

\paragraph{flow-matching pose regressor.}
We formulate pose regression as a conditional flow-matching problem which constructs a deterministic optimal transport path from a standard Gaussian distribution $x_0 \sim \mathcal{N}(0, I)$ to the target pose $x_1$, which is defined as $x_t = (1-t)x_0 + t x_1$, parameterized by time $t \in [0, 1]$. 
This linear interpolation defines a straight-line velocity field and its time derivative corresponds to a constant velocity field derived as $u_t(x_{t}|x_{1},x_{0}) = \frac{d}{dt}x_t = x_1 - x_0$. 
The network $v_\theta$ is trained to regress the target velocity by minimizing the L1 loss 
\begin{equation}
\mathcal{L}_{\text{flow}} = \mathbb{E}_{t,x_0,x_1} \left[ \|v_\theta(x_t,t,c)-(x_1-x_0)\|_1 \right].
\end{equation}

where $c$ denotes the query scan embedding. 
During inference, given a query scan embedding $c$ and sampled noise $x_0$, the final pose $\hat{x}_1$ is recovered by numerically integrating the velocity field from $t=0$ to $t=1$.
In practice, we approximate this integral using numerical ordinary differential equation (ODE) solvers (e.g., Euler method\cite{li2025weak}) with discrete time steps.

\section{Experiments}
\label{sec:exp}
\subsection{Experiments Setup}
We conduct experiments on the NCLT\cite{carlevaris2016university} and Oxford \cite{barnes2020oxford} datasets. 
Our method is implemented with MinkowskiEngine\cite{choy20194d} and PyTorch.
Further training details are provided in the \cref{app:training_setup}.
\subsection{Localization Accuracy Comparison}

\begin{figure}[htbp]
    \centering
    \captionsetup[subfigure]{font=scriptsize, justification=centering, skip=1pt}

    \begin{subfigure}{0.24\textwidth}
        \centering
        \includegraphics[width=\textwidth]{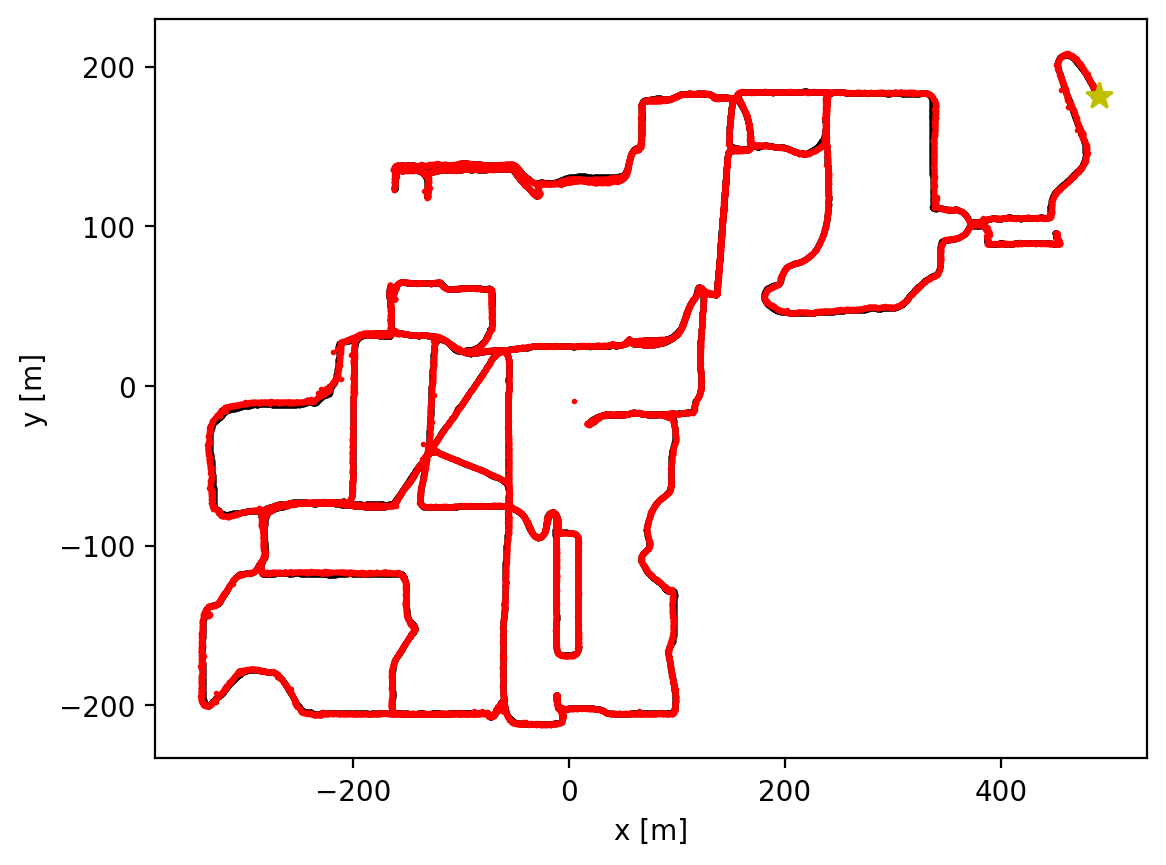}
        \caption{\textcolor{pired}{\textbf{Ours}}(\textcolor{pired}{\textbf{0.73}}/\textcolor{pired}{\textbf{2.12}}/\underline{\textbf{12.39}})}
    \end{subfigure}
    \hfill
    \begin{subfigure}{0.24\textwidth}
        \centering
        \includegraphics[width=\textwidth]{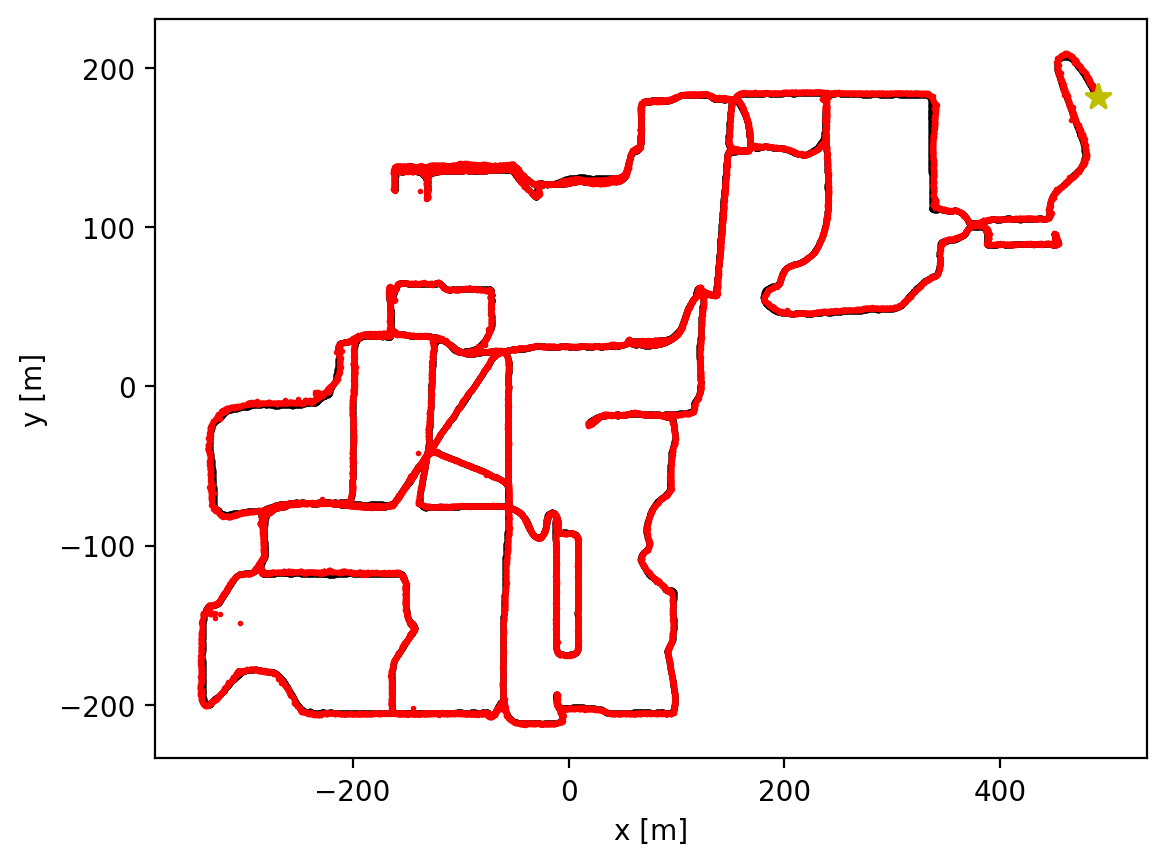}
        \caption{DiffLoc(\textcolor{softblue}{\textbf{0.92}}/\textcolor{softblue}{\textbf{2.14}}/\underline{34.29})}
    \end{subfigure}
    \hfill
    \begin{subfigure}{0.24\textwidth}
        \centering
        \includegraphics[width=\textwidth]{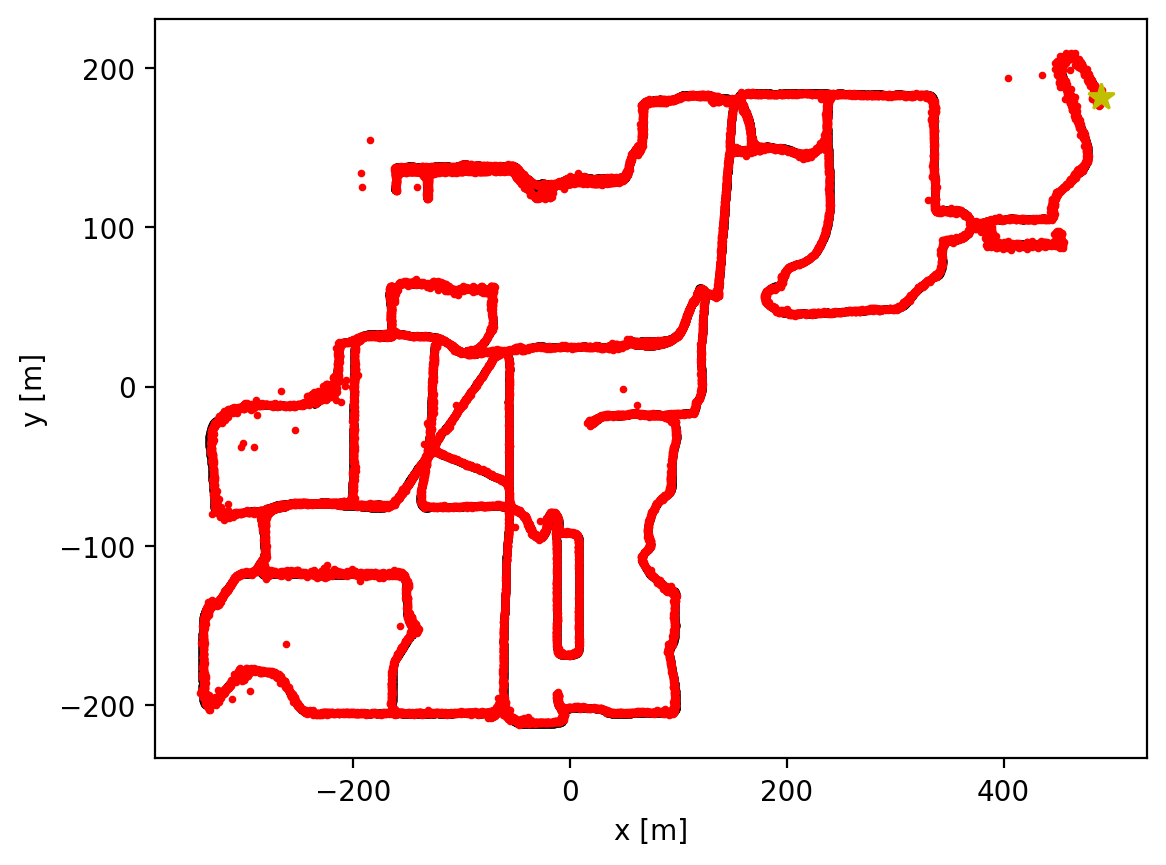}
        \caption{SGLoc(1.20/3.05/\underline{62.33})}
    \end{subfigure}
    \hfill
    \begin{subfigure}{0.24\textwidth}
        \centering
        \includegraphics[width=\textwidth]{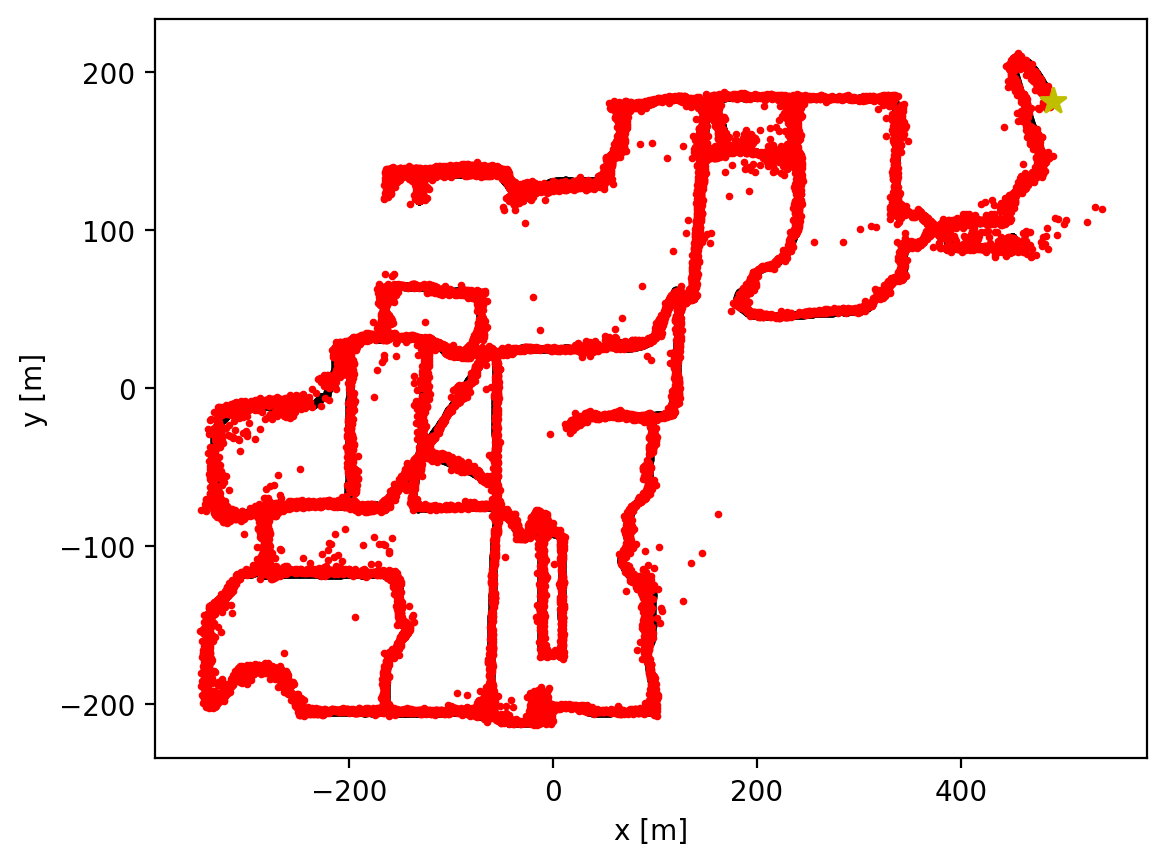}
        \caption{NIDALoc(3.14/2.52/\underline{110.28})}
    \end{subfigure}
    \caption{\textbf{Visualization of trajectories on the NCLT dataset.} 
    The starting frame is marked by a star. The black and red lines represent the ground truth and the predicted paths, respectively. \textbf{\underline{Latency}} is measured with a batch size of 1 to simulate real-world usage.}
    \label{fig:nclt_results}
\end{figure}

\paragraph{NCLT dataset.} 
\cref{tab:nclt_results} summarizes the results on the NCLT dataset. 
VeLoc achieves the best performance on both metrics against all evaluated baselines. 
First, VeLoc outperforms LightLoc, reducing translation and rotation error by 30.1\% and 18.2\%, respectively. 
Our generative paradigm effectively preserves localization consistency, whereas SCR methods often suffer from feature mismatching in dynamic environments. 
Second, compared with DiffLoc, the strongest APR baseline, VeLoc achieves an approximately 3 $\times$ speedup while reducing the average translation and rotation errors.
compared with HypLiLoc, the strongest discriminative APR baseline, VeLoc reduces the average translation and rotation errors by 47.7\% and 27.5\%, respectively.
Visualizations are provided in \cref{fig:nclt_results}. 

\begin{table}[htbp]
\begin{center}
    \caption{\textbf{Comparison with the state-of-the-art methods on NCLT dataset.} The mechanism (Mech.) S/A denotes the structure-based localization/absolute pose regression. We highlight the \textcolor{pired}{best} and \textcolor{softblue}{second-best} results.}
    \label{tab:nclt_results}
    \resizebox{\textwidth}{!}{
    \begin{tabular}{c c c c c c c c}
    \toprule
    Methods & Mech. & 2012-02-12 & 2012-02-19 & 2012-03-31 & 2012-05-26 & Average {[m/$^{\circ}$]} & Ranks \\
    \midrule
    SGLoc\cite{li2023sgloc} & S & 1.20/3.08 & 1.20/3.05 & 1.12/3.28 & 3.81/4.74 & 1.83/3.54 & 4/6 \\
    LightLoc\cite{li2025lightloc} & S & \textcolor{softblue}{\textbf{0.98}}/2.76 & \textcolor{softblue}{\textbf{0.89}}/2.51 & \textcolor{softblue}{\textbf{0.86}}/2.67 & 3.10/3.26 & 1.46/2.80 & 3/3 \\
    \midrule
    PoseSOE\cite{yu2022lidar} & A & 13.09/8.05 & 6.16/4.51 & 5.24/4.56 & 12.60/7.67 & 9.27/6.20 & 8/8 \\
    STCLoc\cite{yu2022stcloc} & A & 4.91/4.34 & 3.25/3.10 & 3.75/4.04 & 8.67/5.23 & 5.15/4.18 & 7/7 \\
    NIDALoc\cite{yu2023nidaloc} & A & 4.48/3.59 & 3.14/2.52 & 3.67/3.46 & 6.60/4.56 & 4.47/3.53 & 6/5 \\
    HypLiLoc\cite{wang2023hypliloc} & A & 1.71/3.56 & 1.68/2.69 & 1.52/2.90 & 2.90/3.47 & 1.95/3.16 & 5/4 \\
    DiffLoc\cite{li2024diffloc} & A & 0.99/\textcolor{pired}{\textbf{2.40}} & 0.92/\textcolor{softblue}{\textbf{2.14}} & 0.98/\textcolor{softblue}{\textbf{2.27}} & \textcolor{softblue}{\textbf{1.88}}/\textcolor{softblue}{\textbf{2.43}} & \textcolor{softblue}{\textbf{1.19}}/\textcolor{softblue}{\textbf{2.31}} & \textcolor{softblue}{\textbf{2}}/\textcolor{softblue}{\textbf{2}} \\
    \rowcolor{green!5}
    \textbf{VeLoc(Ours)} & A & \textcolor{pired}{\textbf{0.82}}/\textcolor{softblue}{\textbf{2.44}} & \textcolor{pired}{\textbf{0.73}}/\textcolor{pired}{\textbf{2.12}} & \textcolor{pired}{\textbf{0.77}}/\textcolor{pired}{\textbf{2.23}} & \textcolor{pired}{\textbf{1.78}}/\textcolor{pired}{\textbf{2.39}} & \textcolor{pired}{\textbf{1.02}}/\textcolor{pired}{\textbf{2.29}} & \textcolor{pired}{\textbf{1}}/\textcolor{pired}{\textbf{1}} \\
    \bottomrule
\end{tabular}}
\end{center}
\end{table}

\begin{figure}[htbp]
    \centering
    \captionsetup[subfigure]{font=scriptsize, justification=centering, skip=1pt}

    \begin{subfigure}{0.24\textwidth}
      \centering
      \includegraphics[width=\textwidth]{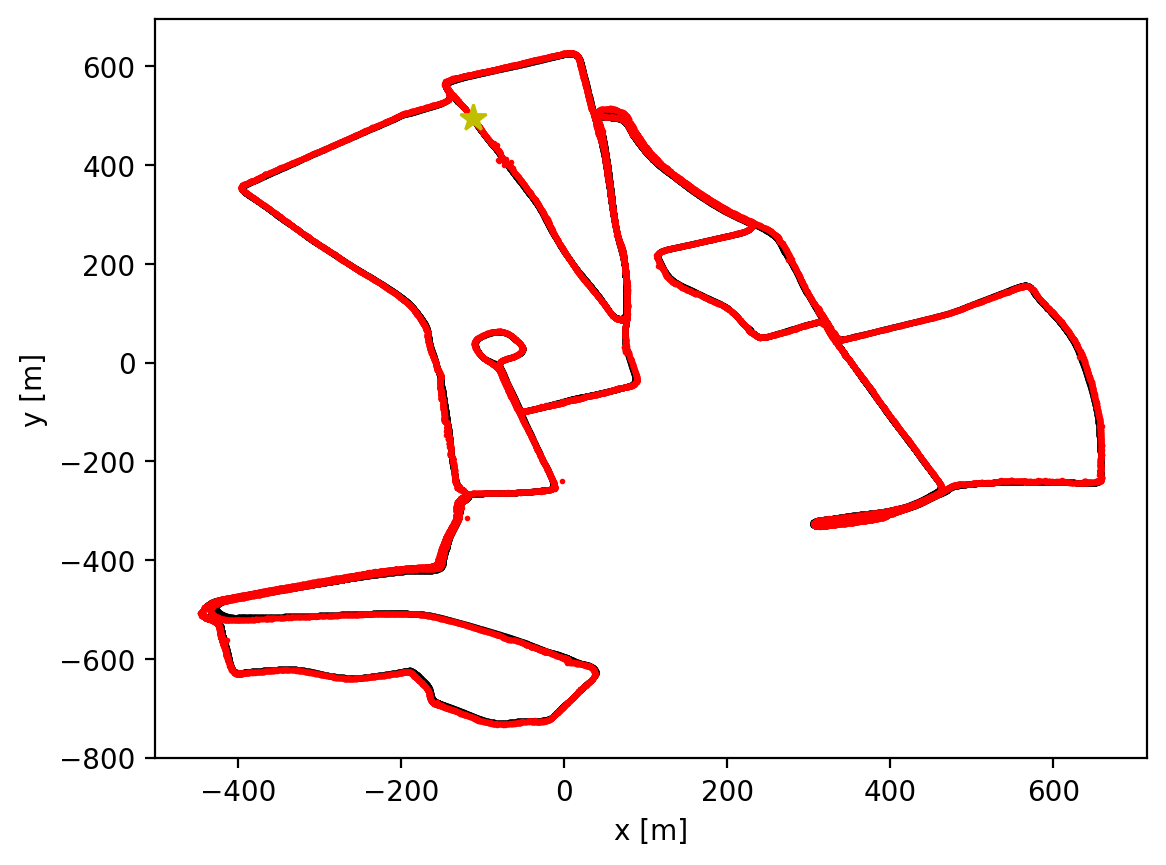}
      \caption{\textbf{\textcolor{pired}{Ours}}(\textcolor{softblue}{\textbf{2.66}}/\textcolor{pired}{\textbf{0.55}}/\underline{\textbf{14.06}})}
    \end{subfigure}
    \hfill
    \begin{subfigure}{0.24\textwidth}
      \centering
      \includegraphics[width=\textwidth]{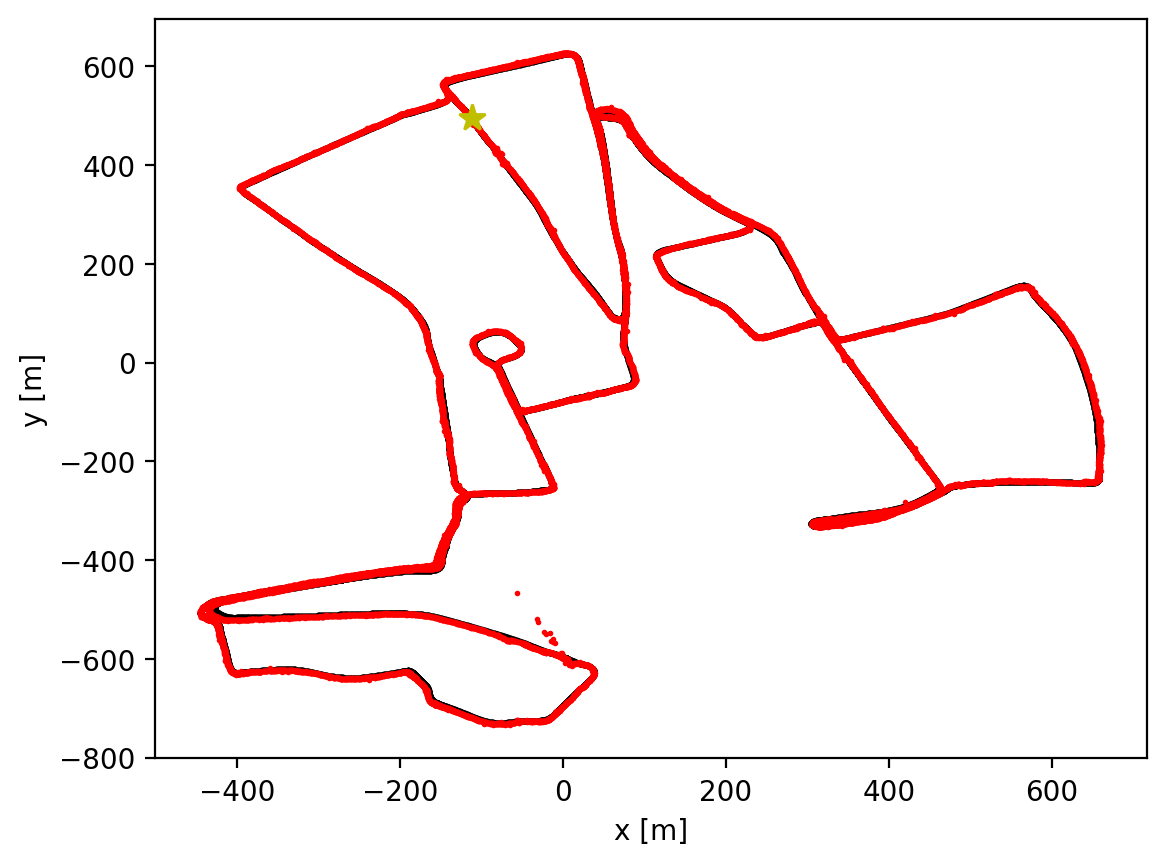}
      \caption{DiffLoc(2.86/\textcolor{softblue}{\textbf{0.60}}/\underline{26.58})}
    \end{subfigure}
    \hfill
    \begin{subfigure}{0.24\textwidth}
      \centering
      \includegraphics[width=\textwidth]{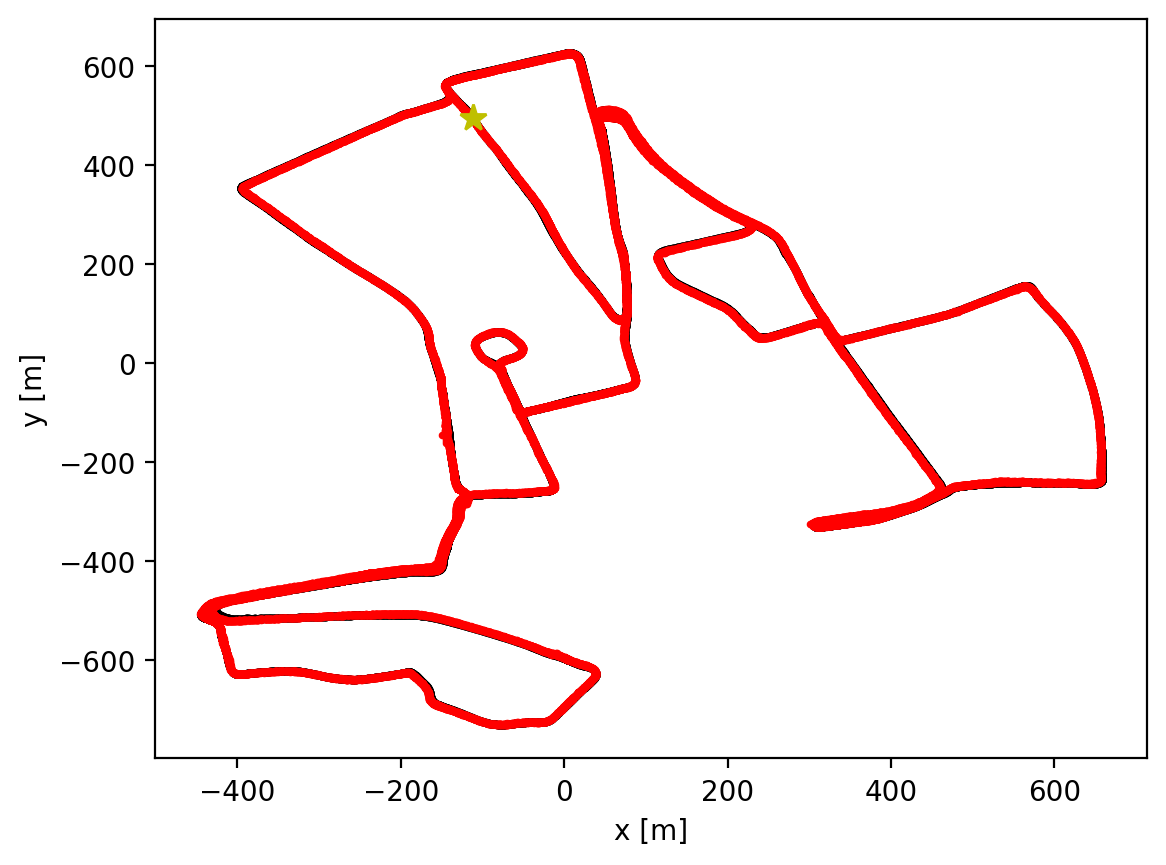}
      \caption{SGLoc(\textcolor{pired}{\textbf{2.12}}/1.66/\underline{90.12})}
    \end{subfigure}
    \hfill
    \begin{subfigure}{0.24\textwidth}
      \centering
      \includegraphics[width=\textwidth]{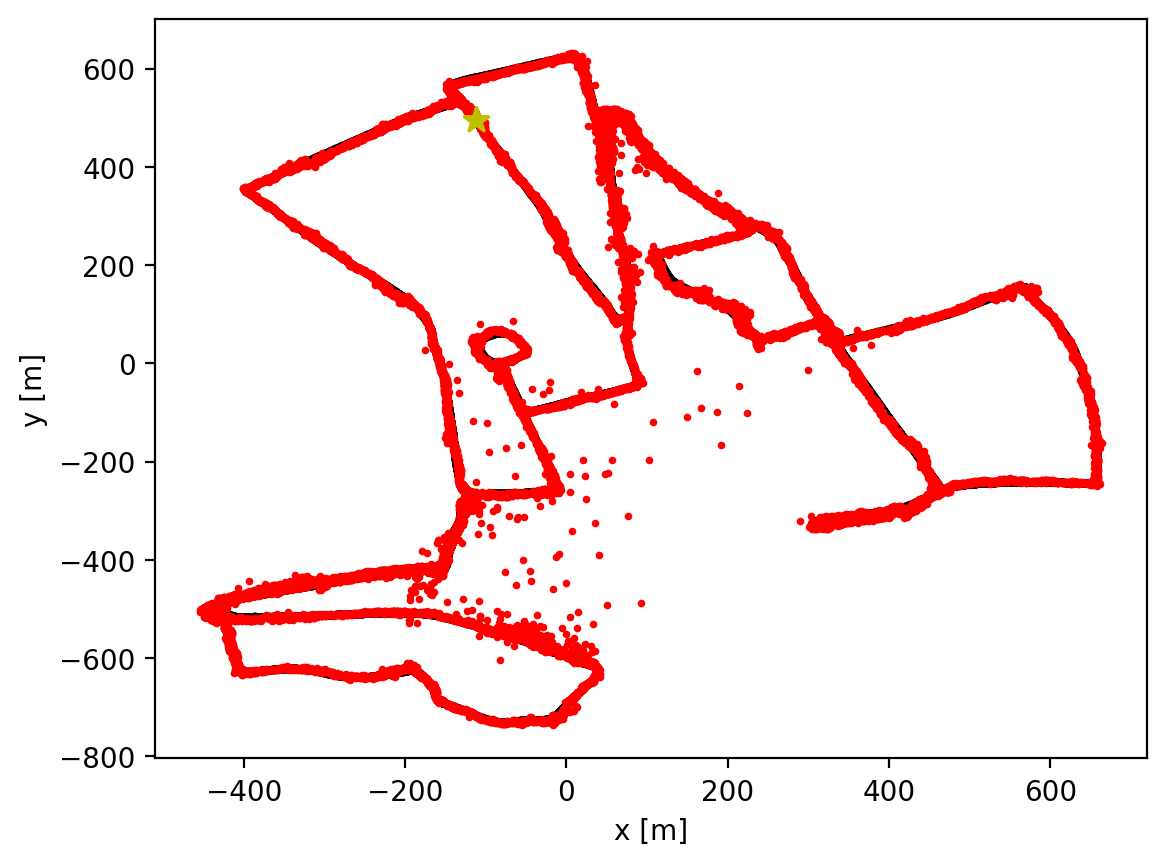}
      \caption{NIDALoc(4.80/1.18/\underline{120.23})}
    \end{subfigure}

    \caption{\textbf{Visualization of trajectories on the Oxford dataset.} The starting frame is marked by a star. The black and red lines represent the ground truth and the predicted paths, respectively. \textbf{\underline{Latency}} is measured with a batch size of 1 to simulate real-world usage.}
    \label{fig:oxford_results}
\end{figure}

\paragraph{Oxford dataset.}
As detailed in \cref{tab:oxford_results} and \cref{fig:oxford_results}, our proposed VeLoc achieves competitive performance against evaluated baselines. 
First, compared to APR baselines, VeLoc significantly reduces localization errors. 
Specifically, VeLoc reduces the translation and rotation errors, with 2$\times$ speedup when compared to APR SOTA, DiffLoc.
Second, in comparison to LightLoc, which ranks first in translation accuracy, VeLoc reduces the rotation error by nearly twofold. 
While SCR methods excel at position alignment, our regression approach offers superior robustness in estimating rotation. 
More analyses are shown in Appendix.\ref{app:all_accu}. 
More visualizations on both datasets are provided in \cref{app:visualization}.

\begin{table}[htbp]
    \begin{center}
    \caption{\textbf{Comparison with the baseline methods on Oxford dataset.} The mechanism (Mech.) S/A denotes the structure-based localization/absolute pose regression. We highlight the \textcolor{pired}{best} and \textcolor{softblue}{second-best} results. }
    \label{tab:oxford_results}
    \resizebox{\textwidth}{!}{
    \begin{tabular}{c c c c c c c c}
    \toprule
    Methods & Mech. & 15-13-06-37 & 17-13-26-39 & 17-14-03-00 & 18-14-14-42 & Average {[m/$^{\circ}$]} & Ranks \\
    \midrule
    SGLoc\cite{li2023sgloc} & S & \textcolor{softblue}{\textbf{3.01}}/1.91 & 4.07/2.07 & \textcolor{softblue}{\textbf{3.37}}/1.89 & \textcolor{softblue}{\textbf{2.12}}/1.66 & \textcolor{softblue}{\textbf{3.14}}/1.88 & \textcolor{softblue}{\textbf{2}}/7 \\
    LightLoc\cite{li2025lightloc} & S & \textcolor{pired}{\textbf{2.33}}/1.21 & \textcolor{pired}{\textbf{3.19}}/1.34 & \textcolor{pired}{\textbf{3.11}}/1.24 & \textcolor{pired}{\textbf{2.05}}/1.20 & \textcolor{pired}{\textbf{2.67}}/1.25 & \textcolor{pired}{\textbf{1}}/4 \\
    \midrule
    PoseSOE\cite{yu2022lidar} & A & 7.59/1.94 & 10.39/2.08 & 9.21/2.12 & 7.27/1.87 & 8.62/2.00 & 8/8 \\
    STCLoc\cite{yu2022stcloc} & A & 6.93/1.48 & 7.55/1.23 & 7.44/1.24 & 6.13/1.15 & 7.01/1.28 & 7/5 \\
    NIDALoc\cite{yu2023nidaloc} & A & 5.45/1.40 & 7.63/1.56 & 6.68/1.26 & 4.80/1.18 & 6.14/1.35 & 6/6 \\
    HypLiLoc\cite{wang2023hypliloc}& A & 6.88/1.09 & 6.79/1.29 & 5.82/0.97 & 3.45/0.84 & 5.74/1.05 & 5/3 \\
    DiffLoc\cite{li2024diffloc}  & A & 3.57/\textcolor{pired}{\textbf{0.88}} & \textcolor{softblue}{\textbf{3.65}}/\textcolor{softblue}{\textbf{0.68}} & 4.03/\textcolor{softblue}{\textbf{0.70}} & 2.86/\textcolor{softblue}{\textbf{0.60}} & 3.53/\textcolor{softblue}{\textbf{0.72}} & 4/\textcolor{softblue}{\textbf{2}} \\
    \rowcolor{green!5}
    \textbf{VeLoc(Ours)}  & A & 3.30/\textcolor{softblue}{\textbf{0.92}} & 3.76/\textcolor{pired}{\textbf{0.62}} & 3.94/\textcolor{pired}{\textbf{0.59}} & 2.66/\textcolor{pired}{\textbf{0.55}} & 3.42/\textcolor{pired}{\textbf{0.66}} & 3/\textcolor{pired}{\textbf{1}} \\
    \bottomrule
    \end{tabular}
    }
\end{center}
\end{table}

\paragraph{Localization Efficiency}
We further investigate the efficiency of VeLoc under different sampling steps in \cref{tab:sampling_comparison_merged}.
VeLoc achieves strong few-step performance on both datasets. 
On Oxford, it reaches $3.44$m/$0.71^\circ$ with only 2 steps, outperforming DiffLoc even with 20 steps and providing about $4\times$ fewer sampling steps for comparable accuracy. 
On NCLT, VeLoc achieves $1.02$m/$2.29^\circ$ with few steps, while DiffLoc suffers severe degradation at 2 steps and still lags behind in translation accuracy at 20 steps. 
More results are shown in Appendix.\ref{app:time_and_para}.
\cref{tab:sampling_comparison_merged} reports sampling time in milliseconds per batch of 28, rather than per-sample latency. 
Its purpose is to compare localization accuracy and runtime as the sampling-step count changes under the same conditions and on the same computing hardware. 
The actual latency claim for online usage should therefore be read from subplots below \cref{fig:oxford_results} and \cref{fig:nclt_results}. 

\begin{table}[ht]
    \centering
    \caption{\textbf{Impact of sampling steps.} Errors are reported as translation (m) / rotation ($^{\circ}$), and latency denotes the \underline{sampling time} (ms) per batch. Batch size is set to 28 during evaluation.}
    \label{tab:sampling_comparison_merged}
    \resizebox{0.95\columnwidth}{!}{
        \begin{tabular}{c c c c c c c c c}
        \toprule
        \multirow{3}{*}{Steps} & \multicolumn{4}{c}{\textbf{NCLT}} & \multicolumn{4}{c}{\textbf{Oxford}} \\
        \cmidrule(lr){2-5} \cmidrule(lr){6-9}
         & \multicolumn{2}{c}{\textbf{VeLoc(Ours)}} & \multicolumn{2}{c}{DiffLoc} & \multicolumn{2}{c}{\textbf{VeLoc(Ours)}} & \multicolumn{2}{c}{DiffLoc} \\
        \cmidrule(lr){2-3} \cmidrule(lr){4-5} \cmidrule(lr){6-7} \cmidrule(lr){8-9}
         & Error  $\downarrow$ & Latency  $\downarrow$ & Error  $\downarrow$ & Latency  $\downarrow$ & Error  $\downarrow$ & Latency  $\downarrow$ & Error $\downarrow$ & Latency  $\downarrow$ \\
        \midrule
        2  & 1.05 / 2.35 & 5.80 & 8.68 / 7.00 & 4.76 & 3.44 / 0.71 & 4.45  & 13.73 / 3.38 & 4.59 \\
        4  & \cellcolor{green!5}\textbf{1.02 / 2.29} & \cellcolor{green!5}9.43 & 1.57 / 2.57 & 8.59 & 3.40 / 0.68 & 7.78  & 4.04 / 0.85  & 8.86 \\
        8  & \cellcolor{green!2}\underline{1.02 / 2.29} & \cellcolor{green!2}18.13 & 1.30 / 2.35 & 16.73 & \cellcolor{green!2}\underline{3.42 / 0.68} & \cellcolor{green!2}15.41 & 3.55 / 0.75  & 16.88 \\
        10 & 1.03 / 2.30 & 21.04 & \underline{1.26 / 2.33} & 20.88 & \cellcolor{green!5}\textbf{3.42 / 0.66} & \cellcolor{green!5}17.99 & \underline{3.53 / 0.72}  & 21.12 \\
        20 & 1.04 / 2.32 & 40.83 & \textbf{1.19 / 2.31} & 40.68 & 3.44 / 0.68 & 34.87 & \textbf{3.49 / 0.72}  & 41.75 \\
        \bottomrule
        \end{tabular}
    }
\end{table}

\subsection{Uncertainty Estimation Evaluation}
\paragraph{Failure detection for safe deployment.}
\label{sec:exp_failure}
\begin{figure}[ht]
    \centering
    \begin{subfigure}[b]{0.48\columnwidth}
        \centering
        \includegraphics[width=\linewidth]{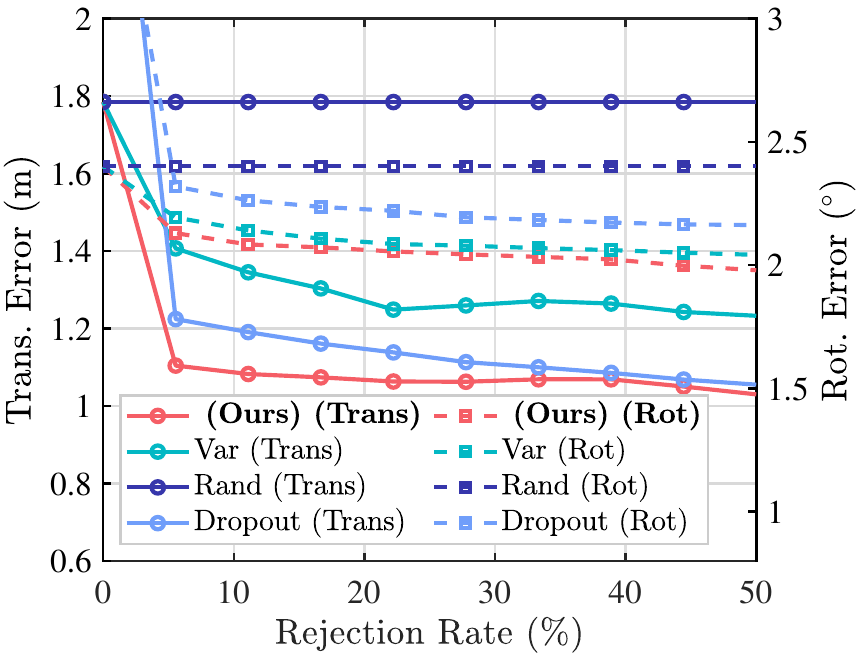}
        \caption{NCLT.}
        \label{fig:nclt_sparsification}
    \end{subfigure}
      \hspace {0.1 in}
    \begin{subfigure}[b]{0.48\columnwidth}
        \centering
        \includegraphics[width=\linewidth]{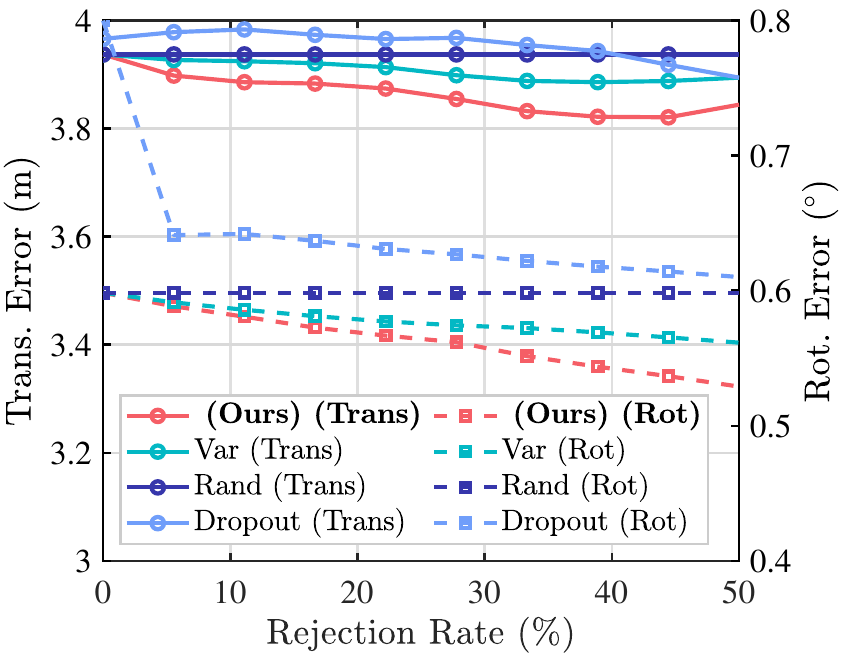}
        \caption{Oxford.}
        \label{fig:oxford_sparsification}
    \end{subfigure}
    \caption{\textbf{Error rejection curves on VeLoc.} The solid lines and dashed lines represent translation (left Y-axis) and rotation (right Y-axis) errors, respectively. }
    \label{fig:combined_sparsification}
\end{figure}

Detecting localization failures is indispensable for safe deployment.
We evaluate failure detection capability using error-rejection curves by progressively excluding lowest confidence score samples from VeLoc and DiffLoc to validate the localization-method agnostic characteristic as shown in \cref{fig:combined_sparsification}.
We also adopt variance, which is computed from multiple samples under fixed model parameters, as well as MC dropout as baselines. 
However, we note here that dropout layer is not implemented in many deterministic architectures including VeLoc, rendering MC Dropout sampling inapplicable.
We adopt a post-hoc dropout approximation by injecting a dropout layer at test-time following \cite{ledda2023dropout}. 
Appendix~\cref{app:failure_detection} additionally reports failure-detection AUROC under a 10 m translation-error threshold and failure recall at a 5\% rejection budget on selected heavy-tailed sequences.

As illustrated in \cref{fig:combined_sparsification}, both translation and rotation errors decrease as the rejection rate increases. 
This trend validates that our SPAR effectively captures the uncertainty and serves as a reliable indicator of localization quality.
Crucially, SPAR consistently outperforms the variance baseline across all rejection levels. 
Notably, the steepest error drop occurs within the first 5\% of rejection on the test trajectory, which indicates that SPAR is highly efficient at filtering out outliers as shown in \cref{fig:nclt_vis_mainpaper}.
See Appendix \ref{app:failure_detection} for more results.

\begin{figure}[ht]
  \centering
  \begin{subfigure}[t]{0.24\textwidth}
    \centering
    \begin{tikzpicture}
        \node[anchor=south west, inner sep=0pt] (image1) at (0,0) {
            \includegraphics[width=\textwidth]{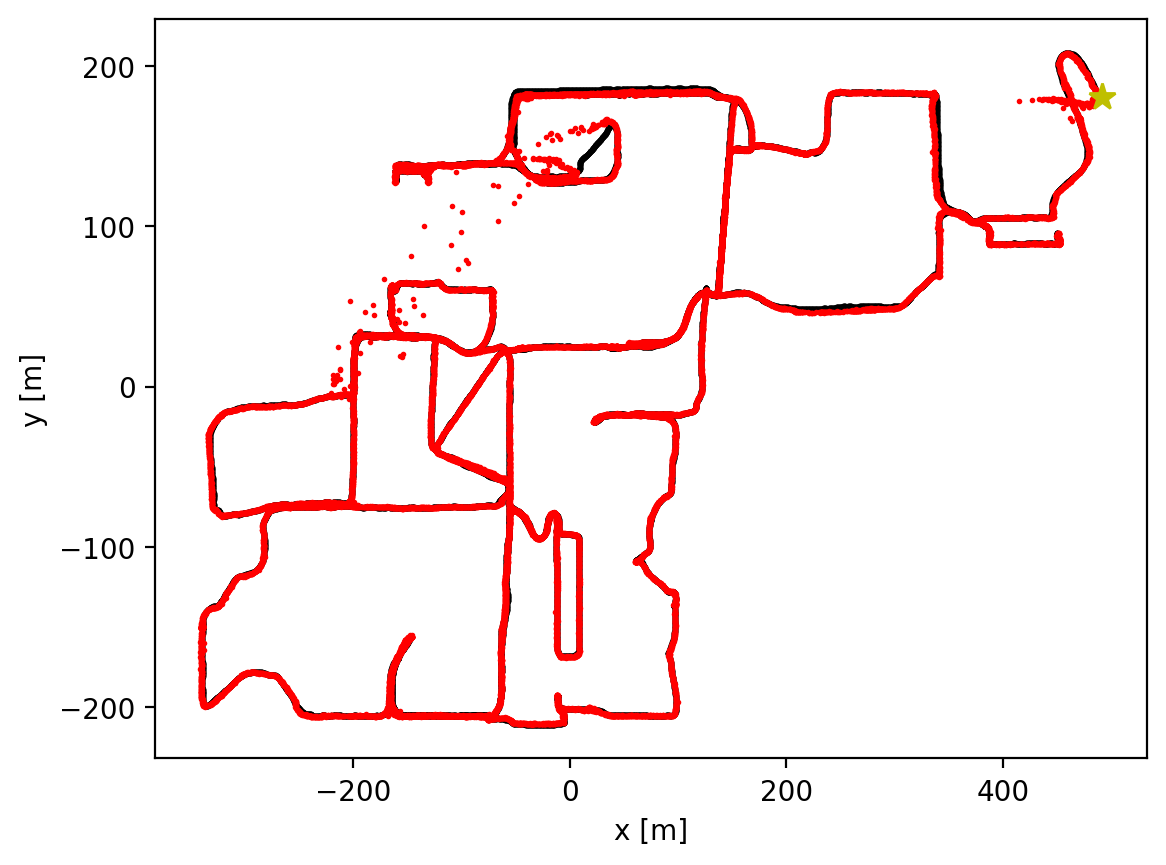}
        };
        \begin{scope}[x={(image1.south east)}, y={(image1.north west)}]
            \draw[myroyalblue, line width=1pt] (0.4, 0.7) circle (0.15);
        \end{scope}
    \end{tikzpicture}
    \caption{w/o rejection.}
  \end{subfigure}
  \hfill
  \begin{subfigure}[t]{0.24\textwidth}
    \centering
    \begin{tikzpicture}
        \node[anchor=south west, inner sep=0pt] (image2) at (0,0) {
            \includegraphics[width=\textwidth]{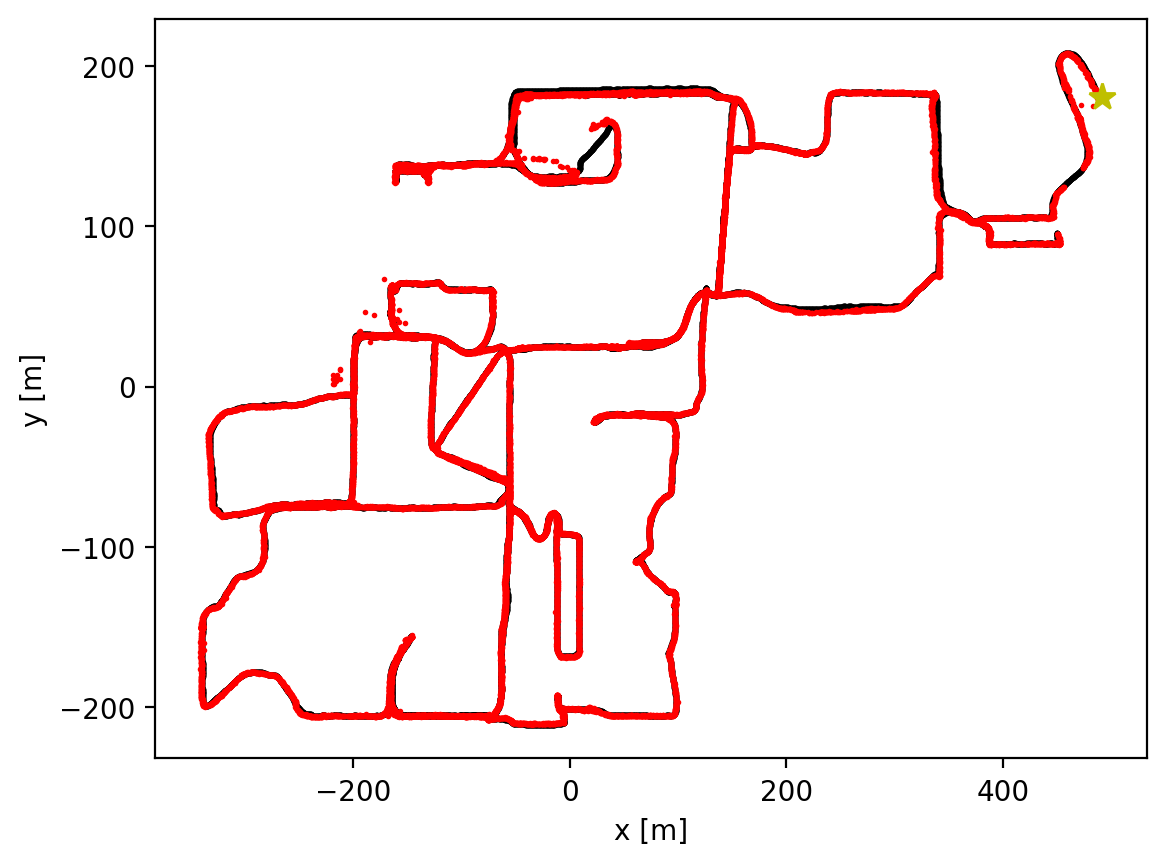}
        };
        \begin{scope}[x={(image2.south east)}, y={(image2.north west)}]
            \draw[myroyalblue, line width=1pt] (0.4, 0.7) circle (0.15);
        \end{scope}
    \end{tikzpicture}
    \caption{w/ rejection.}
  \end{subfigure}
  \hfill
  \begin{subfigure}[t]{0.24\textwidth}
    \centering
    \begin{tikzpicture}
        \node[anchor=south west, inner sep=0pt] (image3) at (0,0) {
            \includegraphics[width=\textwidth]{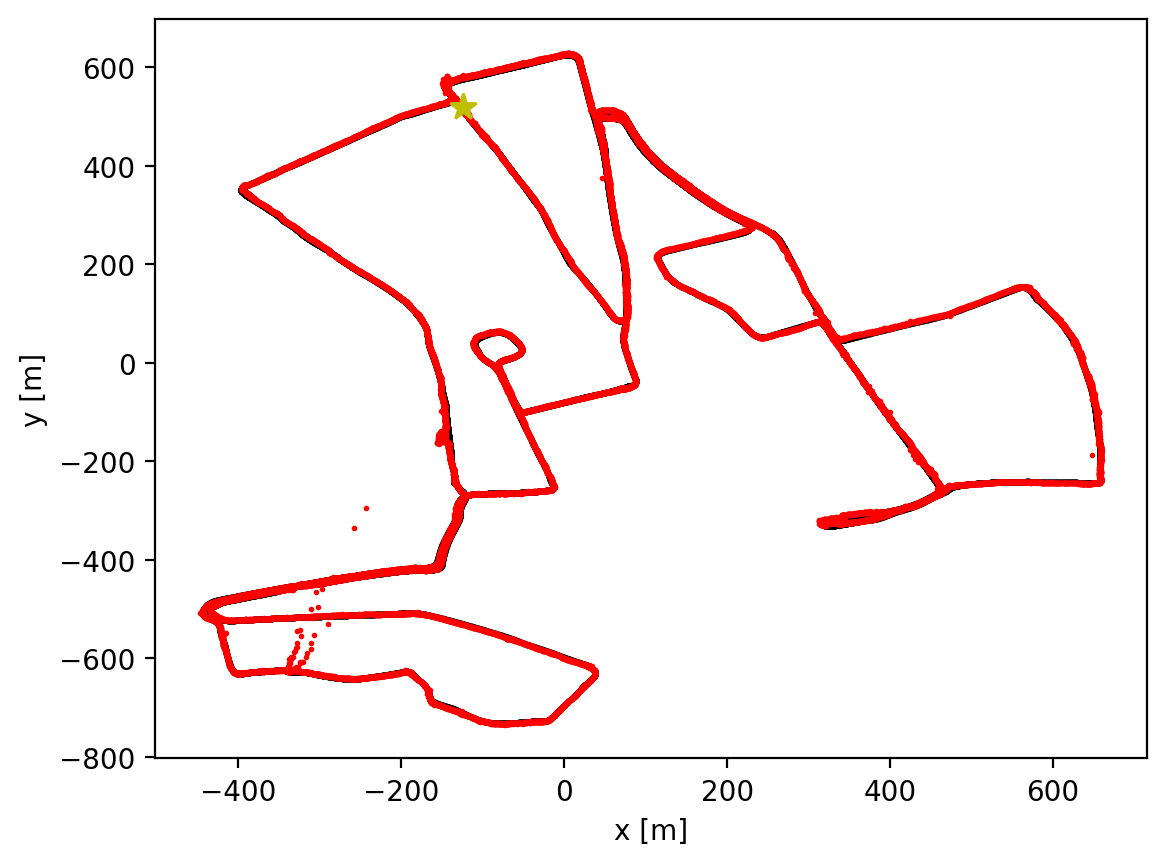}
        };
        \begin{scope}[x={(image3.south east)}, y={(image3.north west)}]
            \draw[myroyalblue, line width=1pt] (0.3, 0.3) circle (0.1);
        \end{scope}
    \end{tikzpicture}
    \caption{w/o rejection.}
  \end{subfigure}
  \hfill
  \begin{subfigure}[t]{0.24\textwidth}
    \centering
    \begin{tikzpicture}
        \node[anchor=south west, inner sep=0pt] (image4) at (0,0) {
            \includegraphics[width=\textwidth]{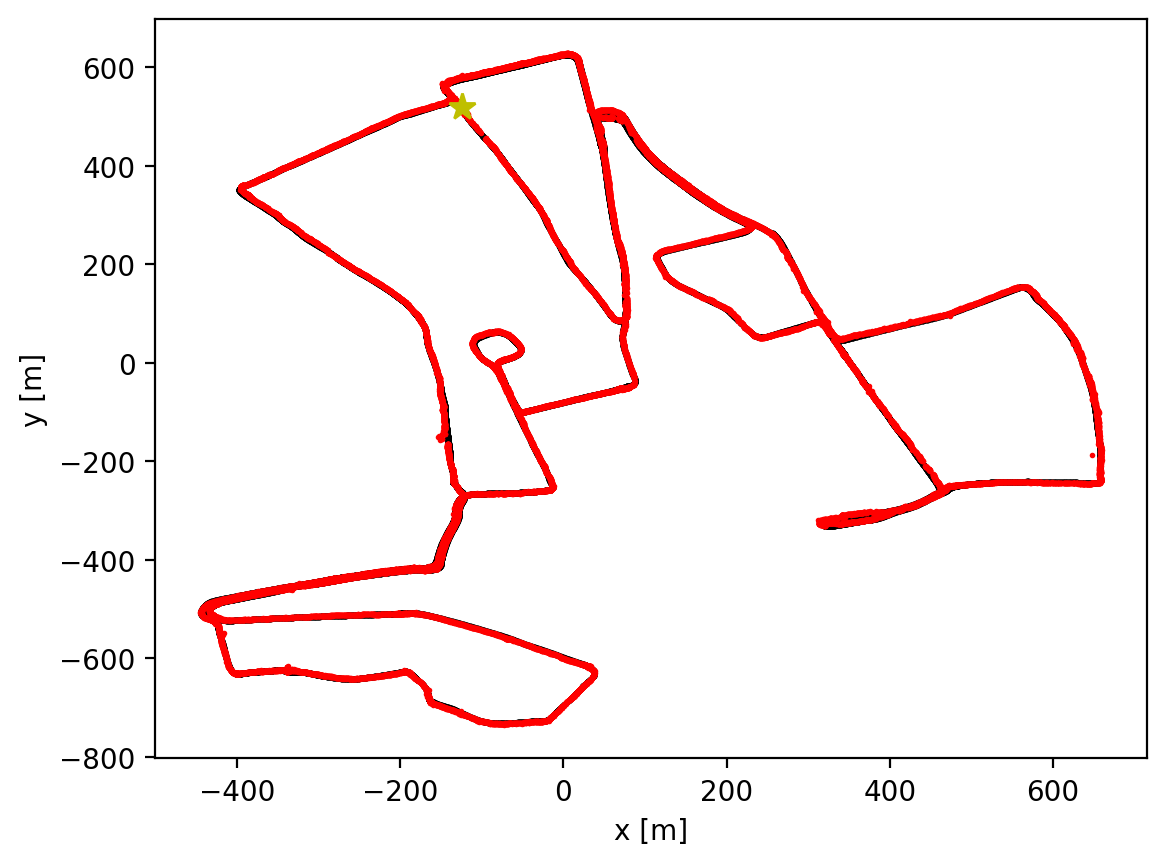}
        };
        \begin{scope}[x={(image4.south east)}, y={(image4.north west)}]
            \draw[myroyalblue, line width=1pt] (0.3, 0.3) circle (0.1);
        \end{scope}
    \end{tikzpicture}
    \caption{w/ rejection.}
  \end{subfigure}

  \caption{\textbf{Visualization of trajectory after rejection}. The results on VeLoc illustrate that our method can effectively filter outliers. We reject the lowest 10\% and 2\% confident samples for Oxford and NCLT datasets, respectively. The blue circles highlight the significant outliers.}
  \label{fig:nclt_vis_mainpaper}
\end{figure}

\begin{figure}[ht]
    \centering
    \begin{subfigure}[b]{0.48\columnwidth}
        \centering
        \includegraphics[width=\linewidth]{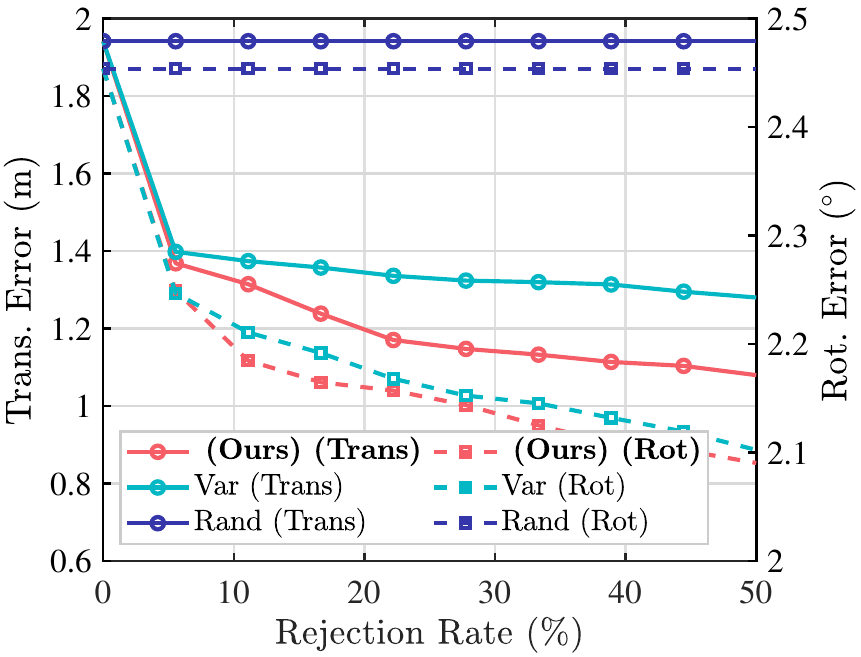}
        \caption{NCLT.}
    \end{subfigure}
      \hspace {0.1 in}
    \begin{subfigure}[b]{0.48\columnwidth}
        \centering
        \includegraphics[width=\linewidth]{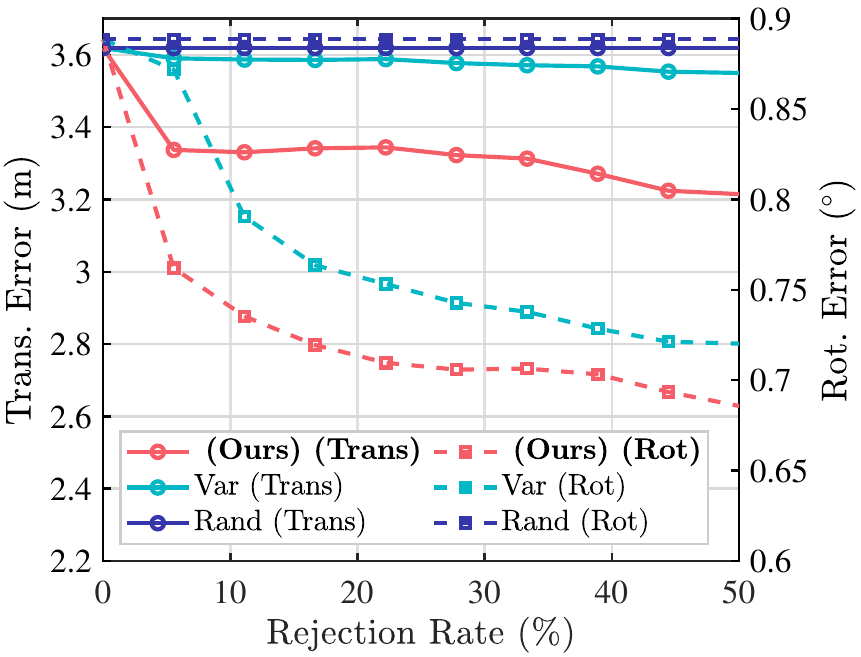}
        \caption{Oxford.}
    \end{subfigure}
    \caption{\textbf{Error rejection curves on DiffLoc.} The solid lines and dashed lines represent translation (left Y-axis) and rotation (right Y-axis) errors, respectively. }
  \label{fig:diffloc_sparse}
\end{figure}

To further validate the generalizability and localization-method agnostic capabilities of our proposed SPAR module, we extend our evaluation to DiffLoc \cite{li2024diffloc} as shown in \cref{fig:diffloc_sparse}.

As illustrated in the figure, on the NCLT dataset, localization error decreases progressively as the rejection rate increases. 
Moreover, the improvement magnitude achieved by the SPAR module surpasses that of the baseline using variance as an uncertainty indicator. 
However, on the Oxford dataset, although a similar overall trend is observed, the translation error does not show a significant decrease. 
This discrepancy is primarily attributed to the inherent complexity of the Oxford dataset, which presents more challenging scenarios.

\begin{figure}[ht]
  \centering
  \begin{subfigure}[t]{0.24\columnwidth}
    \centering
    \begin{tikzpicture}
    \node[anchor=south west, inner sep=0] (image3) at (0,0) {
    \includegraphics[width=\textwidth]{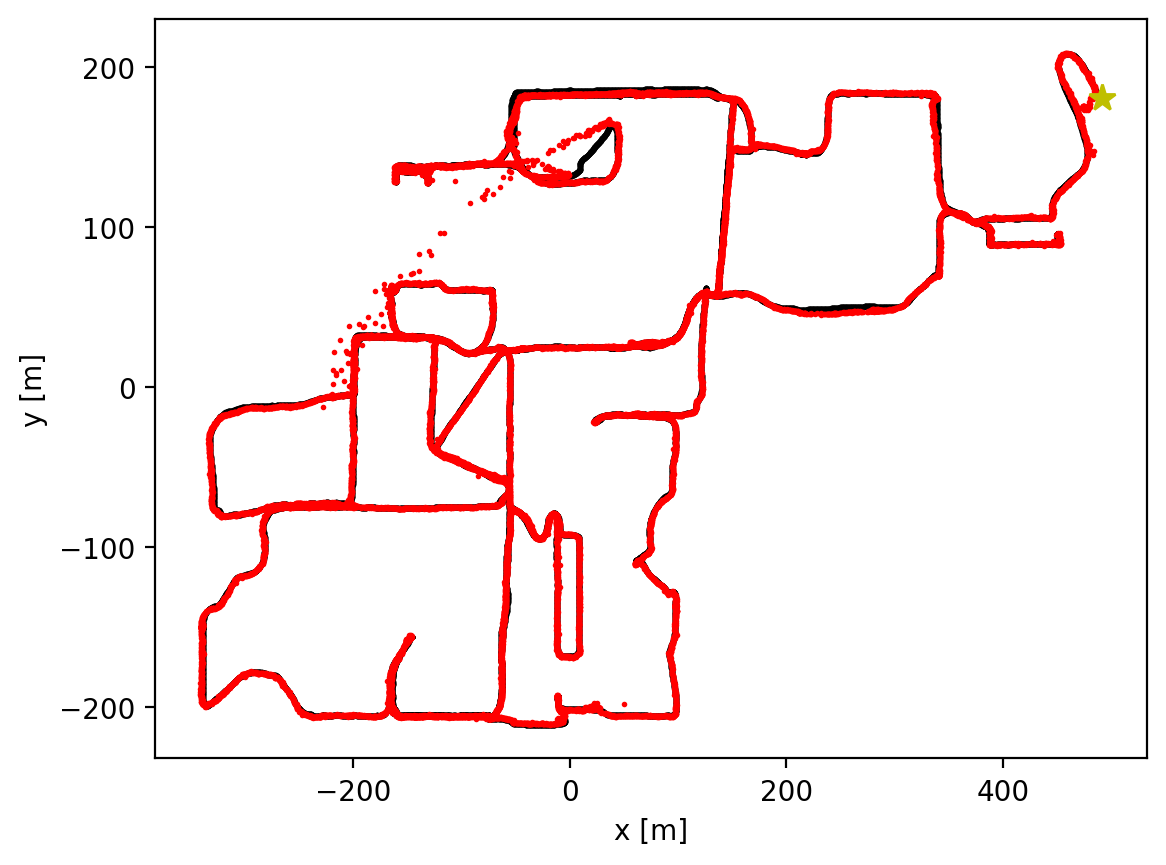}};
        \begin{scope}[x={(image3.south east)},y={(image3.north west)}] 
            \draw[myroyalblue, line width=1pt] (0.4, 0.7) circle (0.15);
        \end{scope}
    \end{tikzpicture}
    \caption{NCLT w/o rejection}
  \end{subfigure}
  \hfill 
  \begin{subfigure}[t]{0.24\columnwidth}
    \centering
    \begin{tikzpicture}
    \node[anchor=south west, inner sep=0] (image4) at (0,0) {
    \includegraphics[width=\textwidth]{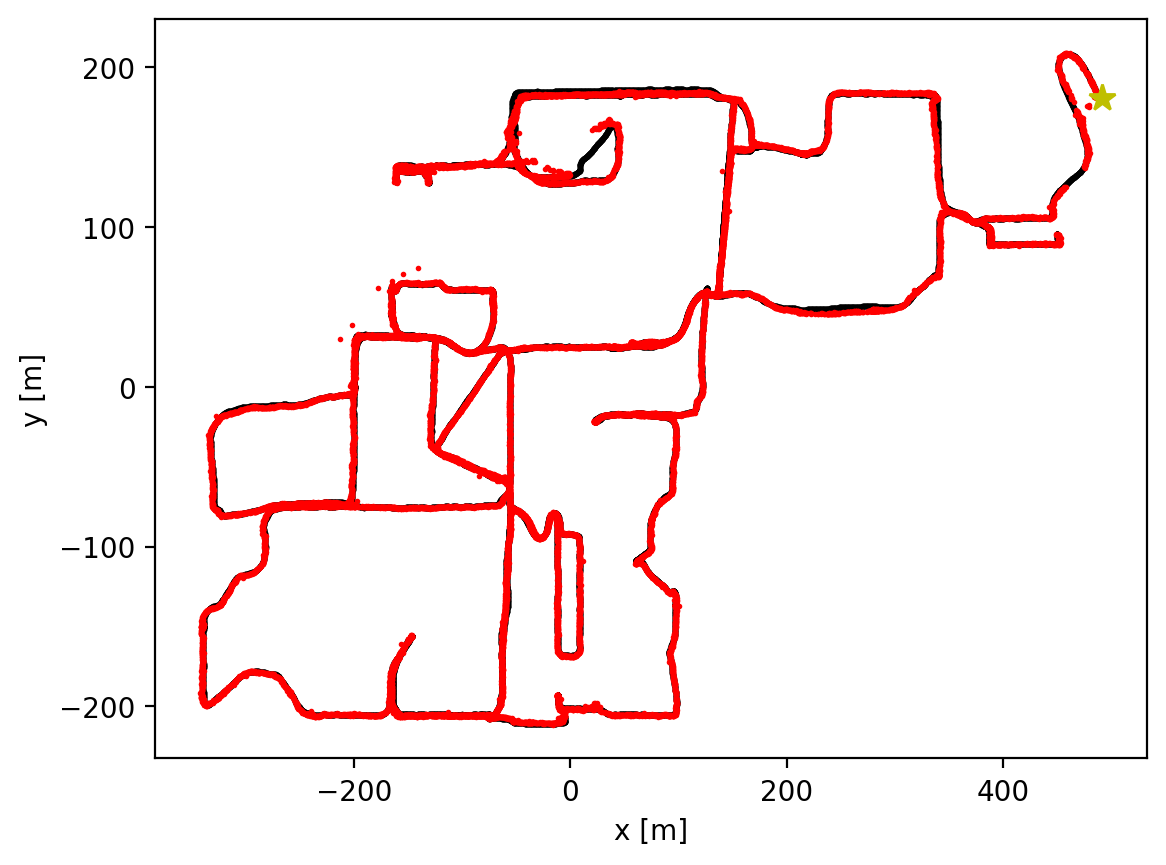}};
        \begin{scope}[x={(image4.south east)},y={(image4.north west)}] 
            \draw[myroyalblue, line width=1pt] (0.4, 0.7) circle (0.15);
        \end{scope}
    \end{tikzpicture}
    \caption{NCLT w/ rejection}
  \end{subfigure}
  \hfill
  \begin{subfigure}[t]{0.24\columnwidth}
    \centering
    \begin{tikzpicture}
    \node[anchor=south west, inner sep=0] (image1) at (0,0) {
        \includegraphics[width=\textwidth]{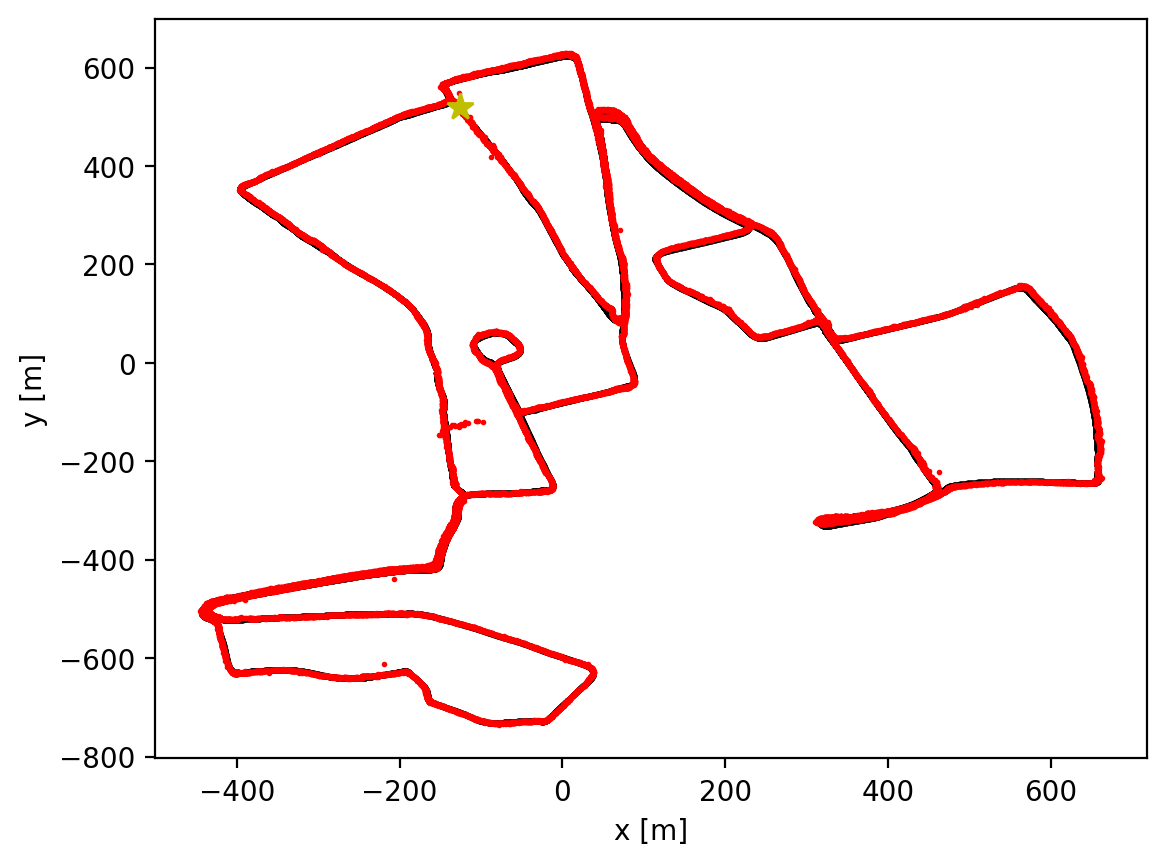}};
    \begin{scope}[x={(image1.south east)},y={(image1.north west)}] 
            \draw[myroyalblue, line width=1pt] (0.4, 0.5) circle (0.1);
    \end{scope}
    \end{tikzpicture}
    \caption{Oxford w/o rejection}
  \end{subfigure}
  \hfill 
  \begin{subfigure}[t]{0.24\columnwidth}
    \centering
    \begin{tikzpicture}
    \node[anchor=south west, inner sep=0] (image2) at (0,0) {
    \includegraphics[width=\textwidth]{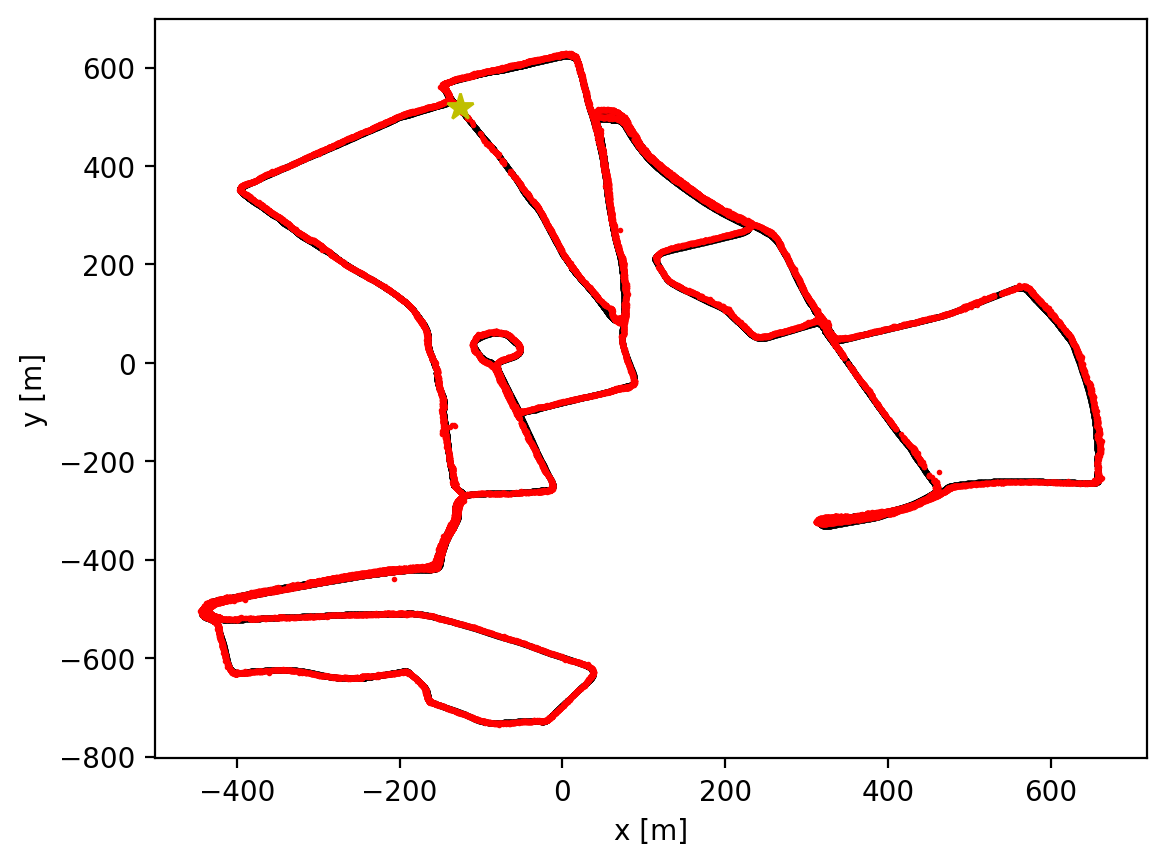}};
    \begin{scope}[x={(image2.south east)},y={(image2.north west)}]
            \draw[myroyalblue, line width=1pt] (0.4, 0.5) circle (0.1);
    \end{scope}
    \end{tikzpicture}
    \caption{Oxford w/ rejection}
  \end{subfigure}
  \hfill 
  \caption{\textbf{Visualization of trajectory after rejection}. The results on DiffLoc illustrate that our method can effectively filter outliers. We reject the lowest 10\% and 2\% confident samples for Oxford and NCLT datasets, respectively. The blue circles highlight the significant outliers.}
  \label{fig:diffloc_rejection}
\end{figure}

The estimated trajectories by filtering out the samples with the lowest confidence scores are shown in \cref{fig:diffloc_rejection}.
Visualizations of the trajectories confirm that SPAR effectively identifies and excludes geometric outliers. 

\paragraph{Score-error alignment.}
\label{sec:exp_correlation}
Beyond outlier rejection, confidence scores should correlate negatively with pose error.
However, very few works validate this property. 
\begin{figure}[ht]
  \centering
  \begin{subfigure}[t]{0.48\columnwidth}
    \centering
    \includegraphics[width=\textwidth]{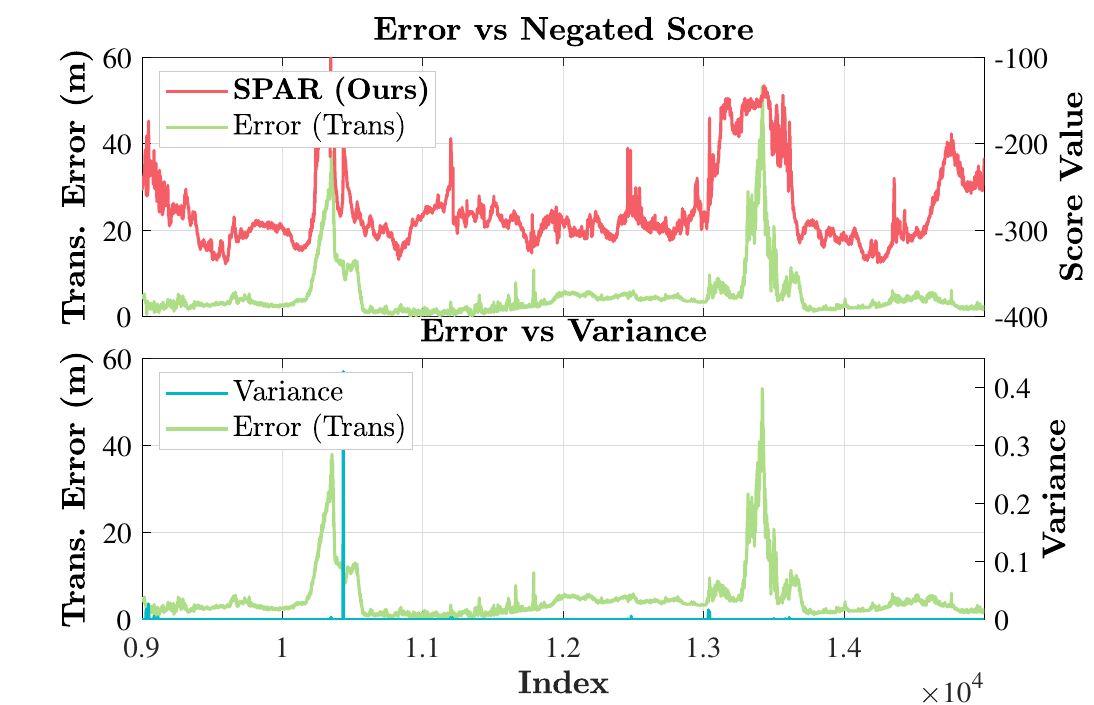}
    \caption{Results on VeLoc.}
  \end{subfigure}
  \hfill 
  \begin{subfigure}[t]{0.48\columnwidth}
    \centering
    \includegraphics[width=\textwidth]{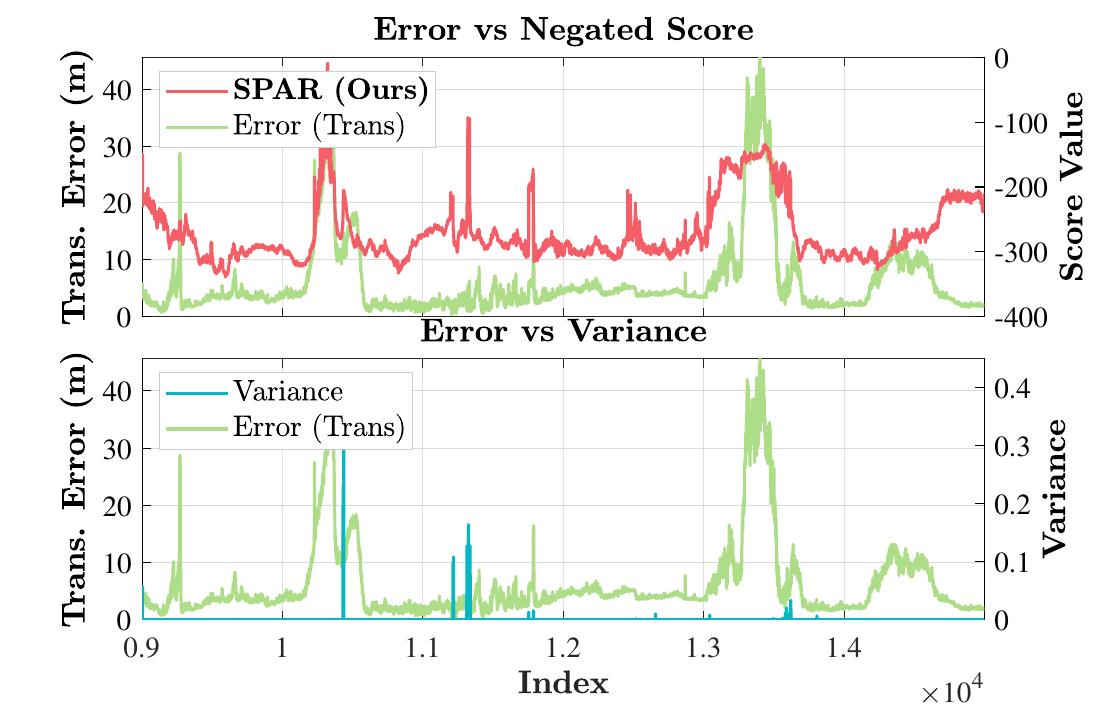}
    \caption{Results on DiffLoc.}
  \end{subfigure}
  \caption{\textbf{Pose estimation uncertainty visualization}. We show the relationship between localization error (left y-axis) and variance alongside confidence score estimation result (right y-axis) on the Oxford and NCLT dataset. The confidence scores \textbf{are negated} to align with the trend of localization error and variance.
  }
  \label{fig:framewise_confidence}
\end{figure}


To illustrate, we select a representative segment to visualize the correlation between localization error and uncertainty metrics as shown in \cref{fig:framewise_confidence}, where confidence scores are negated to align with the error trend.
The confidence scores from our SPAR module demonstrate strong negative correlation with translation errors. 
In contrast, the variance collapses towards zero due to the high determinism of the localization model and thus exhibits weak correlation, failing to scale with the actual error. 
All correlation coefficients are computed using the original, non-negated confidence scores. 
Our model yields the Pearson coefficient $r_p = -0.6856$ and Spearman's rank coefficient $r_s = -0.6040$ on NCLT dataset and $r_p = -0.6890$ and $r_s = -0.6161$ on Oxford dataset, indicating a negative correlation. 
Crucially, our method serves as a localization-method agnostic, plug-and-play solution that provides uncertainty estimation, which we validate with multiple localization methods.
Further experiments are shown in Appendix \ref{app:score-error-alignment-verification}.

\section{Conclusion}
\label{sec:con}
In this paper, 
we propose SPAR, a plug-and-play module that reformulates uncertainty estimation as an alignment task via contrastive learning.  
We further propose VeLoc, a flow-matching framework for LiDAR relocalization, achieving efficient and precise pose estimation.
Experiments demonstrate that VeLoc accelerates by $3\times$ compared to the SOTA APR baseline while achieving superior accuracy. 
Crucially, SPAR exhibits robust and reliable failure detection across multiple localization methods.
In summary, our framework achieves a favorable balance between efficiency and accuracy for LiDAR relocalization and realizes reliable failure detection across different localization backbones.

\newpage

\begin{ack}
This work was partially supported by the Fundamental Research Funds for the Central Universities (20720260165) and the National Natural Science Foundation of China (No. 62501502). The
authors declare no competing interests.
\end{ack}

{
  \small

\bibliographystyle{unsrtnat}
\bibliography{ref}
}

\newpage
\appendix
\section{Training Setup}
\label{app:training_setup}
\subsection{Dataset Details}
\label{app:data_details}
We evaluate our method on two large-scale outdoor benchmarks: Oxford Radar RobotCar \cite{barnes2020oxford} and NCLT \cite{carlevaris2016university}, both publicly available. The Oxford dataset was collected by an autonomous Nissan LEAF platform over 32 sessions covering a ~10km central route, from which we exclusively use point clouds from the left sensor. The NCLT dataset consists of 27 traversals (each ~5.5km) captured on the University of Michigan's North Campus by a Segway platform equipped with a single Velodyne HDL-32E LiDAR. Data splits are listed in \cref{tab:dataset_details}.

\begin{table}[H]
\centering
\caption{\textbf{Dataset sequence details.} We list sequences for Oxford Radar RobotCar and NCLT.}
\label{tab:dataset_details}
\small
\setlength{\tabcolsep}{1pt} 
\resizebox{\textwidth}{!}{
\begin{tabular*}{\textwidth}{@{\extracolsep{\fill}}ccccc@{\hskip 2em}|@{\hskip 2em}ccccc} 
\toprule
\multicolumn{5}{c}{\textbf{Oxford RobotCar Dataset}} & \multicolumn{5}{c}{\textbf{NCLT Dataset}} \\
Sequence  & Length  & Tag  & Train  & Test  & Sequence  & Length  & Tag  & Train  & Test  \\
\midrule
11-14-02-26 & 9.37km & sunny & \checkmark & & 2012-01-22 & 6.1km & overcast & \checkmark & \\
14-12-05-52 & 9.22km & overcast & \checkmark & & 2012-02-02 & 6.2km & sunny & \checkmark & \\
14-14-48-55 & 9.04km & overcast & \checkmark & & 2012-02-18 & 6.2km & sunny & \checkmark & \\
18-15-20-12 & 9.04km & overcast & \checkmark & & 2012-05-11 & 6.0km & sunny & \checkmark & \\
\midrule
15-13-06-37 & 8.85km & overcast & & \checkmark & 2012-02-12 & 5.8km & sunny & & \checkmark \\
17-13-26-39 & 9.02km & sunny & & \checkmark & 2012-02-19 & 6.2km & overcast & & \checkmark \\
17-14-03-00 & 9.02km & sunny & & \checkmark & 2012-03-31 & 6.0km & overcast & & \checkmark \\
18-14-14-42 & 9.04km & overcast & & \checkmark & 2012-05-26 & 6.3km & sunny & & \checkmark \\
\bottomrule
\end{tabular*}
}
\end{table}

\subsection{Training Details}
\label{app:model_details}
In our implementation, voxel sizes are set to $0.5$ for NCLT and $0.25$ for Oxford.
The input point cloud sequence is a tuple of size 3 with a spacing of 2 frames.
VeLoc is optimized for 150 epochs using AdamW with a peak learning rate of $5 \times 10^{-4}$ under a one-cycle cosine annealing strategy. 
The SPAR module adopts a two-stage training scheme over 70 epochs.
We initialize the learning rate at $5 \times 10^{-5}$ for pre-training and $5 \times 10^{-6}$ for fine-tuning.
Pre-training uses a 5-epoch linear warmup followed by a constant learning rate, while fine-tuning uses a 5-epoch linear warmup followed by cosine annealing decay.
The foundation model DINOv2 with ViT-S/16 backbone is used for feature learning.

\begin{figure}[ht] 
    \centering 
    \includegraphics[width=\columnwidth]{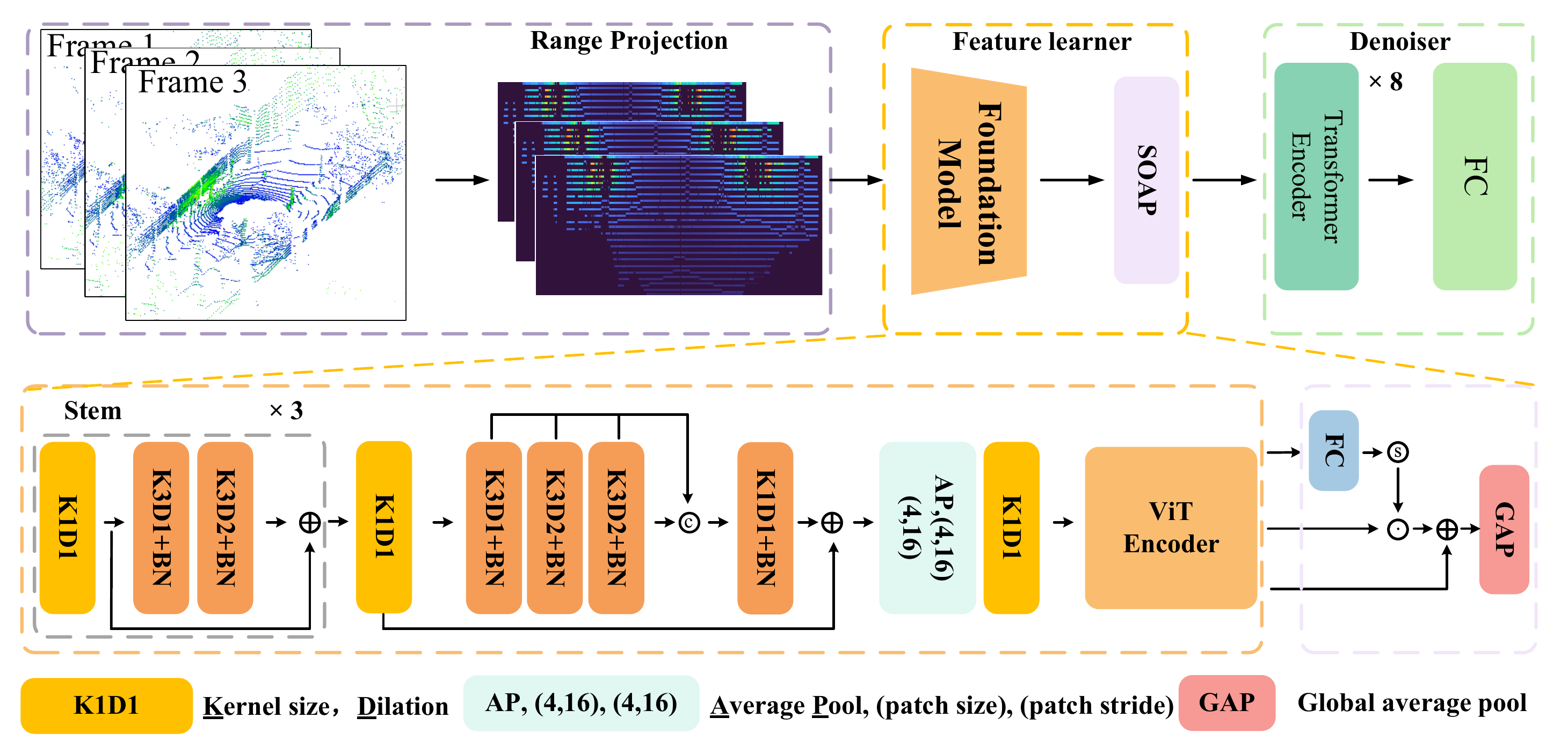} 
    \caption{\textbf{Framework overview.} The layer elements K, D, and BN represent the kernel size, dilation rate, and batch normalization, respectively. $\circledS$ in SOAP module indicates Sigmoid function.}
    \label{fig:framework}
\end{figure}
The framework is shown in \cref{fig:framework}. 
For the feature extractor backbone, we replace the patch embedding layer with convolutional stem in the standard ViT.
The stem module used processes the $5 \times H \times W$ input range image through a series of residual stages. 
Initially, three residual layers expand the feature dimension to 32, followed by subsequent layers that further increase the channel depth to 256 while maintaining the original spatial resolution. 
To satisfy the input constraints of the ViT, we apply average pooling to downsample the feature maps to a grid size of $[H/P_H] \times [W/P_W]$. 
A final $1 \times 1$ convolution layer then projects these features into a $C_{stem}$-dimensional space. 
In our implementation, with $[H, W] = [32, 512]$, $[P_H, P_W] = [4, 16]$, and $C_{stem} = 384$, the stem effectively produces 256 visual tokens. 
These tokens are then processed by a DINO-based ViT backbone to extract the deep feature map $F \in \mathbb{R}^{256 \times 384}$, excluding the classification token and the final output equals $F_{P} \in \mathbb{R}^{384}$.
For the sampler, the Transformer consists of 8 encoder layers with 4 attention heads for feature aggregation.
The latent embedding dimension is 512. 
The final fully connected layers of the sampler are configured as [512, 128, 6].
VeLoc was intentionally designed to mirror the DiffLoc baseline to ensure a fair comparison. 
Both methods share an identical feature pipeline and learned architecture. 
The difference lies in the generative formulation where VeLoc replaces diffusion-based refinement with conditional flow matching, together with the corresponding training objective and sampling procedure.

The geometric ADD metric\cite{hinterstoisser2012model}, which quantifies the average point-wise displacement induced by the pose discrepancy, is calculated as:
\begin{equation}
\label{eq:ADD}
\mathcal{L}_\text{ADD}(P_{\text{pred}}, P_{\text{gt}}; \mathcal{S}) = \frac{1}{|\mathcal{S}|} \sum_{\mathbf{x} \in \mathcal{S}} \| (\mathbf{R}_{\text{gt}}\mathbf{x} + \mathbf{t}_{\text{gt}}) - (\mathbf{R}_{\text{pred}}\mathbf{x} + \mathbf{t}_{\text{pred}}) \|_2,
\end{equation}
where $P_{\text{pred}} = [\mathbf{R}_{\text{pred}} | \mathbf{t}_{\text{pred}}]$ and $P_{\text{gt}} = [\mathbf{R}_{\text{gt}} | \mathbf{t}_{\text{gt}}]$ denote the predicted and ground truth poses, respectively, and $\mathcal{S}$ represents the set of 3D points in the scan.

\section{Additional Results}
\subsection{Localization Accuracy Comparison}
\label{app:all_accu}
We provide the detailed performance on both datasets here, including additional baselines beyond recent works as shown in \cref{tab:nclt_results_all} and \cref{tab:oxford_results_all}. 
Consistent with the experimental results presented in the main text, our method achieves competitive performance on both datasets.
More visualizations are shown in \cref{app:visualization}.

\begin{table}[th]
    \begin{center}
    \caption{\textbf{Comparison with the state-of-the-art methods on NCLT dataset. }The mechanism (Mech.) S/A denotes the structure-based localization/absolute pose regression. We highlight the \textcolor{pired}{best} and \textcolor{softblue}{second-best} results.}
    \label{tab:nclt_results_all}
    \resizebox{\textwidth}{!}{
    \begin{tabular}{c c c c c c c c}
    \toprule
    Methods & Mech. & 2012-02-12 & 2012-02-19 & 2012-03-31 & 2012-05-26 & Average {[m/$^{\circ}$]} & Ranks \\
    \midrule
    PNVLAD\cite{uy2018pointnetvlad} & S & 7.75/6.49 & 7.47/5.49 & 6.98/5.67 & 14.34/7.93 & 9.14/6.40 & 12/13 \\
    DCP\cite{wang2019deep} & S & 9.84/6.84 & 8.27/5.16 & 8.94/5.96 & 15.62/7.99 & 10.67/6.49 & 14/14 \\
    SGLoc\cite{li2023sgloc} & S & 1.20/3.08 & 1.20/3.05 & 1.12/3.28 & 3.81/4.74 & 1.83/3.54 & 4/6 \\
    LightLoc\cite{li2025lightloc} & S & \textcolor{softblue}{\textbf{0.98}}/2.76 & \textcolor{softblue}{\textbf{0.89}}/2.51 & \textcolor{softblue}{\textbf{0.86}}/2.67 & 3.10/3.26 & 1.46/2.80 & 3/3 \\
    \midrule
    PointLoc\cite{pointloc} & A & 7.23/4.88 & 6.31/3.89 & 6.71/4.32 & 10.02/5.32 & 7.57/4.60 & 10/9 \\
    PosePN\cite{yu2022lidar} & A & 9.45/7.47 & 6.15/5.05 & 5.79/5.28 & 13.47/7.77 & 8.72/6.39 & 11/12 \\
    PosePN++\cite{yu2022lidar} & A & 4.97/3.75 & 3.68/2.65 & 4.35/3.38 & 9.59/4.49 & 5.65/3.57 & 8/7 \\
    PoseMinkLoc\cite{yu2022lidar} & A & 6.24/5.03 & 4.87/3.94 & 4.23/4.03 & 10.32/6.52 & 6.42/4.88 & 9/10 \\
    PoseSOE\cite{yu2022lidar} & A & 13.09/8.05 & 6.16/4.51 & 5.24/4.56 & 12.60/7.67 & 9.27/6.20 & 13/11 \\
    STCLoc\cite{yu2022stcloc} & A & 4.91/4.34 & 3.25/3.10 & 3.75/4.04 & 8.67/5.23 & 5.15/4.18 & 7/8 \\
    NIDALoc\cite{yu2023nidaloc} & A & 4.48/3.59 & 3.14/2.52 & 3.67/3.46 & 6.60/4.56 & 4.47/3.53 & 6/5 \\
    HypLiLoc\cite{wang2023hypliloc} & A & 1.71/3.56 & 1.68/2.69 & 1.52/2.90 & 2.90/3.47 & 1.95/3.16 & 5/4 \\
    DiffLoc\cite{li2024diffloc} & A & 0.99/\textcolor{pired}{\textbf{2.40}} & 0.92/\textcolor{softblue}{\textbf{2.14}} & 0.98/\textcolor{softblue}{\textbf{2.27}} & \textcolor{softblue}{\textbf{1.88}}/\textcolor{softblue}{\textbf{2.43}} & \textcolor{softblue}{\textbf{1.19}}/\textcolor{softblue}{\textbf{2.31}} & \textcolor{softblue}{\textbf{2}}/\textcolor{softblue}{\textbf{2}} \\
    \rowcolor{green!5}
    \textbf{VeLoc(Ours)} & A & \textcolor{pired}{\textbf{0.82}}/\textcolor{softblue}{\textbf{2.44}} & \textcolor{pired}{\textbf{0.73}}/\textcolor{pired}{\textbf{2.12}} & \textcolor{pired}{\textbf{0.77}}/\textcolor{pired}{\textbf{2.23}} & \textcolor{pired}{\textbf{1.78}}/\textcolor{pired}{\textbf{2.39}} & \textcolor{pired}{\textbf{1.02}}/\textcolor{pired}{\textbf{2.29}} & \textcolor{pired}{\textbf{1}}/\textcolor{pired}{\textbf{1}} \\
    \bottomrule
    \end{tabular}
    }
\end{center}
\end{table}

\begin{table}[th]
    \begin{center}
    \caption{\textbf{Comparison with the baseline methods on the Oxford dataset.} The mechanism (Mech.) S/A denotes the structure-based localization/absolute pose regression. We highlight the \textcolor{pired}{best} and \textcolor{softblue}{second-best} results.}
    \label{tab:oxford_results_all}
    \resizebox{\textwidth}{!}{
    \begin{tabular}{c c c c c c c c}
    \toprule
    Methods & Mech. & 15-13-06-37 & 17-13-26-39 & 17-14-03-00 & 18-14-14-42 & Average {[m/$^{\circ}$]} & Ranks \\
    \midrule
    PNVLAD\cite{uy2018pointnetvlad}  & S & 18.14/3.28 & 24.57/3.08 & 19.93/3.13 & 15.59/2.63 & 19.56/3.03 & 14/13 \\
    DCP\cite{wang2019deep} & S & 16.04/4.54 & 16.22/3.56 & 14.87/3.45 & 12.97/3.99 & 15.03/3.89 & 13/14 \\
    SGLoc\cite{li2023sgloc} & S & \textcolor{softblue}{\textbf{3.01}}/1.91 & 4.07/2.07 & \textcolor{softblue}{\textbf{3.37}}/1.89 & \textcolor{softblue}{\textbf{2.12}}/1.66 & \textcolor{softblue}{\textbf{3.14}}/1.88 & \textcolor{softblue}{\textbf{2}}/8 \\
    LightLoc\cite{li2025lightloc} & S & \textcolor{pired}{\textbf{2.33}}/1.21 & \textcolor{pired}{\textbf{3.19}}/1.34 & \textcolor{pired}{\textbf{3.11}}/1.24 & \textcolor{pired}{\textbf{2.05}}/1.20 & \textcolor{pired}{\textbf{2.67}}/1.25 & \textcolor{pired}{\textbf{1}}/4 \\
    \midrule
    PointLoc\cite{pointloc}  & A & 12.42/2.26 & 13.14/2.50 & 12.91/1.92 & 11.31/1.98 & 12.45/2.17 & 11/10 \\
    PosePN\cite{yu2022lidar}  & A & 14.32/3.06 & 16.97/2.49 & 13.48/2.60 & 9.14/1.78 & 13.48/2.48 & 12/12 \\
    PosePN++\cite{yu2022lidar}  & A & 9.59/1.92 & 10.66/1.92 & 9.01/1.51 & 8.44/1.71 & 9.43/1.77 & 9/7 \\
    PoseMinkLoc\cite{yu2022lidar} & A & 11.20/2.62 & 14.24/2.42 & 12.35/2.46 & 10.06/2.15 & 11.96/2.41 & 10/11 \\
    PoseSOE\cite{yu2022lidar} & A & 7.59/1.94 & 10.39/2.08 & 9.21/2.12 & 7.27/1.87 & 8.62/2.00 & 8/9 \\
    STCLoc\cite{yu2022stcloc} & A & 6.93/1.48 & 7.55/1.23 & 7.44/1.24 & 6.13/1.15 & 7.01/1.28 & 7/5 \\
    NIDALoc\cite{yu2023nidaloc} & A & 5.45/1.40 & 7.63/1.56 & 6.68/1.26 & 4.80/1.18 & 6.14/1.35 & 6/6 \\
    HypLiLoc\cite{wang2023hypliloc}& A & 6.88/1.09 & 6.79/1.29 & 5.82/0.97 & 3.45/0.84 & 5.74/1.05 & 5/3 \\
    DiffLoc\cite{li2024diffloc}  & A & 3.57/\textcolor{pired}{\textbf{0.88}} & \textcolor{softblue}{\textbf{3.65}}/\textcolor{softblue}{\textbf{0.68}} & 4.03/\textcolor{softblue}{\textbf{0.70}} & 2.86/\textcolor{softblue}{\textbf{0.60}} & 3.53/\textcolor{softblue}{\textbf{0.72}} & 4/\textcolor{softblue}{\textbf{2}} \\
    \rowcolor{green!5}
    \textbf{VeLoc(Ours)}  & A & 3.30/\textcolor{softblue}{\textbf{0.92}} & 3.76/\textcolor{pired}{\textbf{0.62}} & 3.94/\textcolor{pired}{\textbf{0.59}} & 2.66/\textcolor{pired}{\textbf{0.55}} & 3.42/\textcolor{pired}{\textbf{0.66}} & 3/\textcolor{pired}{\textbf{1}} \\
    \bottomrule
    \end{tabular}
    }
\end{center}
\end{table}

\paragraph{Performance Analysis.} 
We observe that our method falls back on Oxford although its performance is superior on NCLT dataset. 
We note that the performance gap on Oxford stems from lower ground truth quality \cite{li2023sgloc}, which has a greater impact on our method than on SCR, since SCR methods may be less sensitive to such noise because they exploit local geometric constraints and robust correspondence filtering.
Conversely, on NCLT dataset which provides higher GT precision, our method consistently outperforms all baselines, demonstrating superior accuracy. 
We also note here that the performance is evaluated without uncertainty estimation.

\paragraph{Likelihood estimation.}
\label{app:likelihoodestimation}
To evaluate how well the predicted distribution aligns with the true locations, we report negative log likelihood (NLL) as shown in \cref{tab:nll}. 

\begin{table}[ht]
    \centering
    \caption{\textbf{Comparison of NLL calculated under ground truth. }Lower NLL value indicates better distribution approximation. }
    \label{tab:nll}
    \resizebox{0.55\columnwidth}{!}{%
    \begin{tabular}{c c c c c }
        \toprule
        \multirow{2}{*}{Dataset} & \multicolumn{2}{c}{NLL $\downarrow$} & \multicolumn{2}{c}{Error[m/$^{\circ}$] $\downarrow$} \\ 
        \cmidrule(lr){2-5} 
         & \textbf{VeLoc(Ours)} & DiffLoc & \textbf{VeLoc(Ours)} & DiffLoc \\
        \midrule
        NCLT   & \textbf{-8.70} & 6.87 & \textbf{1.02/2.29} & 1.19/2.31\\
        Oxford & \textbf{-8.56} & 6.95 & \textbf{3.42/0.66} & 3.53/0.72\\    
        \bottomrule
    \end{tabular}}
\end{table}

The NLL calculated at the GT pose quantifies the alignment between the predicted distribution and the GT pose distribution. 
VeLoc achieves significantly lower NLL values compared to DiffLoc on both datasets, which suggests that our method provides better distribution approximation.

\subsection{Localization Latency and Parameter Comparison}
\label{app:time_and_para}
In the main text, we compare VeLoc and DiffLoc in terms of sampling-step efficiency. To further examine the practical performance gap, we report the end-to-end time cost in \cref{tab:latency}, where feature extraction covers both range-image and voxel features, and iterative refinement is evaluated under 10 sampling steps. Notably, range-image features are reused between VeLoc and SPAR, significantly reducing the computational overhead, while SPAR itself only introduces the latency of pose encoding and feature fusion. The total end-to-end latency remains under 20 ms/sample, providing a safety margin for real-time deployment. Minor numerical differences across tables arise from separate evaluation runs and marginal latency fluctuations caused by GPU utilization and system overhead. Latency is measured with a batch size of 28.

\begin{table}[ht]
    \centering
    \caption{\textbf{Per-sample latency decomposition of VeLoc.}
    Mean processing time of each component (in ms) and total end-to-end latency are reported for the NCLT and Oxford datasets.}
    \label{tab:latency}
    \resizebox{\columnwidth}{!}{%
        \renewcommand{\arraystretch}{1}
        \begin{tabular}{c c c c c c}
            \toprule
            Dataset & Feature Extr. (scene) & Feature Extr. (geometry) & Iterative Refinement & SPAR & Total E2E \\
            \midrule
            NCLT   & 5.34 & 1.69 & 0.67 & 0.13 & 7.83 \\
            Oxford & 5.34 & 1.10 & 0.64 & 0.13 & 7.21 \\
            \bottomrule
        \end{tabular}
    }
\end{table}

In addition, we provide a more comprehensive efficiency comparison, covering FLOPs, MACs, NFEs, performance metrics, and actual latency, as reported in \cref{tab:efficiency_comparison}. 
We selected different NFE settings to maintain similar performance for fair comparison. 
As shown in \cref{tab:efficiency_comparison}, VeLoc achieves substantially higher overall inference efficiency.

\begin{table}[htbp]
  \centering
    \caption{\textbf{Comparison of computational complexity and pose accuracy.}
    FLOPs, MACs, number of function evaluations (NFEs), and mean translation (m) / rotation ($^\circ$) errors are reported for VeLoc and DiffLoc.}
  \label{tab:efficiency_comparison}
  \resizebox{0.65\columnwidth}{!}{%
  \begin{tabular}{ccccc}
    \toprule
    Method & FLOPs $\downarrow$ (G) & MACs $\downarrow$ (G) & NFEs $\downarrow$ & Performance $\uparrow$ (m/$^\circ$)\\
    \midrule
    DiffLoc & 50.66 & 25.33 & 15 & 3.51 / 0.72\\
    \textbf{VeLoc (Ours)} & \textbf{50.2} & \textbf{25.1} & \textbf{2} & \textbf{3.44 / 0.71}\\
    \bottomrule
  \end{tabular}
  }
\end{table}

\subsection{Failure Detection for Safe Deployment}
\label{app:failure_detection}
\begin{figure}[ht] 
    \centering 
    \includegraphics[width=0.55\columnwidth]{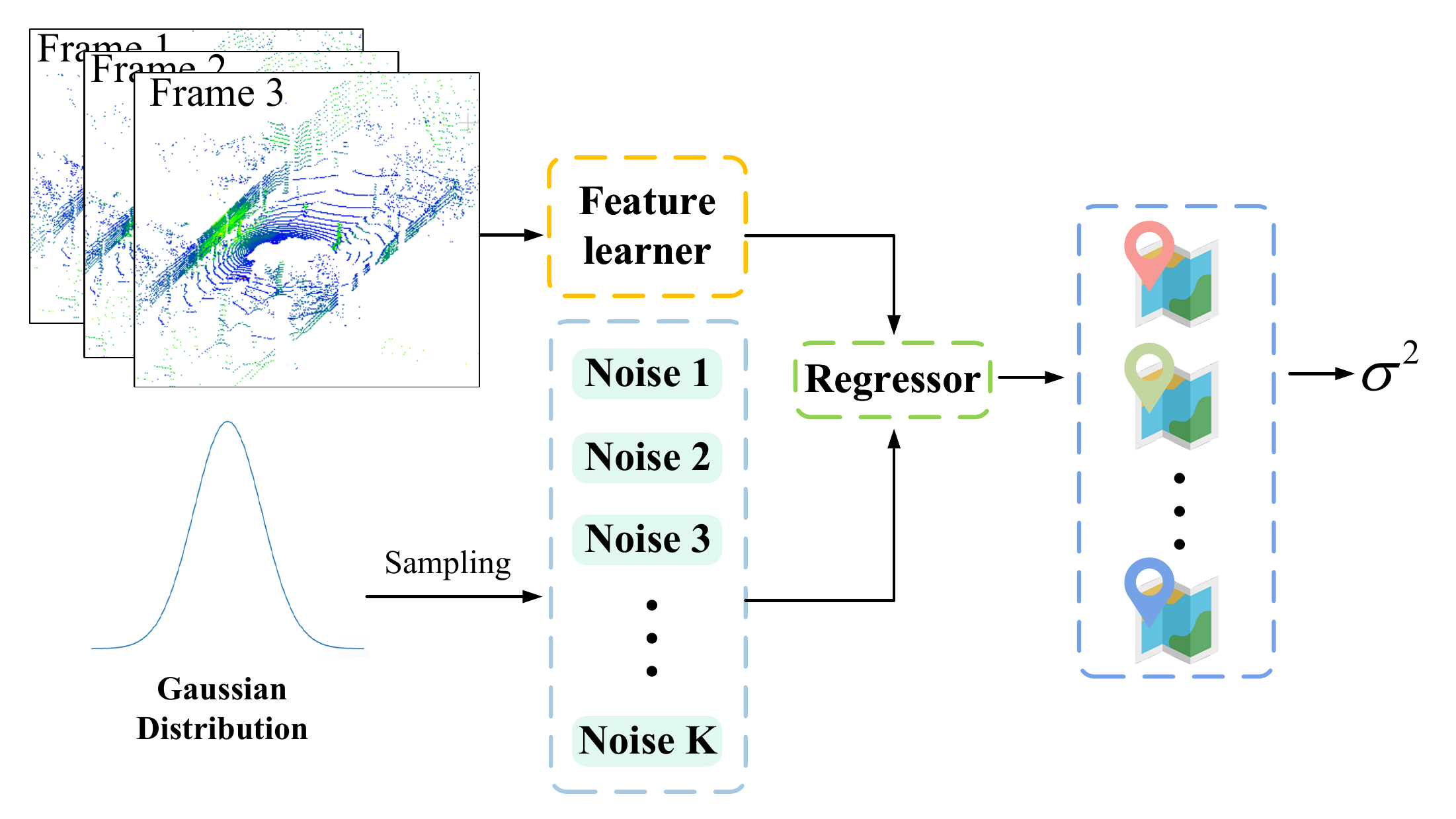} 
    \caption{\textbf{Uncertainty estimation workflow.} We fix the model parameters and calculate the variance of the generated results conditioned on the same input scan from different noise samples.
      }
    \label{fig:var_workflow}
\end{figure}

To illustrate the failure detection ability of our proposed SPAR module, we benchmark our method against variance baseline following prior works as shown in \cref{fig:var_workflow}.

\paragraph{Quantitative Analysis on Heavy-Tailed Distributions.}
SPAR is not primarily intended to improve the average localization accuracy, but to identify rare yet catastrophic outliers that dominate operational risk.
We therefore perform a stress-test on two selected heavy-tailed sequences, which provide a more meaningful testbed for evaluating SPAR.
\noindent\textbf{Metric definitions.}
\begin{itemize}
    \item \textbf{P95 and P99 translation errors.}
    The error threshold below which 95\% (99\%) of the frames fall,
    characterizing worst-case performance in the tail of the error distribution.

    \item \textbf{AUROC$_{10\text{m}}$ for failure detection.}
    Frames with translation error exceeding 10\,m are treated as failures,
    and the estimated uncertainty serves as the risk score.
    AUROC$_{10\text{m}}$ measures the probability that a randomly selected failure frame
    receives a higher risk score than a nominal one.

    \item \textbf{Recall @ 5\% Budget.}
    Since continuous false alarms are impermissible in real deployment,
    we limit the system to alarm on only the top 5\% of all frames,
    and evaluate whether severe trajectory drifts can be captured within this quota.
\end{itemize}

\begin{table}[htbp]
  \centering
  \caption{\textbf{Stress testing of SPAR on heavy-tailed sequences.} We report the 95th (P95) and 99th (P99) percentile translation errors to characterize the tail of the error distribution, together with extreme failure detection metrics.}
  \label{tab:tail_risk}
  \resizebox{\columnwidth}{!}{%
  \begin{tabular}{cccccc}
    \toprule
    Dataset & Heavy-tailed Sequence & P95 ATE (m) & P99 ATE (m) & AUROC$_{10\text{m}}$ $\uparrow$ & Recall @ 5\% Budget $\uparrow$ \\
    \midrule
    Oxford & \texttt{15-13-06-37} & 5.89 & 15.62 & 0.907 & 63.0\% \\
    NCLT   & \texttt{2012-05-26}  & 3.53 & 20.10 & 0.911 & 49.4\% \\
    \bottomrule
  \end{tabular}%
  }
\end{table}

As shown in \cref{tab:tail_risk}, both datasets exhibit pronounced heavy-tailed behavior, with P99 errors reaching 15.62m on Oxford and 20.10m on NCLT. 
Under these stress-test conditions, SPAR remains effective at identifying catastrophic failures, achieving AUROC values above 0.90 on both sequences. 
Moreover, under a strict 5\% alarm budget, SPAR successfully captures a substantial portion of the extreme outliers, recovering 63.0\% of catastrophic failures on Oxford and 49.4\% on NCLT. 
These results indicate that, while SPAR is not designed as a general-purpose detector for moderate localization errors, it provides strong practical utility in controlling tail risk.

\begin{figure}[ht]
  \centering
    \begin{subfigure}[t]{0.48\columnwidth}
    \centering
    \includegraphics[width=\textwidth]{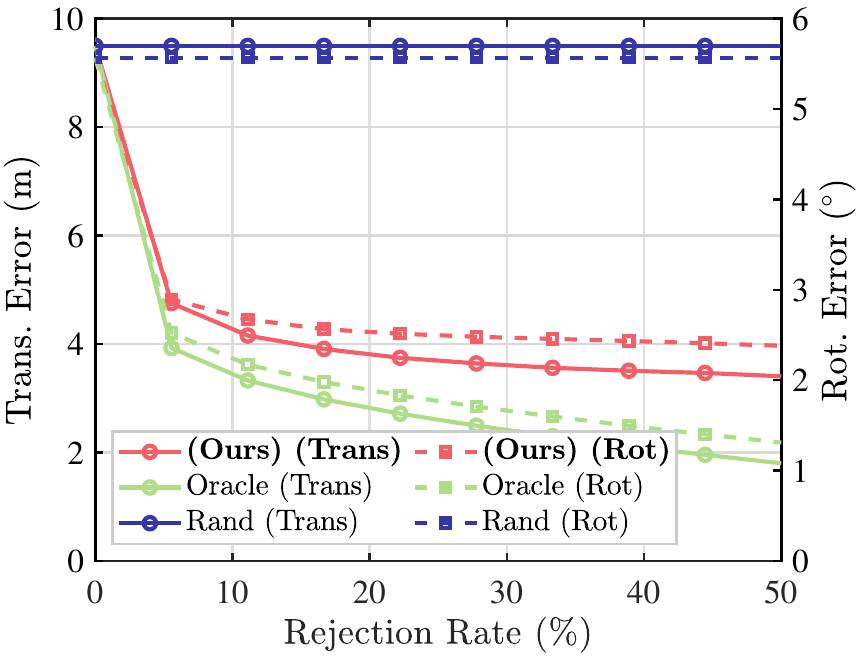}
    \caption{NCLT}
  \end{subfigure}
  \hfill 
  \begin{subfigure}[t]{0.48\columnwidth}
    \centering
    \includegraphics[width=\textwidth]{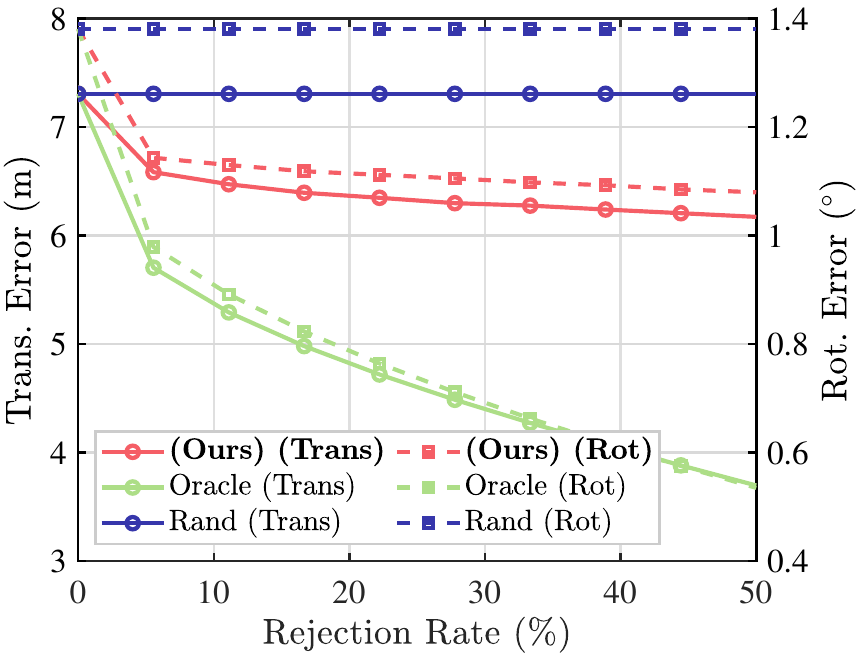}
    \caption{Oxford}
  \end{subfigure}
  \caption{\textbf{Error rejection curves on NIDALoc.} The solid lines and dashed lines denote translation (left Y-axis) and rotation  (right Y-axis) errors, respectively. 
  We benchmark our method against oracle and random (random rejection) on Oxford 15-13-06-37 trajectory and NCLT 2012-05-26 trajectory.
  Oracle denotes using actual error as confidence score, indicating theoretical lower bound.}
  \label{fig:nidaloc_sparse}
\end{figure}

\begin{figure}[ht]
  \centering
  \begin{subfigure}[t]{0.24\columnwidth}
    \centering
    \begin{tikzpicture}
    \node[anchor=south west, inner sep=0] (image3) at (0,0) {
    \includegraphics[width=\textwidth]{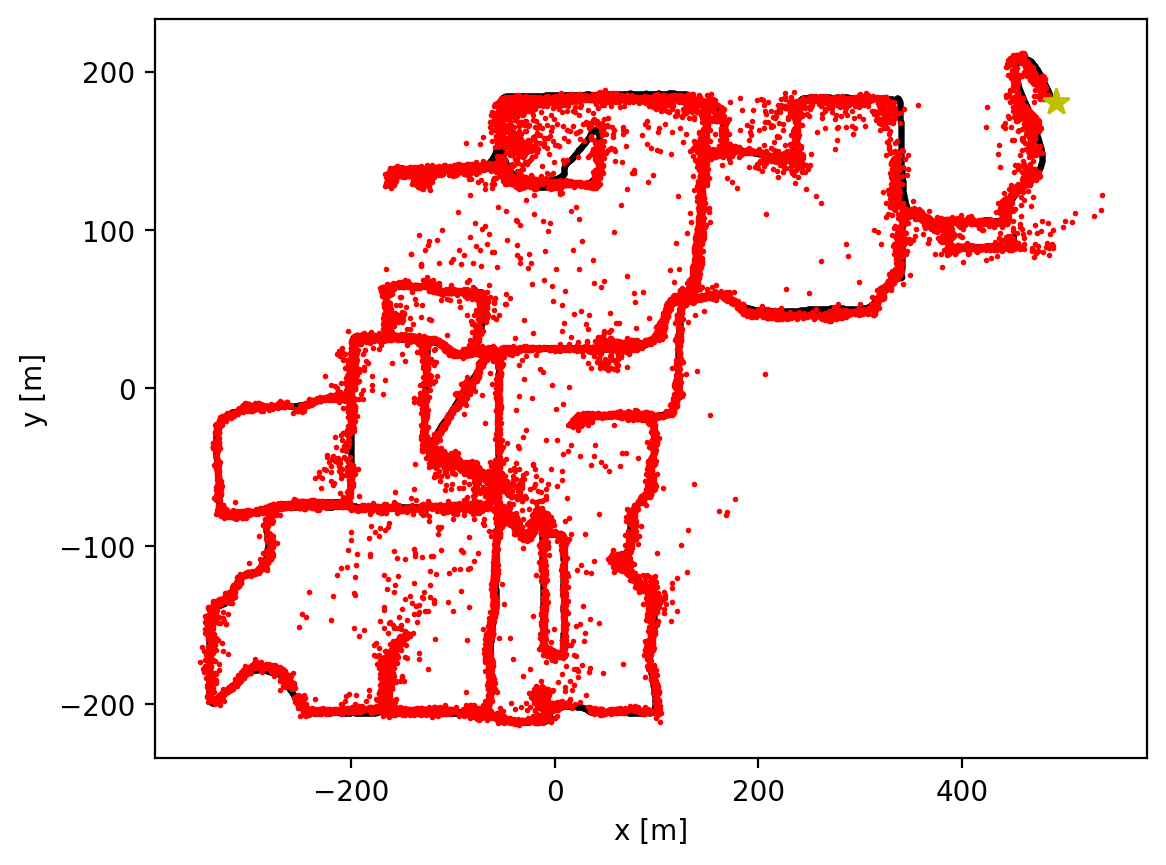}};
    \end{tikzpicture}
    \caption{NCLT w/o rejection}
  \end{subfigure}
  \hfill 
  \begin{subfigure}[t]{0.24\columnwidth}
    \centering
    \begin{tikzpicture}
    \node[anchor=south west, inner sep=0] (image4) at (0,0) {
    \includegraphics[width=\textwidth]{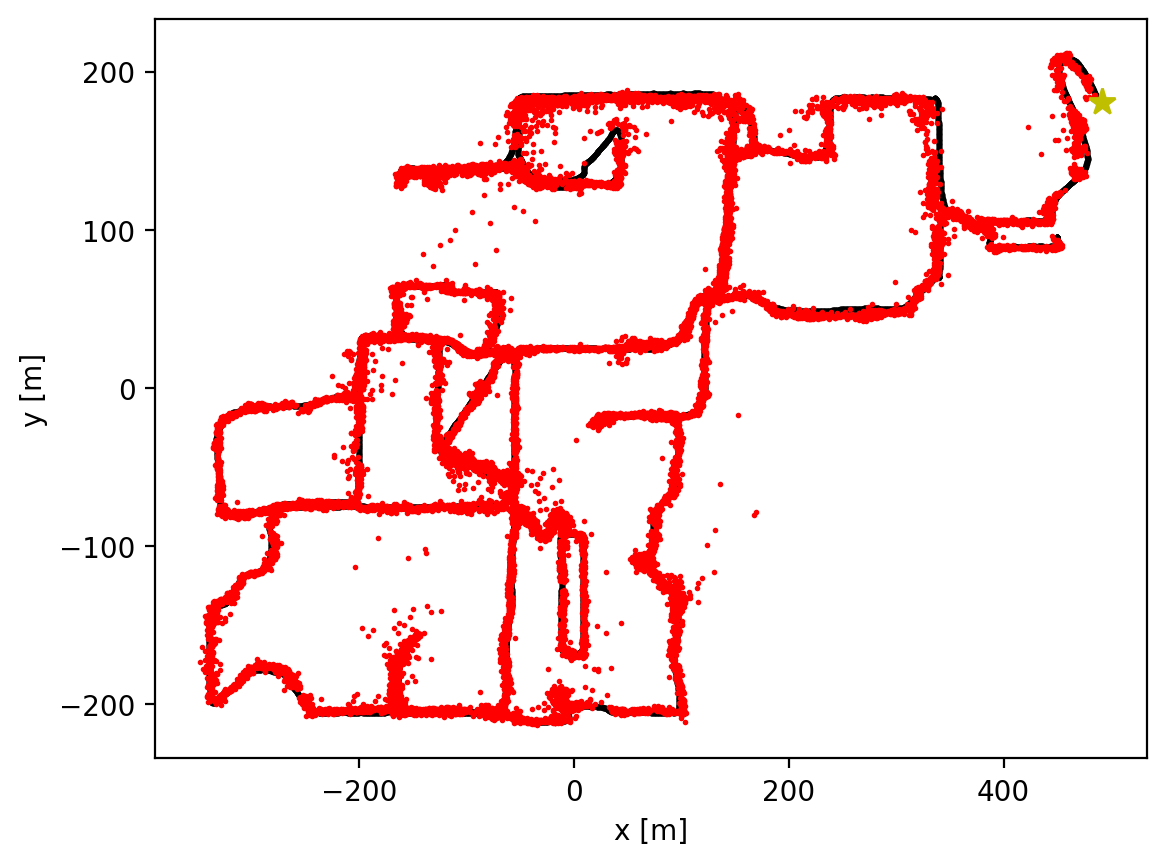}};
    \end{tikzpicture}
    \caption{NCLT w/ rejection}
  \end{subfigure}
  \hfill
  \begin{subfigure}[t]{0.24\columnwidth}
    \centering
    \begin{tikzpicture}
    \node[anchor=south west, inner sep=0] (image1) at (0,0) {
        \includegraphics[width=\textwidth]{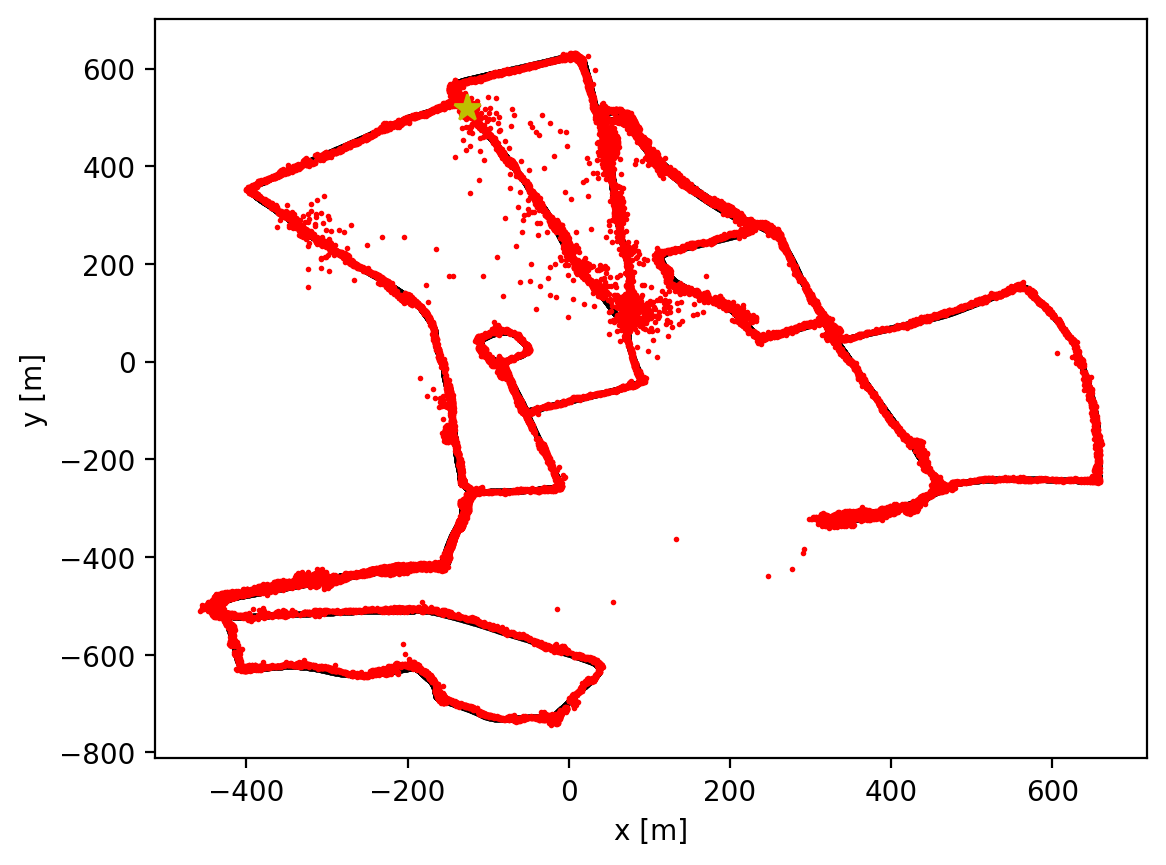}};
        \begin{scope}[x={(image1.south east)},y={(image1.north west)}] 
            \draw[myroyalblue, line width=1pt] (0.5, 0.7) circle (0.15); 
        \end{scope}
    \end{tikzpicture}
    \caption{Oxford w/o rejection}
  \end{subfigure}
  \hfill 
  \begin{subfigure}[t]{0.24\columnwidth}
    \centering
    \begin{tikzpicture}
    \node[anchor=south west, inner sep=0] (image2) at (0,0) {
        \includegraphics[width=\textwidth]{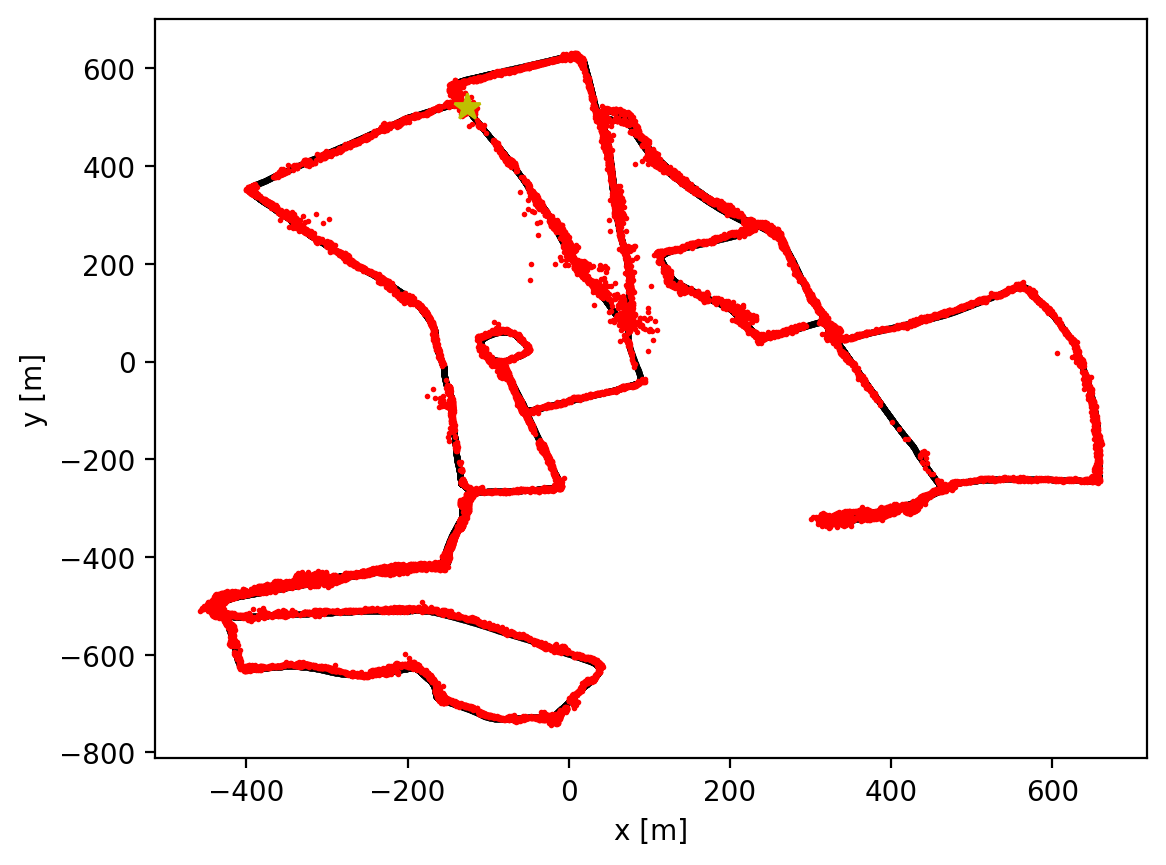}};
        \begin{scope}[x={(image2.south east)},y={(image2.north west)}] 
            \draw[myroyalblue, line width=1pt] (0.5, 0.7) circle (0.15); 
        \end{scope}
    \end{tikzpicture}
    \caption{Oxford w/ rejection}
  \end{subfigure}
  \hfill 
  \caption{\textbf{Trajectories visualization}. The trajectories of NIDALoc before and after the rejection on Oxford 15-13-06-37 trajectory and NCLT 2012-05-26 trajectory are shown.}
  \label{fig:nidaloc_rejection}
\end{figure}

\paragraph{Extended evaluation on NIDALoc.}
Similarly, beyond methods mentioned in the main paper, we extend our evaluation to NIDALoc\cite{yu2023nidaloc} using the same two test trajectories. 
Given the deterministic nature of NIDALoc and the absence of dropout layers, comparison with the variance-based baseline is excluded. 
The results are shown in \cref{fig:nidaloc_sparse} and \cref{fig:nidaloc_rejection}.
It is evident that the SPAR module effectively identifies and filters out erroneous predictions, thereby enhancing overall localization accuracy. 

\paragraph{Overall reliability comparison.}
Overall, based on further experiments conducted on VeLoc, DiffLoc, and NIDALoc, we validate the generalizability and localization-method agnostic nature of our proposed module. 
Based on these findings, we conclude that SPAR functions as a localization-method agnostic framework.
It successfully generalizes across different localization methods by constructing an implicit memory of the spatial structure of the target scene via scan-pose embedding alignment.
Our framework offers a versatile tool for enhancing system reliability. 
The explicit alignment capability enables direct, cross-method benchmarking, allowing SPAR to function as a decision-making supervisor in real-world applications, which can dynamically switch between different localization backbones to prioritize system safety.

Crucially, we emphasize that our method serves as a localization-method agnostic, plug-and-play module that requires no retraining or fine-tuning of the underlying localization backbone. 
Once trained on the target scene, it serves as an uncertainty estimator. 
This capability is particularly vital for deterministic architectures lacking stochastic layers (e.g., Dropout or BatchNorm), where conventional Monte Carlo sampling is inapplicable. 
Unlike alternative solutions that necessitate computationally expensive Deep Ensembles or complex Bayesian parameterization, our framework effectively mitigates these operational complexities.

\paragraph{Comparison with other uncertainty estimation methods.}
Beyond the comparisons in the main text, we further analyze additional uncertainty estimation approaches. 
As previously discussed, conventional methods can be categorized as follows.

Heuristic methods \cite{Wiles_2021_CVPR,jiang2025centra} typically attach task-specific uncertainty heads to a backbone network. 
These methods are generally not plug-and-play, as the heads take feature maps as input and are jointly optimized with the main task, making them tightly coupled with the localization architecture. 
Moreover, these heads are often designed under specific assumptions, such as particular pose representations and error metrics, which further limits their ability to generalize to localization models with different output formats. 
Consequently, adapting these methods to new models typically requires non-trivial redesign and retraining.

Distributional approaches \cite{zangeneh2024conditional,zangeneh2025quantifying,chen2024leveraging,li2025efficient} model prediction errors using parametric distributions. 
Such modeling is often motivated by empirical observations such as histogram fitting, rather than rigorous theoretical guarantees \cite{mena2021survey}. 
While errors may appear approximately Gaussian on specific benchmarks, there is generally no formal guarantee that localization errors strictly follow a predefined distributional family under broader conditions. 
Some methods further adopt evidence regression or predefined parametric forms to improve performance, which may make them less transferable across different models.

\begin{figure}[th]
    \centering
    \begin{subfigure}{0.31\textwidth}
        \centering
        \begin{tikzpicture}
        \node[anchor=south west, inner sep=0] (img1) at (0,0) {
        \includegraphics[width=\textwidth]{oxfordtrajectory_all.png}};
        \begin{scope}[x={(img1.south east)},y={(img1.north west)}]
            \draw[myroyalblue, line width=1pt] (0.3, 0.3) circle (0.15);
        \end{scope}
        \end{tikzpicture}
        \caption{\footnotesize \textbf{Original VeLoc}}
    \end{subfigure}
    \hfill
    \begin{subfigure}{0.31\textwidth}
        \centering
        \begin{tikzpicture}
        \node[anchor=south west, inner sep=0] (img2) at (0,0) {
        \includegraphics[width=\textwidth]{oxfordtrajectory_filtered_90.png}};
        \begin{scope}[x={(img2.south east)},y={(img2.north west)}]
            \draw[myroyalblue, line width=1pt] (0.3, 0.3) circle (0.15);
        \end{scope}
        \end{tikzpicture}
        \caption{\footnotesize \textbf{Original VeLoc} + \textcolor{pired}{\textbf{SPAR}} \textcolor{softblue}{\textbf{10\%}}}
    \end{subfigure}
    \hfill
    \begin{subfigure}{0.31\textwidth}
        \centering
        \begin{tikzpicture}
        \node[anchor=south west, inner sep=0] (img3) at (0,0) {
        \includegraphics[width=\textwidth]{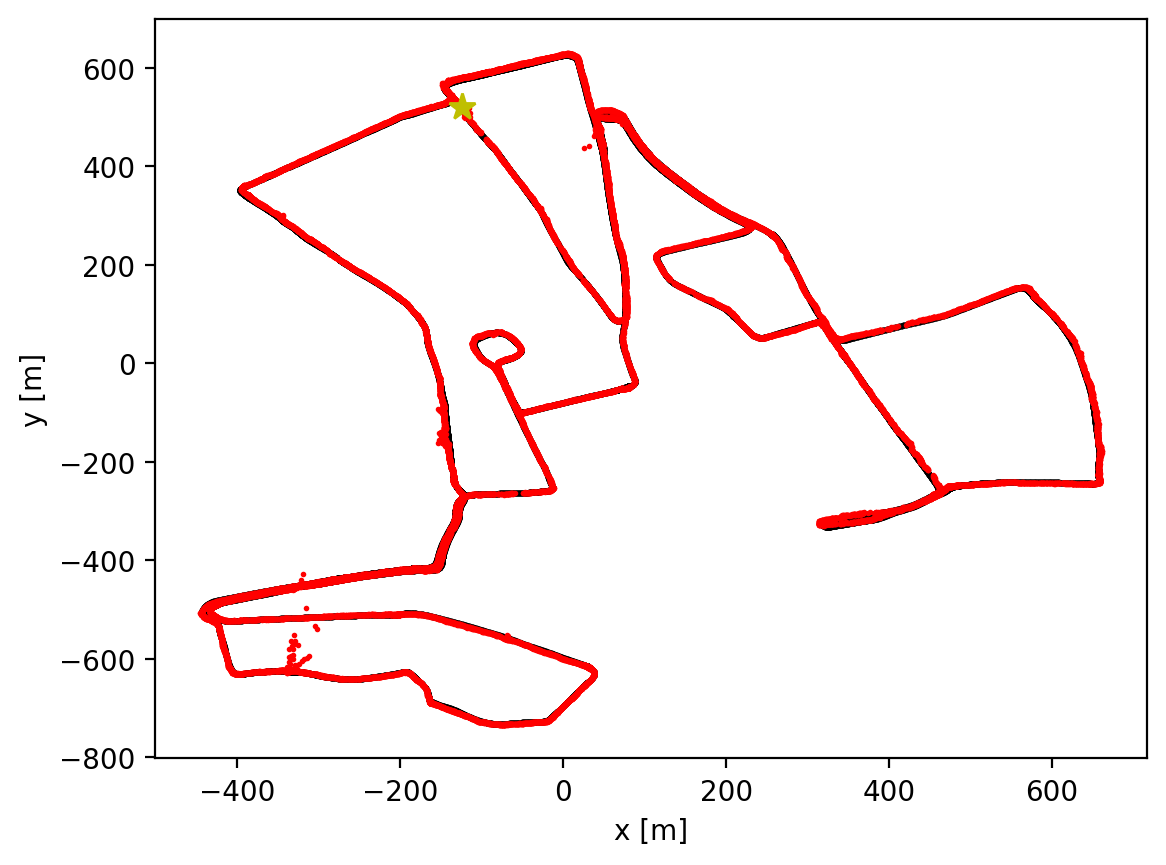}};
        \begin{scope}[x={(img3.south east)},y={(img3.north west)}]
            \draw[myroyalblue, line width=1pt] (0.3, 0.3) circle (0.15);
        \end{scope}
        \end{tikzpicture}
        \caption{\footnotesize \textbf{Original VeLoc} + \textcolor{pired}{Dropout} \textcolor{softblue}{\textbf{10\%}}}
    \end{subfigure}

    \vspace{0.15cm}

    \begin{subfigure}{0.31\textwidth}
        \centering
        \begin{tikzpicture}
        \node[anchor=south west, inner sep=0] (img4) at (0,0) {
        \includegraphics[width=\textwidth]{0526step10trajectory_allflow.png}};
        \begin{scope}[x={(img4.south east)},y={(img4.north west)}]
            \draw[myroyalblue, line width=1pt] (0.4, 0.7) circle (0.15);
        \end{scope}
        \end{tikzpicture}
        \caption{\footnotesize \textbf{Original VeLoc}}
    \end{subfigure}
    \hfill
    \begin{subfigure}{0.31\textwidth}
        \centering
        \begin{tikzpicture}
        \node[anchor=south west, inner sep=0] (img5) at (0,0) {
        \includegraphics[width=\textwidth]{0526_step10trajectory_filtered_98flow.png}};
        \begin{scope}[x={(img5.south east)},y={(img5.north west)}]
            \draw[myroyalblue, line width=1pt] (0.4, 0.7) circle (0.15);
        \end{scope}
        \end{tikzpicture}
        \caption{\footnotesize \textbf{Original VeLoc} + \textcolor{pired}{\textbf{SPAR}} \textcolor{softblue}{\textbf{2\%}}}
    \end{subfigure}
    \hfill
    \begin{subfigure}{0.31\textwidth}
        \centering
        \begin{tikzpicture}
        \node[anchor=south west, inner sep=0] (img6) at (0,0) {
        \includegraphics[width=\textwidth]{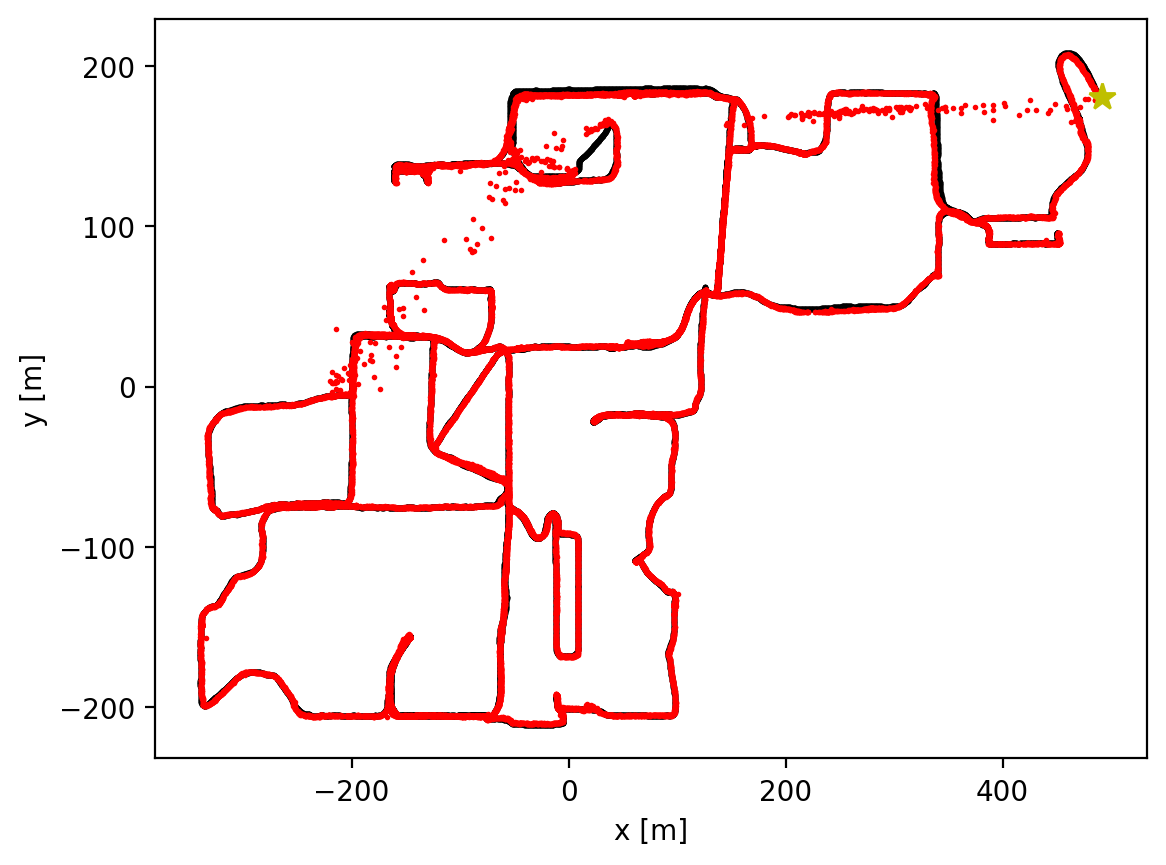}};
        \begin{scope}[x={(img6.south east)},y={(img6.north west)}]
            \draw[myroyalblue, line width=1pt] (0.4, 0.7) circle (0.15);
        \end{scope}
        \end{tikzpicture}
        \caption{\footnotesize \textbf{Original VeLoc} + \textcolor{pired}{Dropout} \textcolor{softblue}{\textbf{1\%}}}
    \end{subfigure}

    \caption{\textbf{Visualization of trajectory rejection on the Oxford (top) and NCLT (bottom) datasets.} The starting frame is marked by a star. The black and red lines represent the ground truth and the predicted paths, respectively. The \textcolor{softblue}{1\%}, \textcolor{softblue}{2\%}, or \textcolor{softblue}{10\%} samples with the lowest scores are rejected under different uncertainty estimation methods.}
    \label{fig:rejection_dp}
\end{figure}

Meanwhile, variance-based techniques such as MC dropout and deep ensembles require multiple stochastic forward passes, making them computationally expensive for real-time applications. 
Furthermore, MC dropout is not directly applicable to deterministic architectures without dropout layers. 
To nevertheless provide a competitive baseline, we adopt a post-hoc dropout approximation, which has been shown to be an effective alternative \cite{ledda2023dropout}. 
By injecting a dropout layer at test time with all other sources of randomness fixed, the variability stems exclusively from the injected dropout. 
Under this protocol, the variance derived from surrogate dropout substantially underperforms our SPAR module as shown in \cref{fig:rejection_dp}. 
Moreover, we observe that both the injection position and the dropout ratio still require careful tuning to achieve optimal performance. 

To summarize, SPAR enables uncertainty estimation in a single forward pass suitable for real-time deployment, without relying on model ensembles, thereby satisfying both efficiency and plug-and-play requirements.

\paragraph{Analysis of False Negatives in SPAR Training.}
\label{app:false_negative}
Contrastive learning treats all non-matched samples as negatives, but in place recognition a robot may revisit previously observed locations within one traversal, so geographically close scans can form false-negative pairs.
We note that SPAR adopts a strict one-positive formulation, where the GT pose is the only positive for each query, without any spatial filtering.
This design is justified by three complementary aspects.

\textbf{First}, the current frame is defined as the only positive sample for each query to maintain precise and unambiguous pose supervision. 
Treating nearby revisits as additional positives may introduce tolerance to pose discrepancies, which could weaken SPAR's intended discrimination of unreliable scan-pose alignments.

\textbf{Second}, we quantitatively assess the false-negative ratio by replaying the same batch-sampling and FIFO-update procedure used in training, thereby characterizing the actual negative-pair distribution.
For a batch of $B$ samples and $Q$ valid queue entries, each query's matched pose is the sole positive and the remaining $B+Q-1$ candidates are negatives. We validate revisits via the translation components (normalized coordinates are reversed to world coordinates in meters), and count a negative pair as a false negative if its 3D distance is below a threshold. Since directed logits are counted exactly as used by the loss, the ratio is:
\begin{equation}
    \frac{N_{\mathrm{FalseNeg,batch}} + N_{\mathrm{FalseNeg,queue}}}
    {B(B-1 + Q)}
    \label{eq:false_negative_ratio}
\end{equation}
As shown in \cref{tab:false_neg_stats}, false negatives within the 5\,m threshold account for fewer than $0.3\%$ of the candidates used for contrastive training, and the ratio remains negligible across different thresholds. Given such a marginal ratio, the strict one-positive formulation introduces negligible label noise.

\begin{table}[htbp]
    \centering
    \caption{Training-pair statistics on Oxford and NCLT, with false-negative ratios under  $5\,m$ distance thresholds.}
    \label{tab:false_neg_stats}
    \begin{tabular}{c c c c}
        \toprule
        Dataset & \makecell{Potential False-negative logits} & \makecell{Total negative logits} & Ratio \\
        \midrule
        Oxford & 220{,}726 & 74{,}453{,}176 & 0.2965\% \\
        NCLT   & 143{,}369 & 50{,}872{,}276 & 0.2818\% \\
        \bottomrule
    \end{tabular}
\end{table}

\textbf{Third}, the FIFO queue is a lightweight, standard, and dataset-agnostic mechanism; applying distance-based filtering would require an additional geometry-aware check over the dynamically formed $B(B-1+Q)$ candidate logits at every iteration, as well as threshold tuning per dataset.

In summary, the strict one-positive formulation preserves unambiguous pose supervision and keeps the pipeline simple and dataset-agnostic, while inducing negligible false-negative noise.
\textbf{Nevertheless}, explicit revisit-aware sampling remains an interesting direction, which we leave as a future extension.
\subsection{Score-Error Alignment Verification}
\label{app:score-error-alignment-verification}

\begin{figure}[ht]
  \centering
  \begin{subfigure}[t]{0.3\columnwidth}
    \centering
    \includegraphics[width=\textwidth]{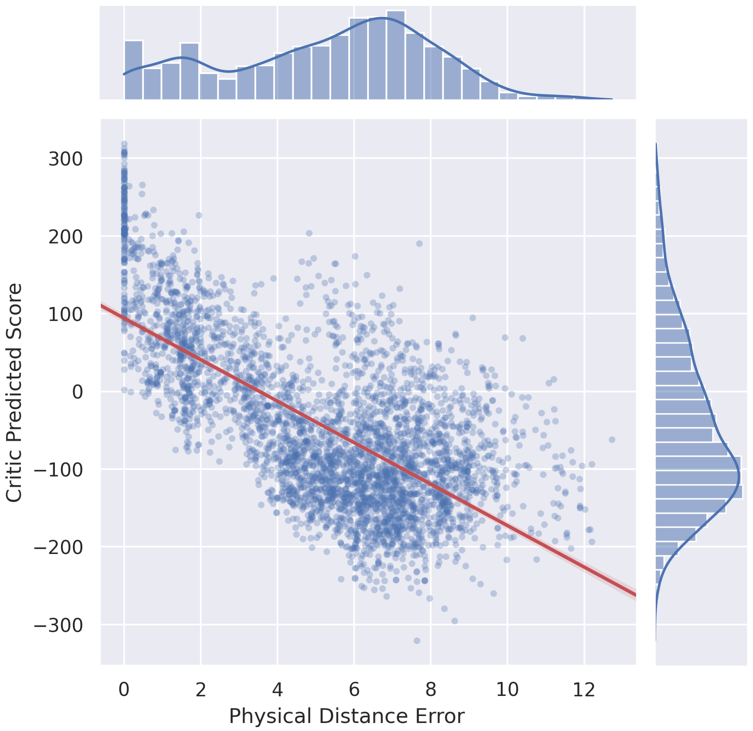}
    \caption{Oxford}
  \end{subfigure}
  \hspace{1cm} 
  \begin{subfigure}[t]{0.3\columnwidth}
    \centering
    \includegraphics[width=\textwidth]{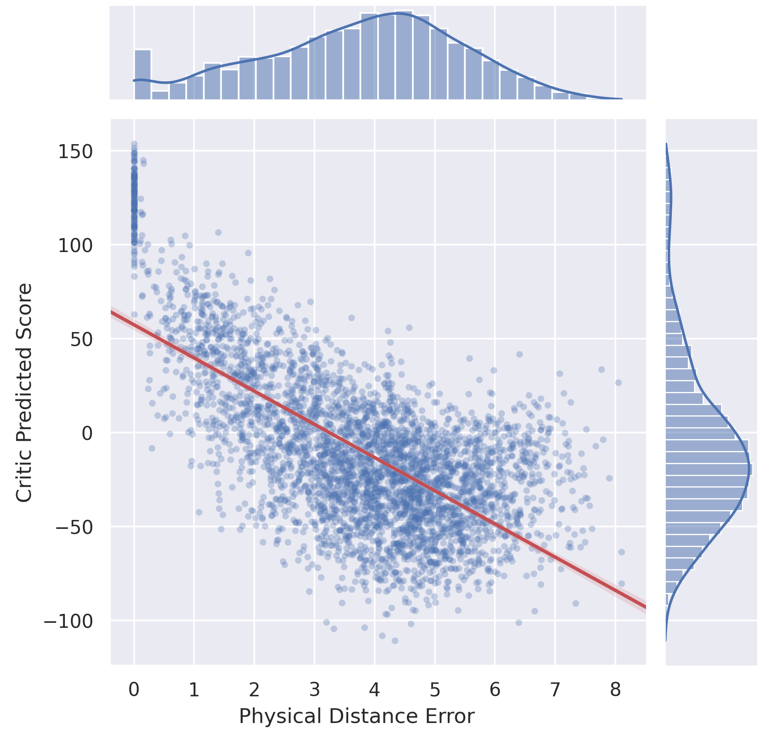}
    \caption{NCLT}
  \end{subfigure}
  \caption{\textbf{Correlation visualization. }We visualize the correlation between physical distance error and predicted scores. (a) shows performance on the Oxford dataset, and (b) shows performance on the NCLT dataset.
  The red solid line indicates the linear regression fit.
  The marginal density plots reveal the distribution of pose errors and scores.
  }
  \label{fig:linearperformance_combined}
\end{figure}

As discussed in the main paper, beyond merely rejecting unreliable candidates, a reliable uncertainty estimator should produce confidence scores that are negatively correlated with the pose error. 
To empirically validate the interpretability and reliability of the proposed scoring mechanism, we visualize the relationship between the predicted scores and the ground truth physical distance errors in \cref{fig:linearperformance_combined}. 

We calculate the pose error following \cite{hinterstoisser2012model} as in the main paper. 
We correlate the predicted scores with the average point distance error. 
In both cases, the joint distribution exhibits a negative correlation relationship, where higher confidence scores consistently correspond to lower geometric errors. 
The linear regression fit (indicated by the red solid line) confirms a negative correlation, suggesting that the learned metric effectively reflects the magnitude of pose error. 
This property is crucial for practical applications, as it allows for more informed decision-making based on the predicted confidence levels.


\subsection{Multi-scale discrimination evaluation.}
\label{sec:exp_discrimination}
\begin{figure}[htbp] 
    \centering 
    \includegraphics[width=0.5\columnwidth]{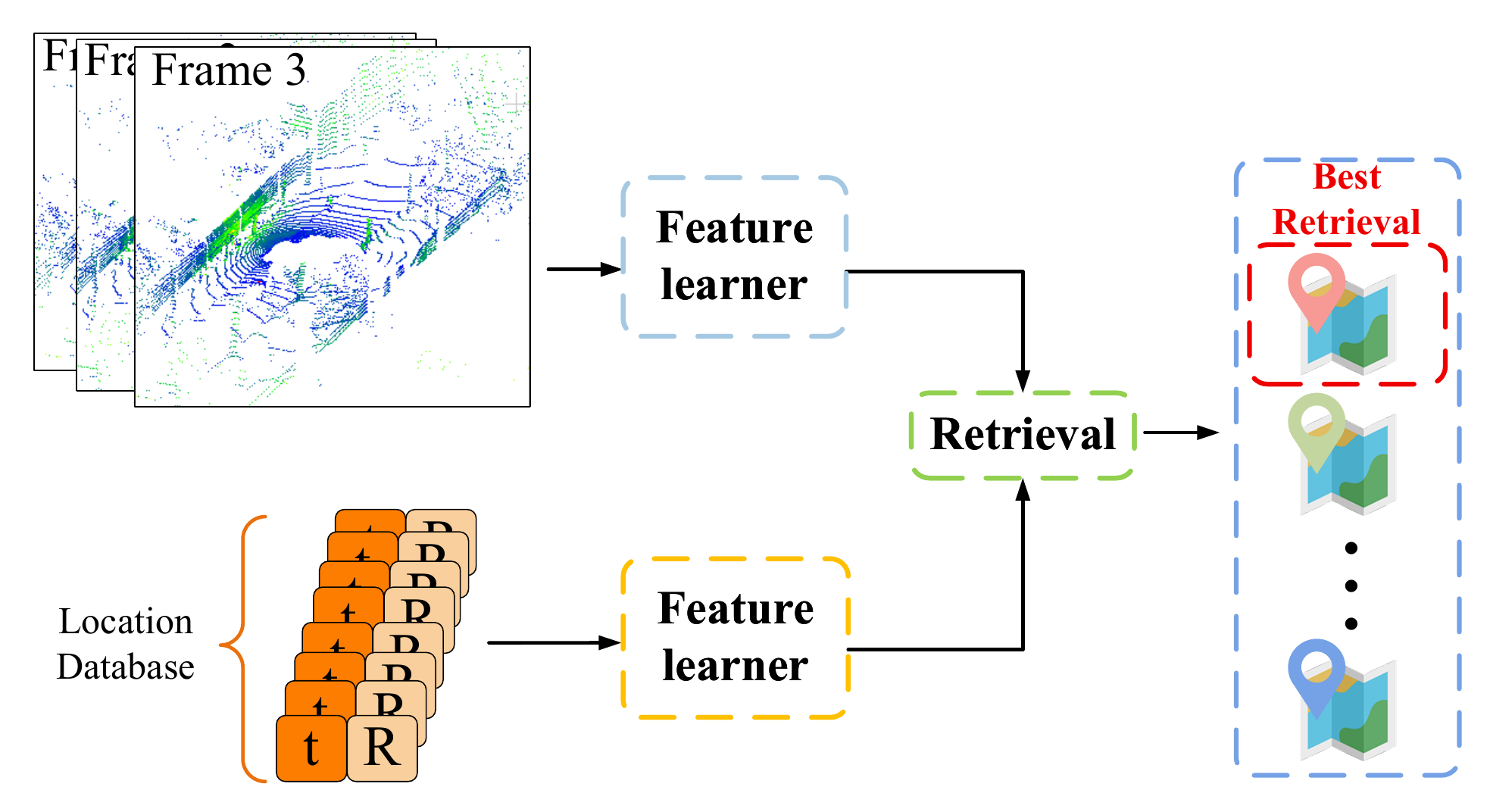} 
    \caption{\textbf{The overall pipeline of using SPAR for place recognition.} The localization database is extremely lightweight and easy to maintain.}
    \label{fig:pr_pipeline}
\end{figure}

The SPAR module's ability to align pose and scan features inspires us to use it for map-database-free place recognition.
The overall pipeline is shown in \cref{fig:pr_pipeline}.

Additionally, it enables local discrimination for accuracy refinement beyond safe deployment assurance as shown in \cref{tab:placerecognition}.
Unlike prior methods\cite{uy2018pointnetvlad,xia2021soe} which rely on explicit submaps, SPAR operates on a lightweight pose database.
We construct the database using the poses from all training scans and adopt retrieval thresholds of $5$m for NCLT and $25$m for Oxford\cite{vivanco2023geoclip,xia2021soe}.
For local discrimination, we generate 19 hard negatives by adding Gaussian perturbations with $\sigma_t=0.05$ in normalized translation coordinates and $\sigma_r=0.02$ in quaternion-log rotation coordinates.
Unlike the coarse threshold-based metric used in place recognition, we adopt a stricter metric and directly recall the highest-scoring candidate, which requires distinguishing minimal geometric differences.

\begin{table}[ht]
    \centering
     \caption{\textbf{Place recognition and local discrimination performance.} Recall@$k$ ($\uparrow$) of global retrieval (Global, $k \in \{1,5,10\}$) and fine-grained verification (Local, $k \in \{1,3,5\}$).}
    \label{tab:placerecognition}
    \resizebox{0.5\columnwidth}{!}{%
    \begin{tabular}{c c c}
    \toprule
    \multicolumn{3}{c}{\textbf{Global}} \\
    \midrule
    metric & Oxford & NCLT \\
    \midrule
    R@1  & 94.74 & 91.11 \\
    R@5  & 95.47 & 97.01 \\
    R@10 & 95.90 & 98.06 \\
    \bottomrule
    \end{tabular}%
    \hspace{6pt}
    \begin{tabular}{c c c}
    \toprule
    \multicolumn{3}{c}{\textbf{Local}} \\
    \midrule
    metric & Oxford & NCLT \\
    \midrule
    R@1 & 68.64 & 79.70 \\
    R@3 & 89.75 & 96.89 \\
    R@5 & 95.55 & 99.10 \\
    \bottomrule
    \end{tabular}%
    }
\end{table}

For place recognition, SPAR achieves robust R@1 scores of 91.11\% and 94.74\% for NCLT and Oxford datasets, respectively. 
While our results are slightly inferior to SOTA place recognition methods, we emphasize that our approach requires a lightweight pose database rather than burdensome map database.
For fine-grained local discrimination, SPAR achieves a Top-1 Recall of 79.70\% on NCLT and 68.64\% on Oxford in this challenging task.
The high Top-3 Recall shows that SPAR can reliably pick out the correct pose from similar candidates, validating the ability to distinguish minimal geometric differences.

\paragraph{Ablation Study}
We conduct ablation studies to comprehensively validate the effectiveness of our proposed training strategy as shown in \cref{tab:lossablation}.
The overall results suggest that all components are essential for optimal performance, where the full configuration obtains the optimal performance balance across all metrics. 

\begin{table}[ht]
    \centering
    \caption{\textbf{Ablation study of different loss components.} 
    \textbf{Best} and \underline{second-best} results are shown.
    }
    \label{tab:lossablation}
    \setlength{\tabcolsep}{1.5pt} 
    \resizebox{0.7\columnwidth}{!}{
        \begin{tabular}{cccc|ccc|ccc}
            \toprule
            \multirow{2}{*}{$\mathcal{L}^{\text{inter}}_{\text{info}}$} & 
            \multirow{2}{*}{$\mathcal{L}^{\text{inter}}_{\text{rank}}$} & 
            \multirow{2}{*}{$\mathcal{L}^{\text{intra}}_{\text{info}}$} & 
            \multirow{2}{*}{$\mathcal{L}^{\text{intra}}_{\text{rank}}$} & 
            \multicolumn{3}{c}{Oxford} & 
            \multicolumn{3}{c}{NCLT} \\
            
            \cmidrule(lr){5-7} \cmidrule(lr){8-10}
            
             & & & & 
             Global $\uparrow$ & Local $\uparrow$ & Pearson $\downarrow$ & 
             Global $\uparrow$ & Local $\uparrow$ & Pearson $\downarrow$ \\
            \midrule
            
            \checkmark & & & & 
            75.63 & 61.17 & -0.4480 & 
            81.39 & 70.67 & -0.3159 \\
            
            \checkmark & \checkmark & & & 
            84.17 & 64.24 & \underline{-0.5893} & 
            85.04 & 74.47 & \underline{-0.5347} \\
            
            \checkmark & \checkmark & \checkmark & & 
            \underline{91.25} & \underline{67.75} & -0.5803 & 
            \underline{90.40} & \underline{79.33} & -0.4050 \\
            
            \checkmark & \checkmark & \checkmark & \checkmark & 
            \textbf{94.74} & \textbf{68.64} & \textbf{-0.6890} & 
            \textbf{91.11} & \textbf{79.70} & \textbf{-0.6856} \\
            
            \bottomrule
        \end{tabular}
    }
\end{table}

Based on the ablation results presented in \cref{tab:lossablation}, we validate the effectiveness of the proposed composite loss function on the NCLT and Oxford datasets. 
We establish a baseline by employing only the inter-scan contrastive loss $\mathcal{L}^{\text{inter}}_{\text{infonce}}$. 
While this configuration achieves coarse scan-pose alignment, it exhibits the lowest performance across all metrics.
To explicitly supervise the score-error correlation, we incorporate the inter-scan ranking loss $\mathcal{L}^{\text{inter}}_{\text{rank}}$, resulting in significant improvements. 
Specifically, the Pearson correlation on NCLT improves markedly from -0.3159 to -0.5347, demonstrating that ranking constraints are crucial for aligning confidence scores with pose errors.

To further enhance fine-grained discrimination, we introduce $\mathcal{L}^{\text{intra}}_{\text{infonce}}$, leading to a substantial gain in retrieval accuracy. 
Notably, the global recall on the Oxford dataset increases by approximately 7\% (reaching 91.25\%), indicating that the effective utilization of hard negative mining enhances detail discrimination.
Finally, the full model, which integrates the intra-scan ranking loss $\mathcal{L}^{\text{intra}}_{\text{rank}}$, achieves the best performance across all metrics. 
This configuration yields the most reliable uncertainty estimation, evidenced by the strongest negative Pearson coefficients and high recall rates on both tasks. 
In summary, these four components are complementary, collectively ensuring both high precision in localization and reliability in uncertainty quantification.

\subsection{Discussion and Limitations.}
\label{app:limitation}
We explicitly acknowledge that while SPAR is effective at capturing catastrophic outliers, it exhibits limited sensitivity to moderate localization drift (e.g., $<5$m). This behavior stems from both the characteristics of the training data and a system-level design trade-off.

First, from a data perspective, the spatial resolution of the contrastive alignment is naturally limited. Given the scale of the training trajectories (around 10km per sequence) and the relatively large inter-frame distances typical of vehicle-mounted data collection, capturing fine-grained metric variations is challenging. Furthermore, the inherent ground-truth noise in large-scale datasets such as Oxford further limits the model's ability to reliably penalize micro-errors during training.

Second, this insensitivity also reflects an important design trade-off in the current formulation. SPAR is inherently more useful on sequences that contain heavy-tailed failures and macro-topological mismatches. Conversely, on highly stable and precise trajectories where extreme errors are rare, its discriminative advantage is naturally reduced, since there are fewer severe mismatches to detect.

In future work, we plan to address this limitation by exploring a hierarchical uncertainty framework. By coupling SPAR's macro-topological failure detection with traditional micro-level variance estimation, we aim to provide a more comprehensive safeguard that is sensitive to both local trajectory drift and catastrophic structural mismatches.
We will also investigate more explicitly distance-aware hard-negative sampling to improve sensitivity to small drifts while preserving robustness to large failures.

In addition, we acknowledge that our localization method has not yet achieved the best performance on the Oxford dataset. In future work, we will further optimize the network design, refine the Oxford ground truth~\cite{li2023sgloc}, and aim to achieve state-of-the-art performance. We also note here that our method employs a one-positive formulation, and explicit revisit-aware sampling remains an interesting direction, which we leave as a future extension.

\subsection{Visualization}
\label{app:visualization}
In the main text, to ensure a fair performance comparison, we uniformly adopted the optimal sampling step following DiffLoc baseline. However, our VeLoc method can localize within extremely low steps. 
Furthermore, the performance disparity between DiffLoc and VeLoc becomes even more pronounced when considering the jitter between adjacent frames.

\begin{figure}[ht]
    \centering

    \begin{subfigure}{0.03\textwidth}
        \centering
        \raisebox{1.5cm}{\rotatebox{90}{\textbf{NCLT}}}
    \end{subfigure}
    \begin{subfigure}[t]{0.44\textwidth}
        \centering
        \includegraphics[width=\textwidth]{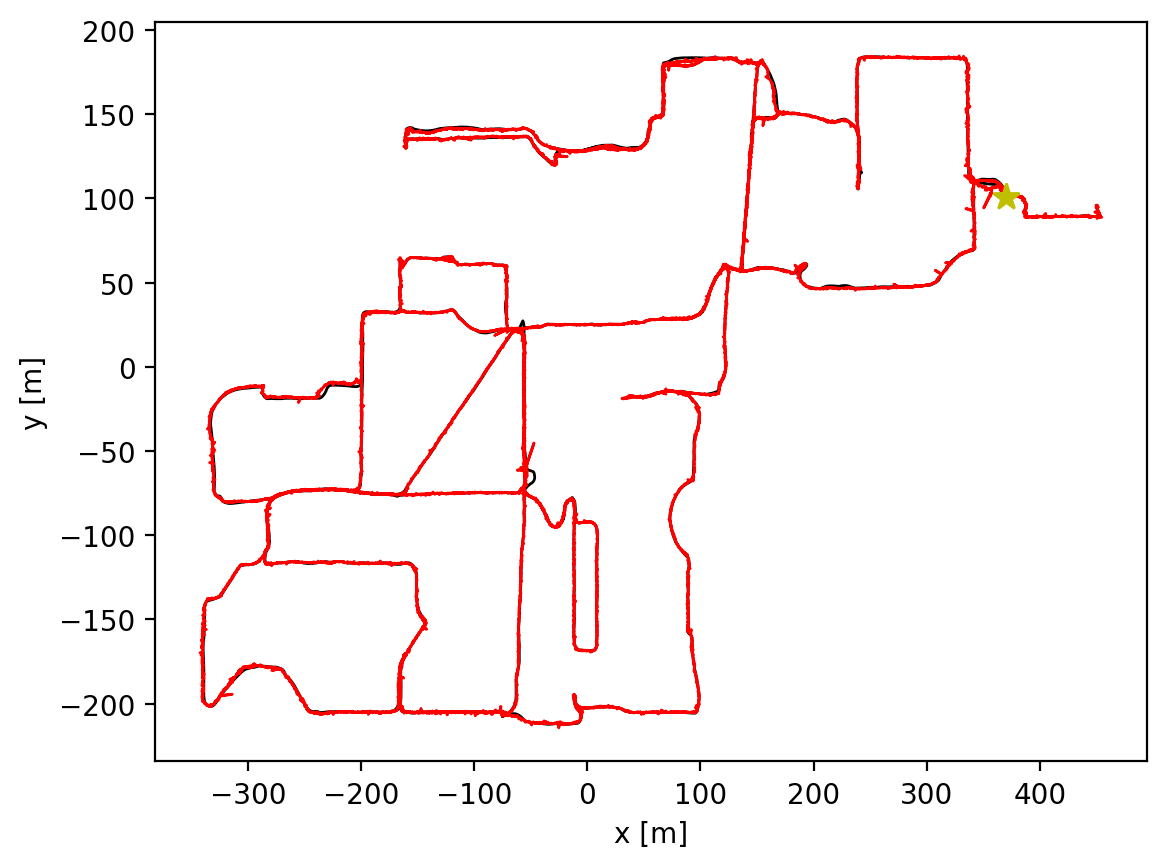}
        \caption{VeLoc}
    \end{subfigure}
    \hfill
    \begin{subfigure}[t]{0.44\textwidth}
        \centering
        \includegraphics[width=\textwidth]{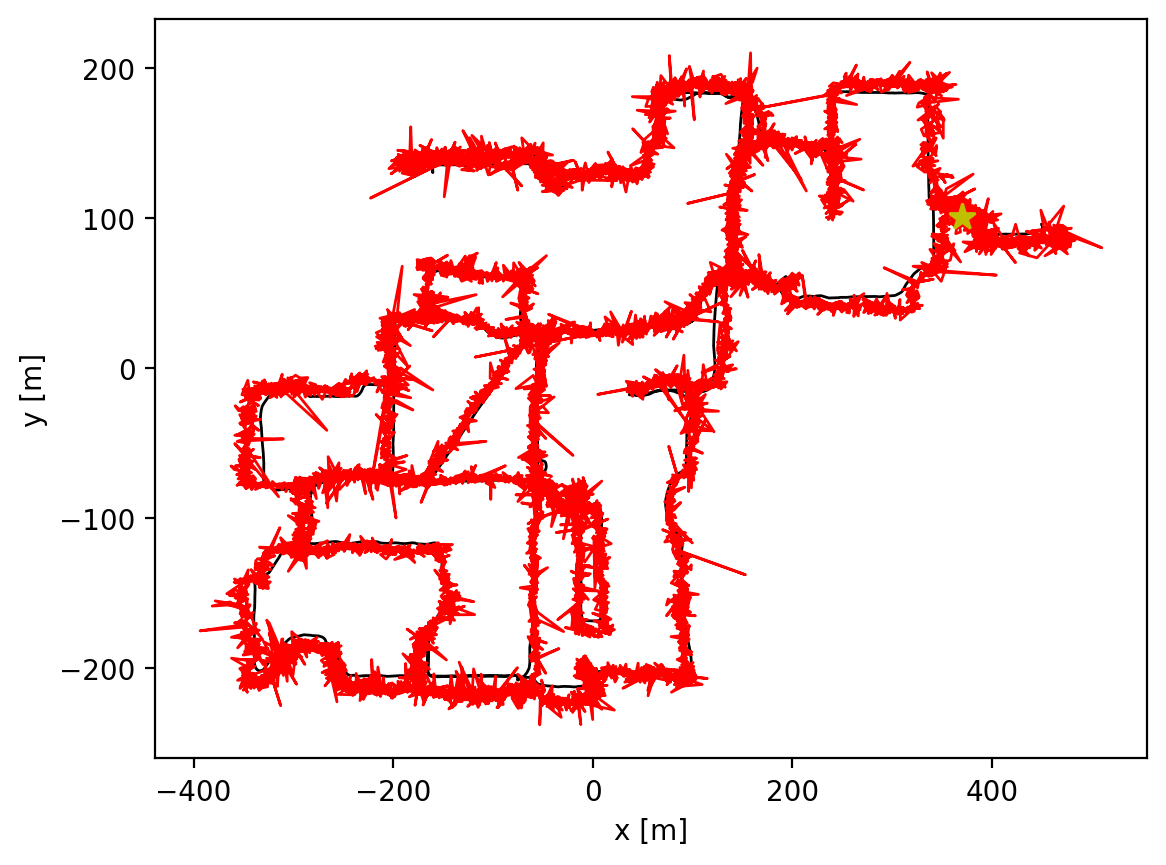}
        \caption{DiffLoc}
    \end{subfigure}

    \begin{subfigure}{0.03\textwidth}
        \centering
        \raisebox{1.5cm}{\rotatebox{90}{\textbf{Oxford}}}
    \end{subfigure}
    \begin{subfigure}[t]{0.44\textwidth}
        \centering
        \includegraphics[width=\textwidth]{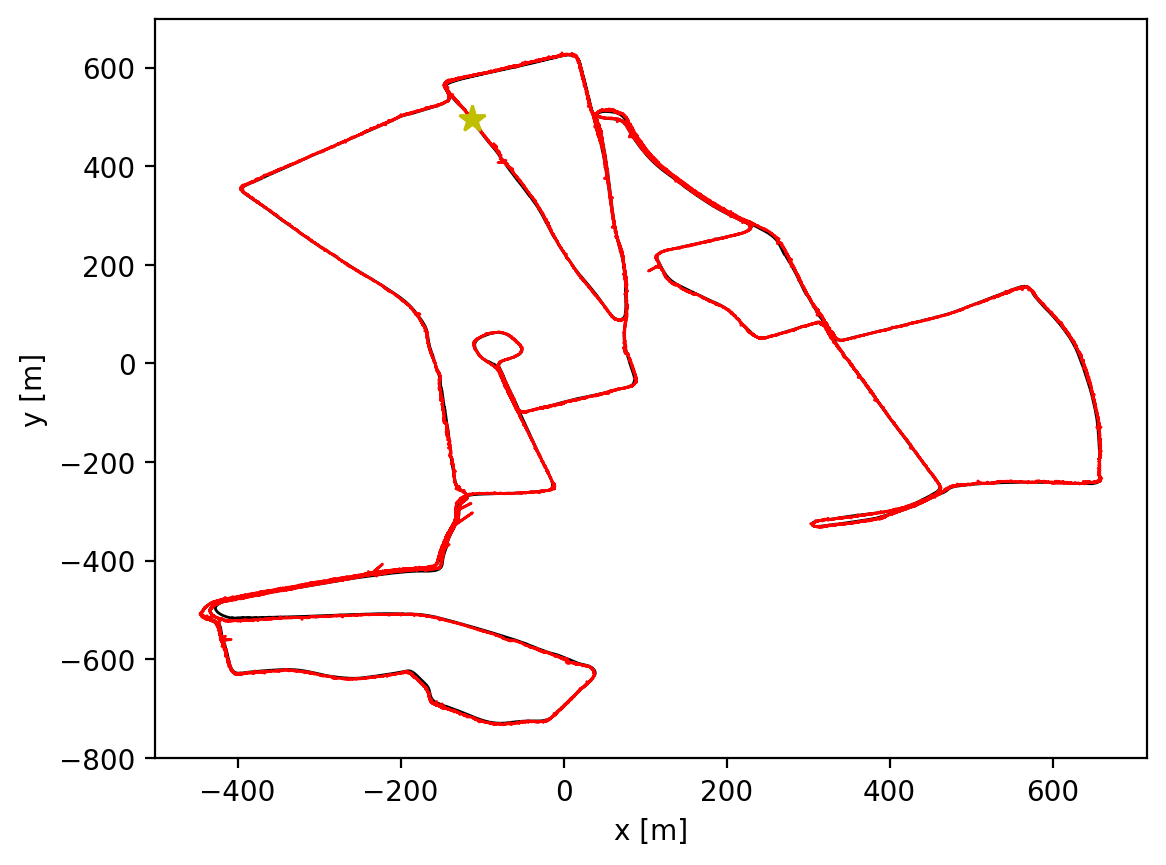}
        \caption{VeLoc}
    \end{subfigure}
    \hfill
    \begin{subfigure}[t]{0.44\textwidth}
        \centering
        \includegraphics[width=\textwidth]{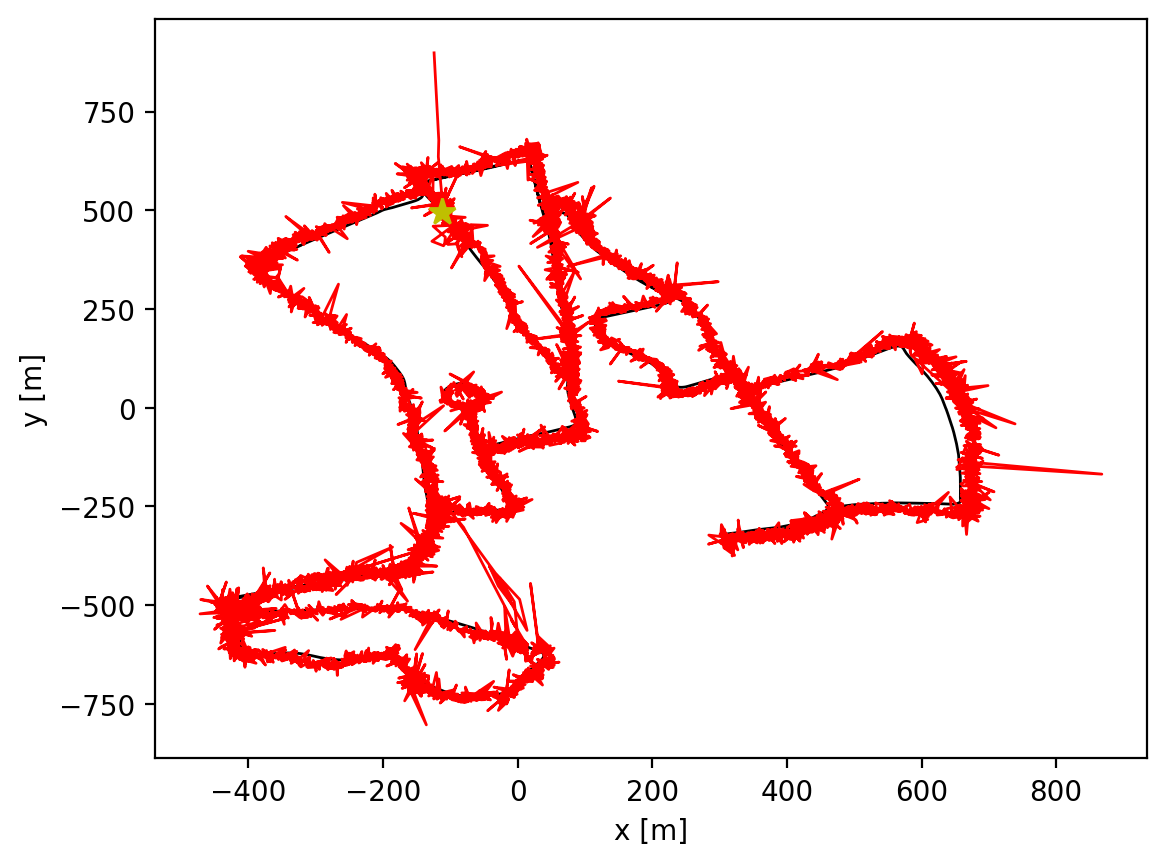}
        \caption{DiffLoc}
    \end{subfigure}

    \caption{\textbf{Visualization on the NCLT and Oxford datasets.} The first row shows results on NCLT, and the second row shows results on Oxford. The starting frame is marked by a star. Both methods are benchmarked under 2 sampling steps. DiffLoc exhibits clear perturbations and drifting around the ground truth.}
    \label{fig:trajectory_vis_2x2}
\end{figure}

\begin{figure}[p]
    \centering
    \begin{subfigure}{0.03\textwidth}
        \centering
        \raisebox{1.5cm}{\rotatebox{90}{\textbf{15-13-06-37}}} 
    \end{subfigure}
    \hfill
    \begin{subfigure}{0.24\textwidth}
      \centering
      \includegraphics[width=\linewidth]{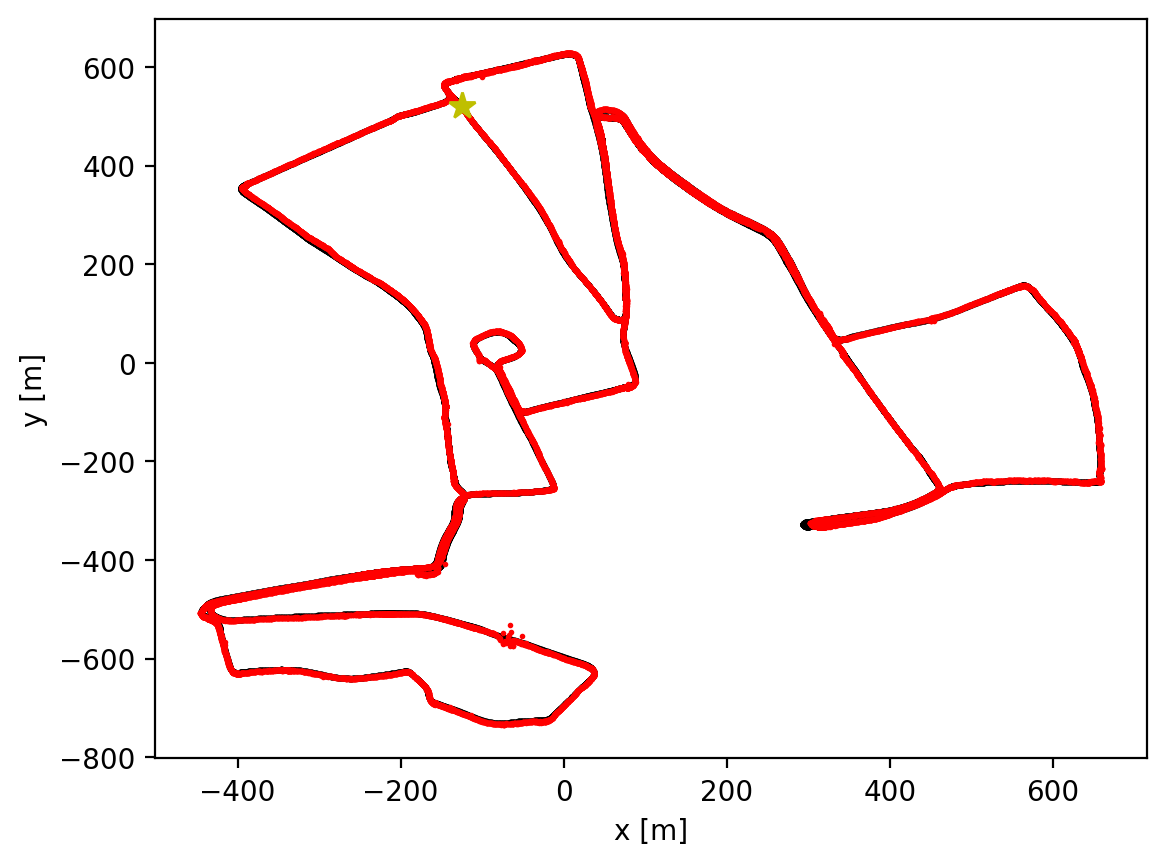};
      \caption{\footnotesize \textcolor{pired}{\textbf{VeLoc(Ours)}} (\textcolor{softblue}{\textbf{3.30}}/\textcolor{softblue}{\textbf{0.92}})}
    \end{subfigure}\hfill
    \begin{subfigure}{0.24\textwidth}
      \centering
      \includegraphics[width=\linewidth]{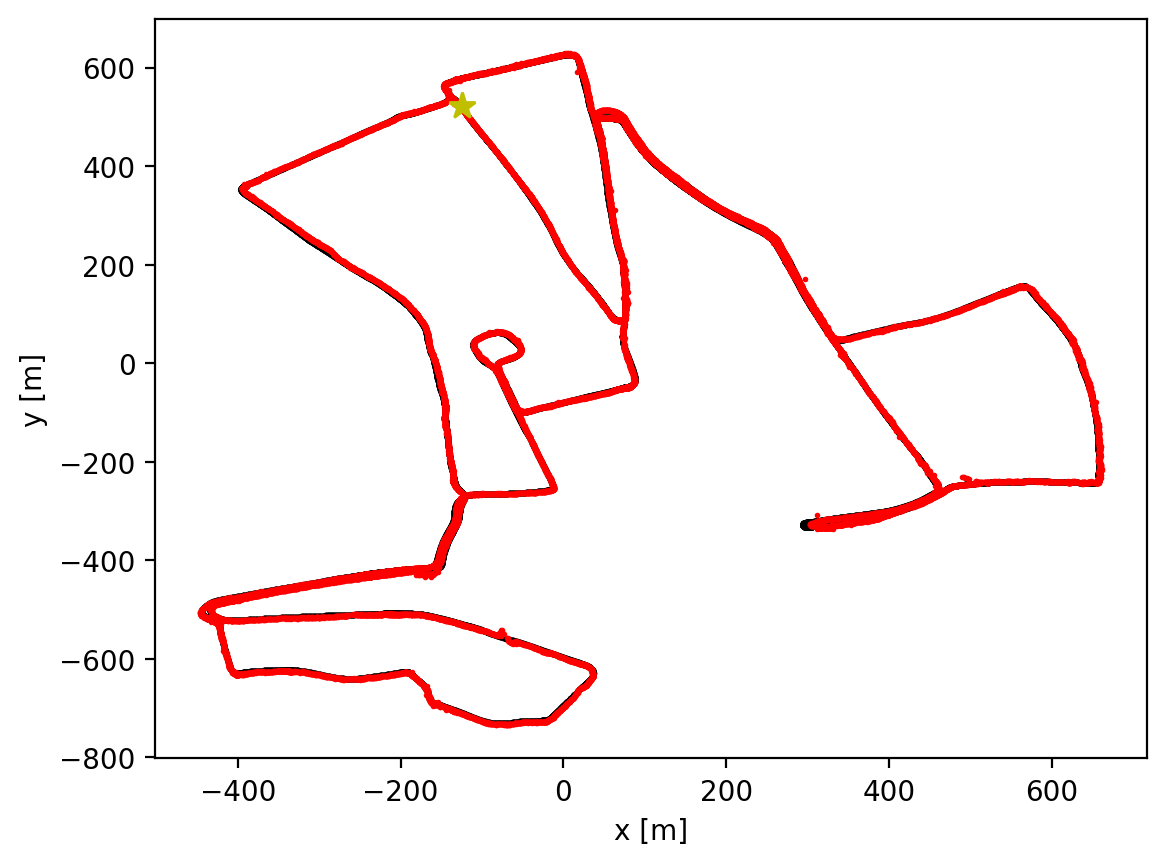};
      \caption{\footnotesize DiffLoc (3.57/\textcolor{pired}{\textbf{0.88}})}
    \end{subfigure}\hfill
    \begin{subfigure}{0.24\textwidth}
        \centering
        \includegraphics[width=\textwidth]{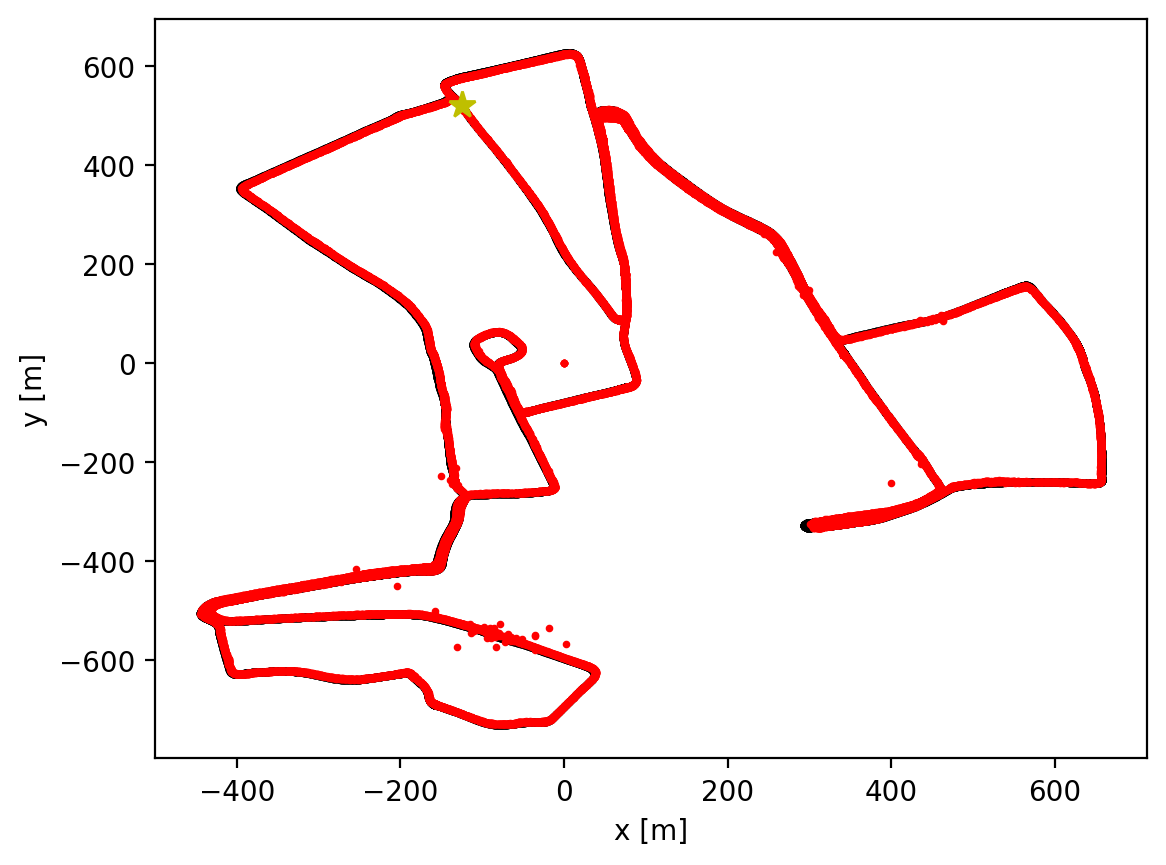}
        \caption{\footnotesize SGLoc (\textcolor{pired}{\textbf{3.01}}/1.91)}
    \end{subfigure}\hfill
    \begin{subfigure}{0.24\textwidth}
        \centering
        \includegraphics[width=\textwidth]{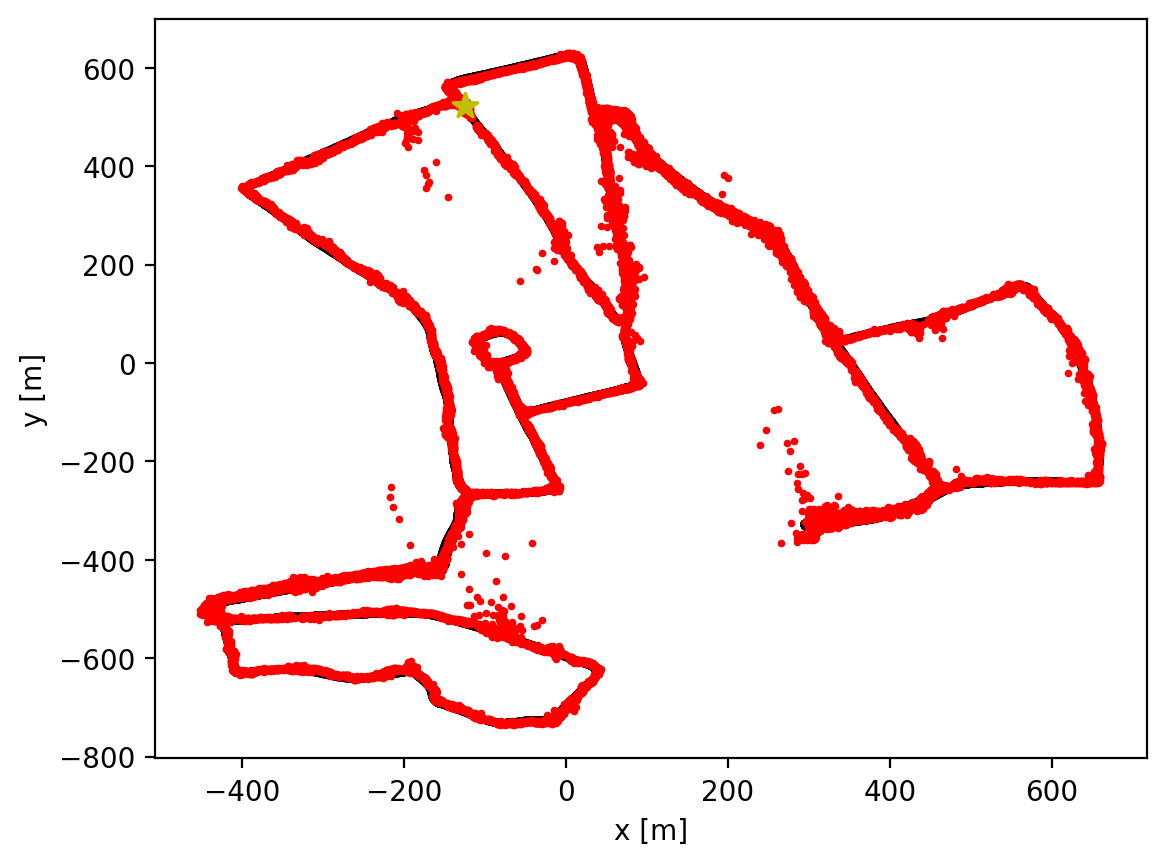}
        \caption{\footnotesize NIDALoc (5.45/1.40)}
    \end{subfigure}
    
    \par\bigskip 

    \begin{subfigure}{0.03\textwidth}
        \centering
        \raisebox{1.5cm}{\rotatebox{90}{\textbf{17-13-26-39}}} 
    \end{subfigure}
    \hfill
    \begin{subfigure}{0.24\textwidth}
      \centering
      \includegraphics[width=\linewidth]{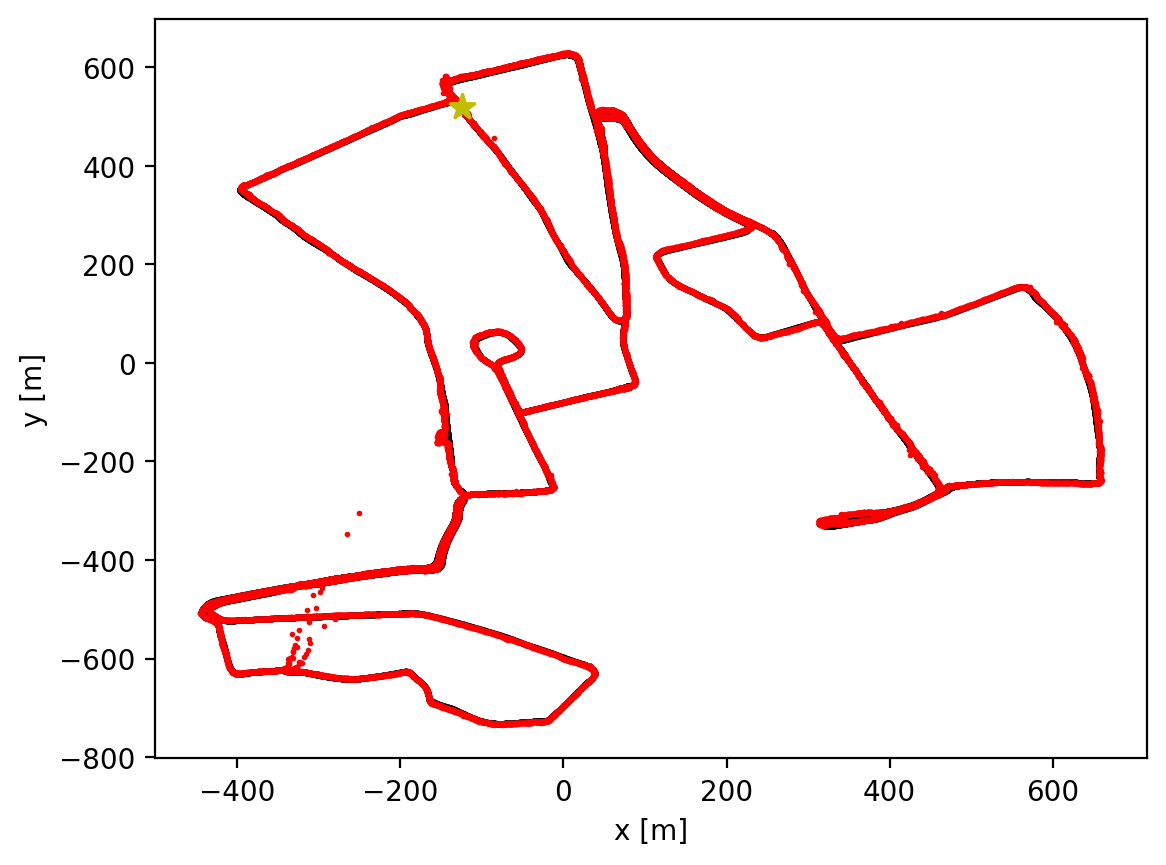};
      \caption{\footnotesize \textcolor{pired}{\textbf{VeLoc(Ours)}} (\textcolor{softblue}{\textbf{3.76}}/\textcolor{pired}{\textbf{0.62}})}
    \end{subfigure}\hfill
    \begin{subfigure}{0.24\textwidth}
      \centering
      \includegraphics[width=\linewidth]{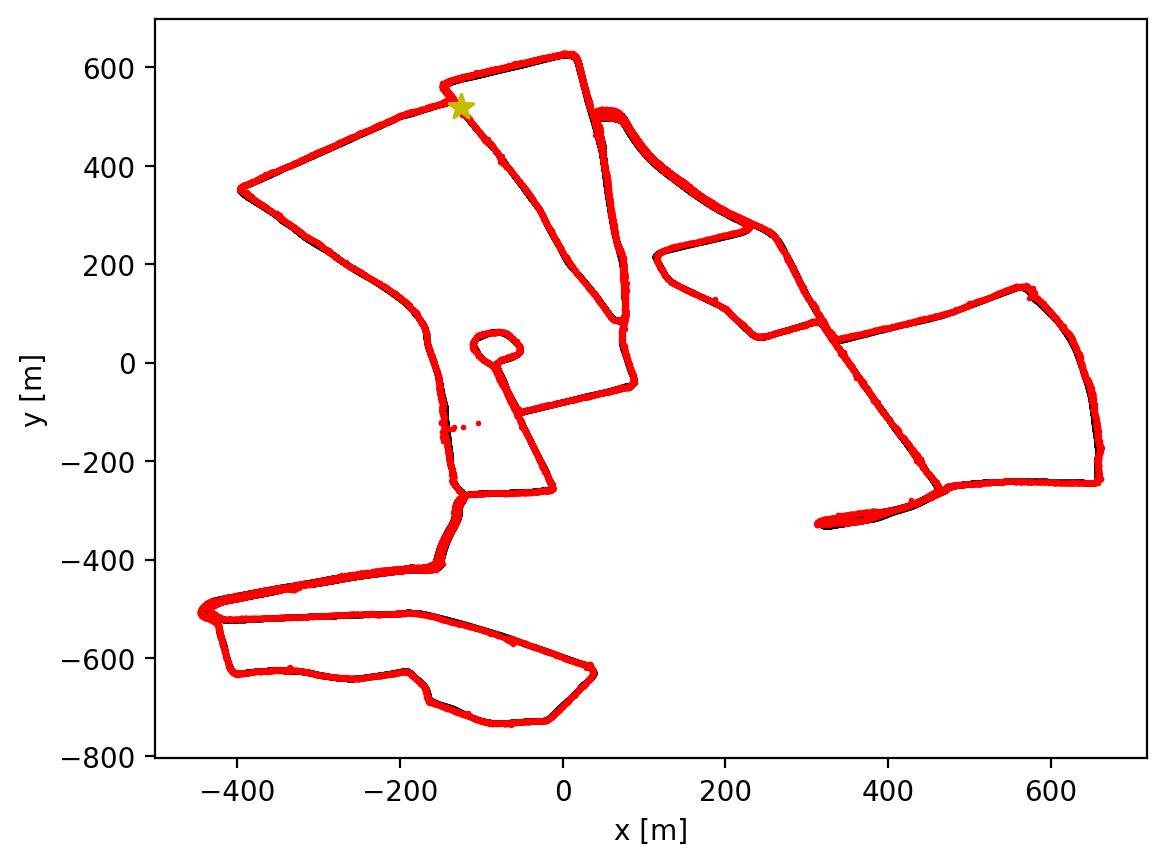};
      \caption{\footnotesize DiffLoc \textcolor{softblue}{\textbf{(3.65/0.68}})}
    \end{subfigure}\hfill
    \begin{subfigure}{0.24\textwidth}
        \centering
        \includegraphics[width=\textwidth]{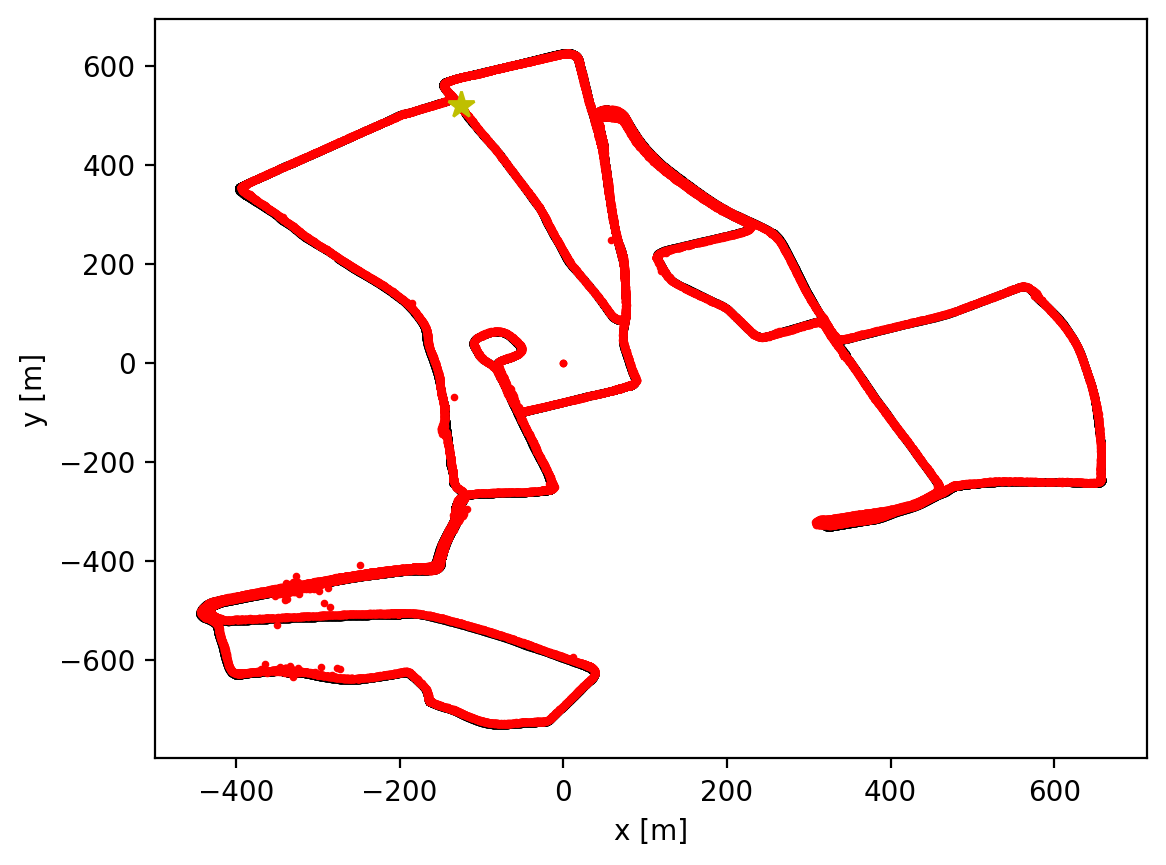}
        \caption{\footnotesize SGLoc (4.07/2.07)}
    \end{subfigure}\hfill
    \begin{subfigure}{0.24\textwidth}
        \centering
        \includegraphics[width=\textwidth]{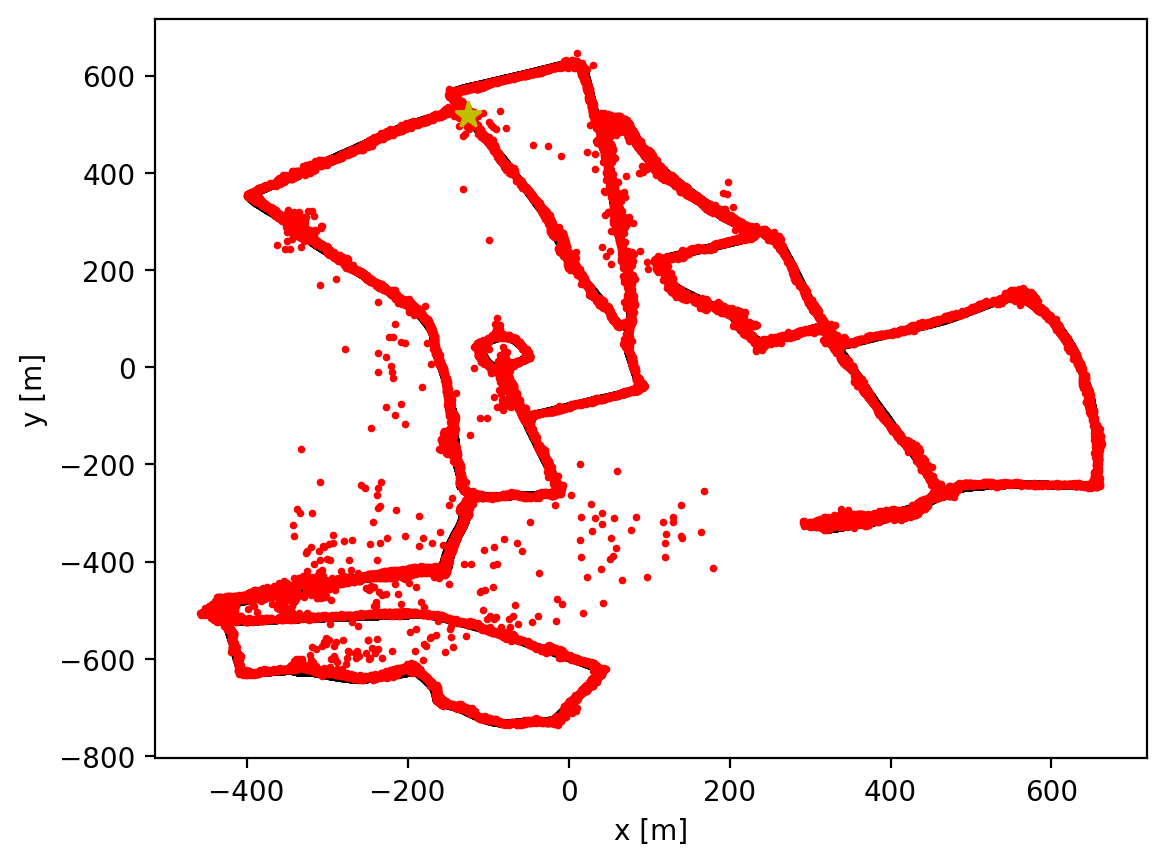}
        \caption{\footnotesize NIDALoc (7.63/1.56)}
    \end{subfigure}
    
    \par\bigskip 

    \begin{subfigure}{0.03\textwidth}
        \centering
        \raisebox{1.5cm}{\rotatebox{90}{\textbf{17-14-03-00}}} 
    \end{subfigure}
    \hfill
    \begin{subfigure}{0.24\textwidth}
      \centering
      \includegraphics[width=\linewidth]{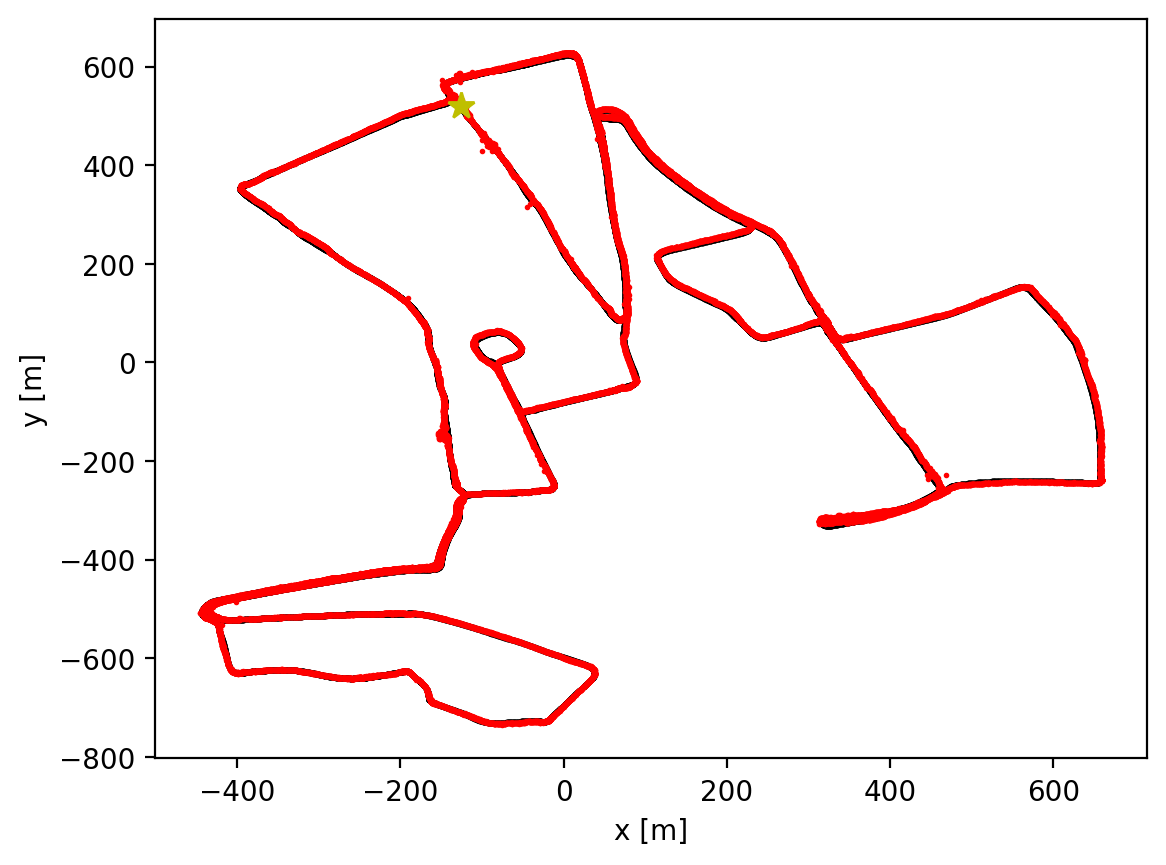};
      \caption{\footnotesize \textcolor{pired}{\textbf{VeLoc(Ours)}} (\textcolor{softblue}{\textbf{3.94}}/\textcolor{pired}{\textbf{0.59}})}
    \end{subfigure}\hfill
    \begin{subfigure}{0.24\textwidth}
      \centering
      \includegraphics[width=\linewidth]{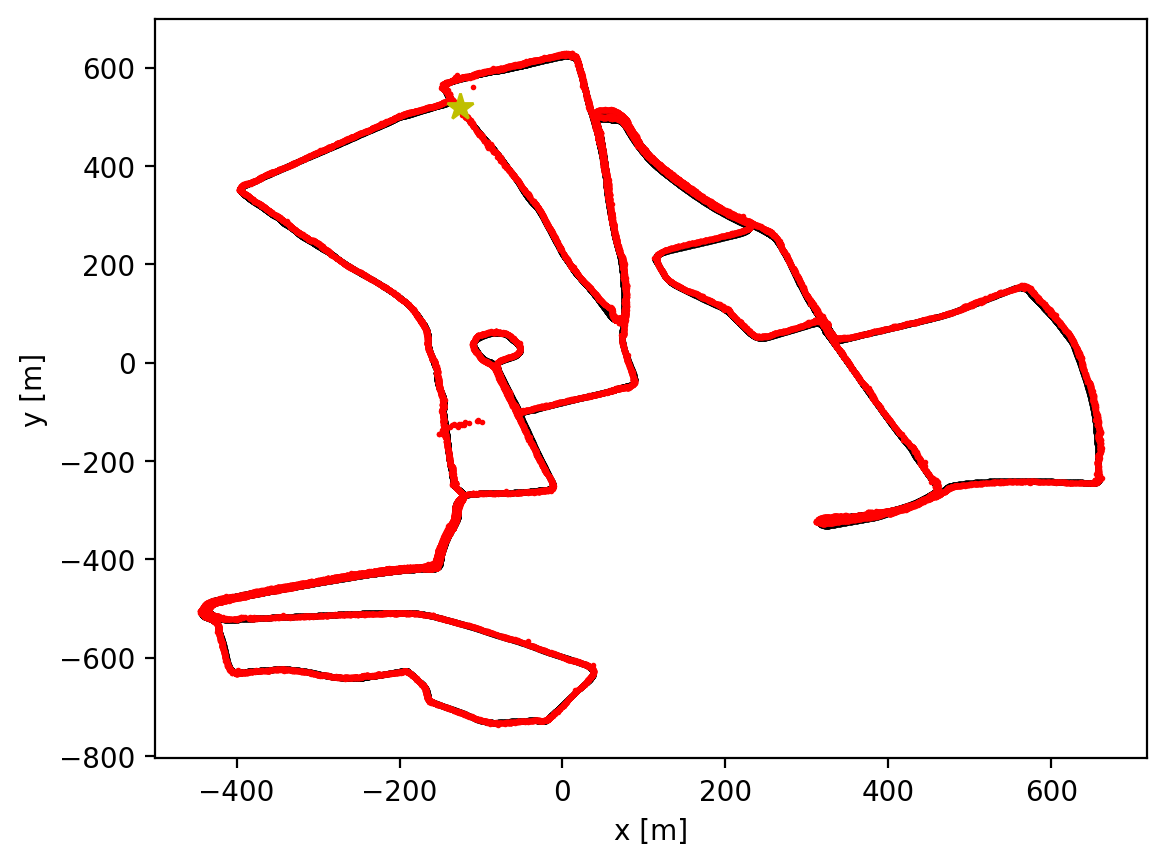};
      \caption{\footnotesize DiffLoc (4.03/\textcolor{softblue}{\textbf{0.70}})}
    \end{subfigure}\hfill
    \begin{subfigure}{0.24\textwidth}
        \centering
        \includegraphics[width=\textwidth]{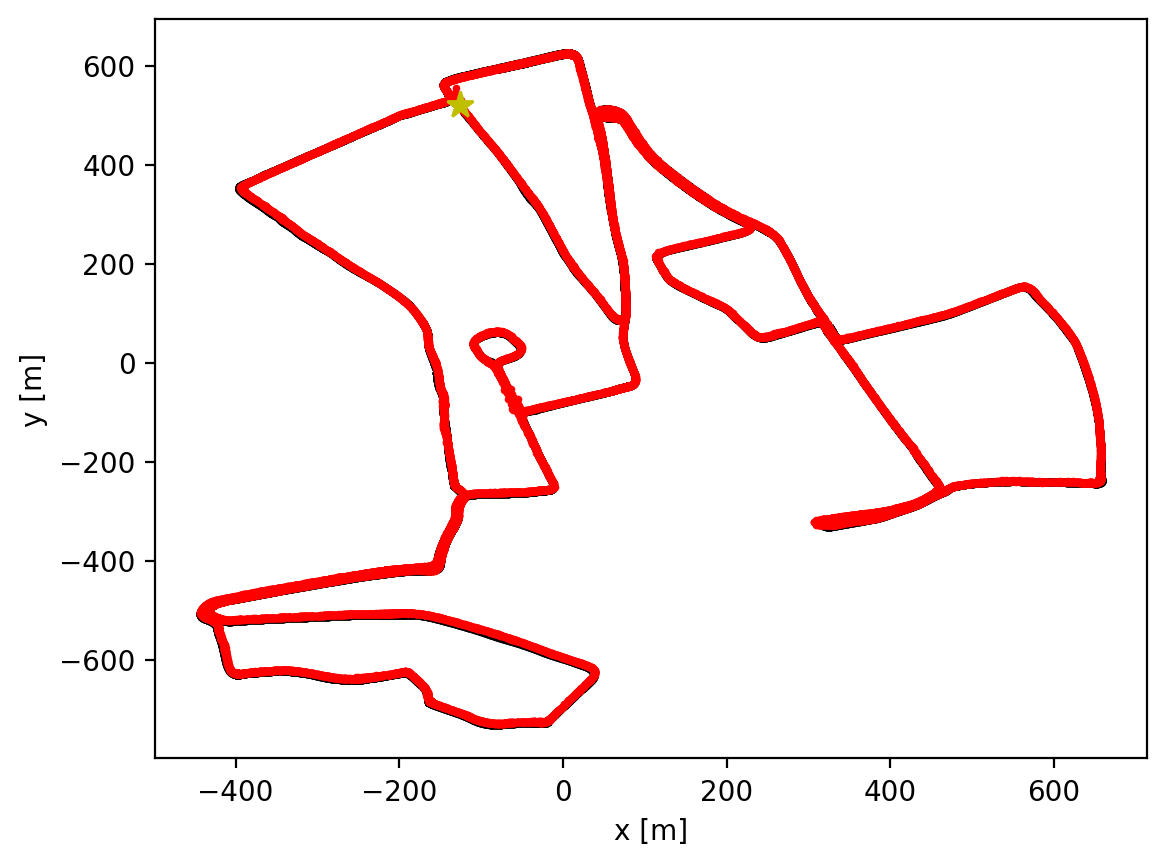}
        \caption{\footnotesize SGLoc (\textcolor{pired}{\textbf{3.37}}/1.89)}
    \end{subfigure}\hfill
    \begin{subfigure}{0.24\textwidth}
        \centering
        \includegraphics[width=\textwidth]{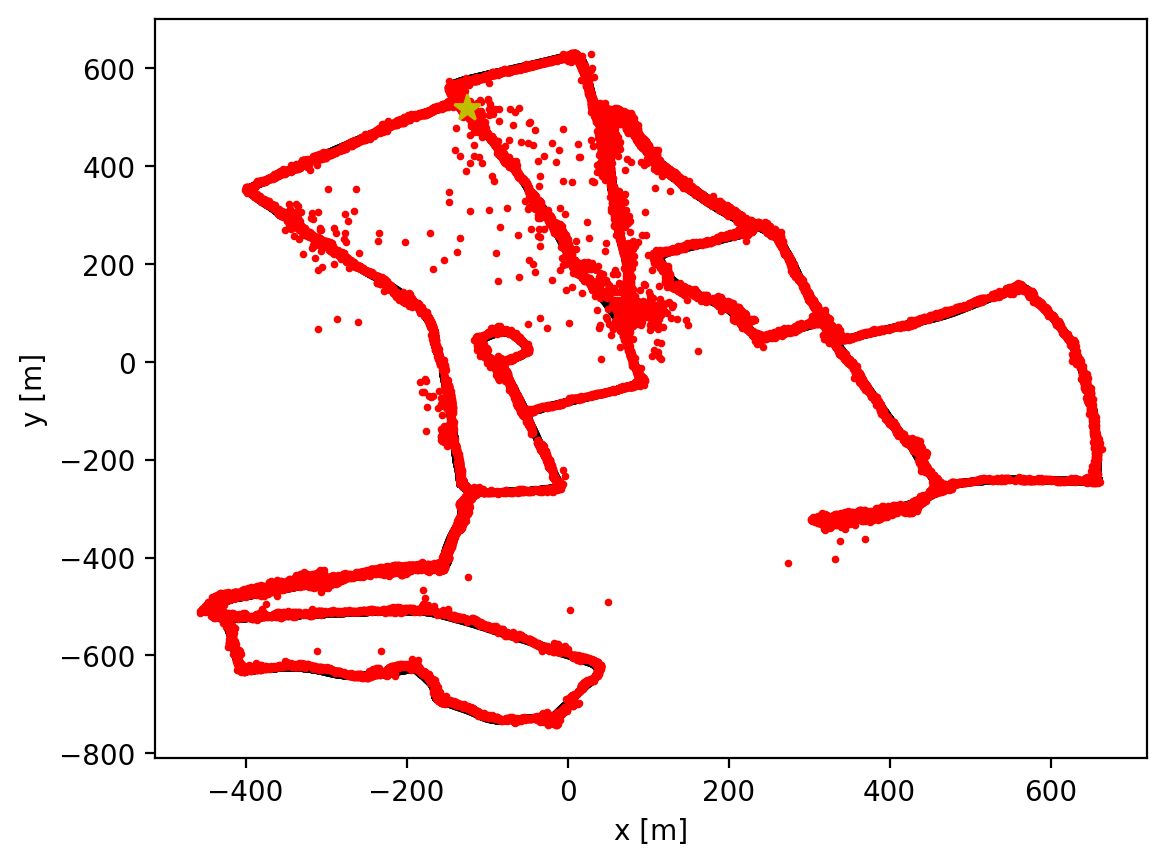}
        \caption{\footnotesize NIDALoc (6.68/1.26)}
    \end{subfigure}
    
    \par\bigskip 

    \begin{subfigure}{0.03\textwidth}
        \centering
        \raisebox{1.5cm}{\rotatebox{90}{\textbf{18-14-14-42}}} 
    \end{subfigure}
    \hfill
    \begin{subfigure}{0.24\textwidth}
      \centering
      \includegraphics[width=\linewidth]{oxford_veloc_18-14-14-42.png};
      \caption{\footnotesize \textcolor{pired}{\textbf{VeLoc(Ours)}} (\textcolor{softblue}{\textbf{2.66}}/\textcolor{pired}{\textbf{0.55}})}
    \end{subfigure}\hfill
    \begin{subfigure}{0.24\textwidth}
      \centering
      \includegraphics[width=\linewidth]{oxford_diffloc_18-14-14-42.png};
      \caption{\footnotesize DiffLoc (2.86/\textcolor{softblue}{\textbf{0.60}})}
    \end{subfigure}\hfill
    \begin{subfigure}{0.24\textwidth}
        \centering
        \includegraphics[width=\textwidth]{oxford_sgloc_18-14-14-42.png}
        \caption{\footnotesize SGLoc (\textcolor{pired}{\textbf{2.12}}/1.66)}
    \end{subfigure}\hfill
    \begin{subfigure}{0.24\textwidth}
        \centering
        \includegraphics[width=\textwidth]{oxford_nidaloc_18-14-14-42.png}
        \caption{\footnotesize NIDALoc (\textcolor{pired}{\textbf{4.80}}/1.18)}
    \end{subfigure}
    
    \par\bigskip 

\caption{\textbf{Visualization results on 4 different Oxford sequences (rows). }The first column indicates the sequence name.}
    \label{fig:oxford_results_5cols}
\end{figure}

\begin{figure}[p]
    \centering
    \begin{subfigure}{0.03\textwidth}
        \centering
        \raisebox{1.5cm}{\rotatebox{90}{\textbf{2012-02-12}}} 
    \end{subfigure}
    \hfill
    \begin{subfigure}{0.24\textwidth}
      \centering
      \includegraphics[width=\linewidth]{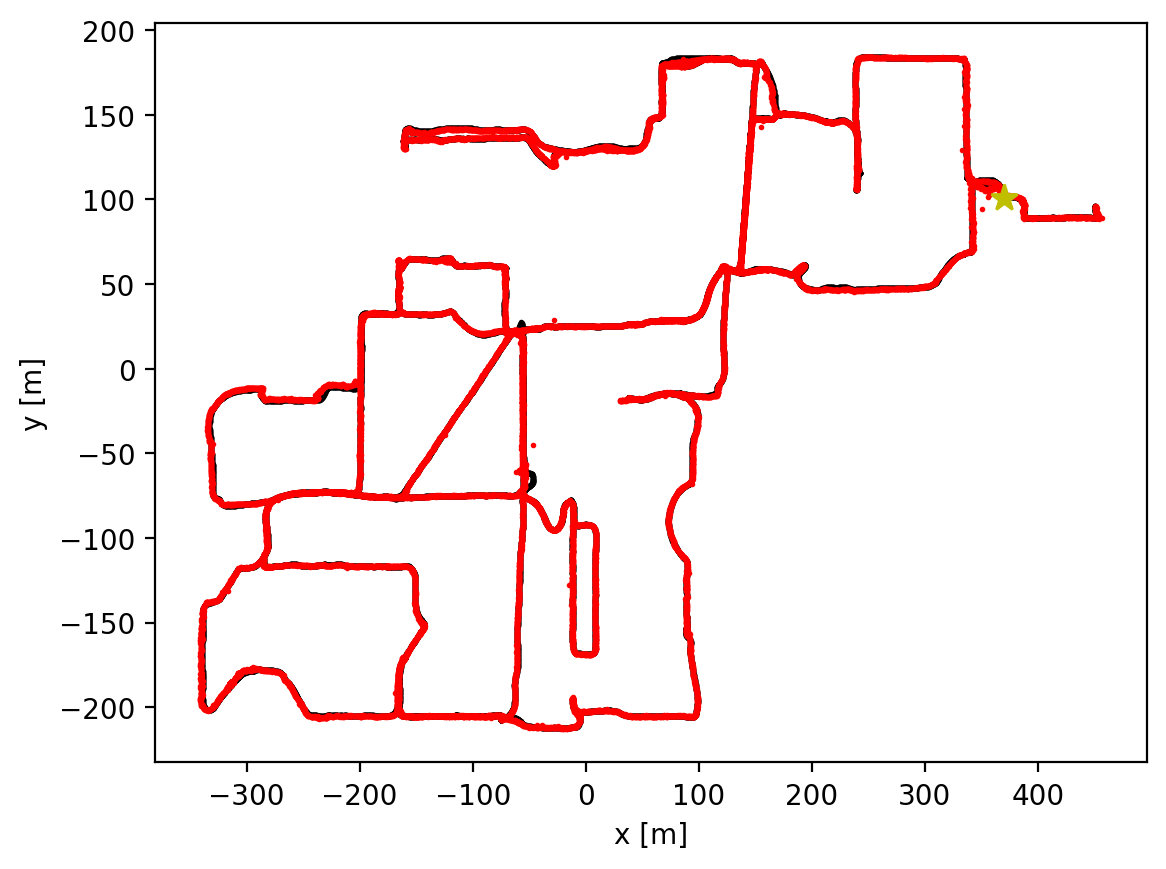};
      \caption{\footnotesize \textcolor{pired}{\textbf{VeLoc(Ours)}} (\textcolor{pired}{\textbf{0.82}}/\textcolor{softblue}{\textbf{2.44}})}
    \end{subfigure}\hfill
    \begin{subfigure}{0.24\textwidth}
      \centering
      \includegraphics[width=\linewidth]{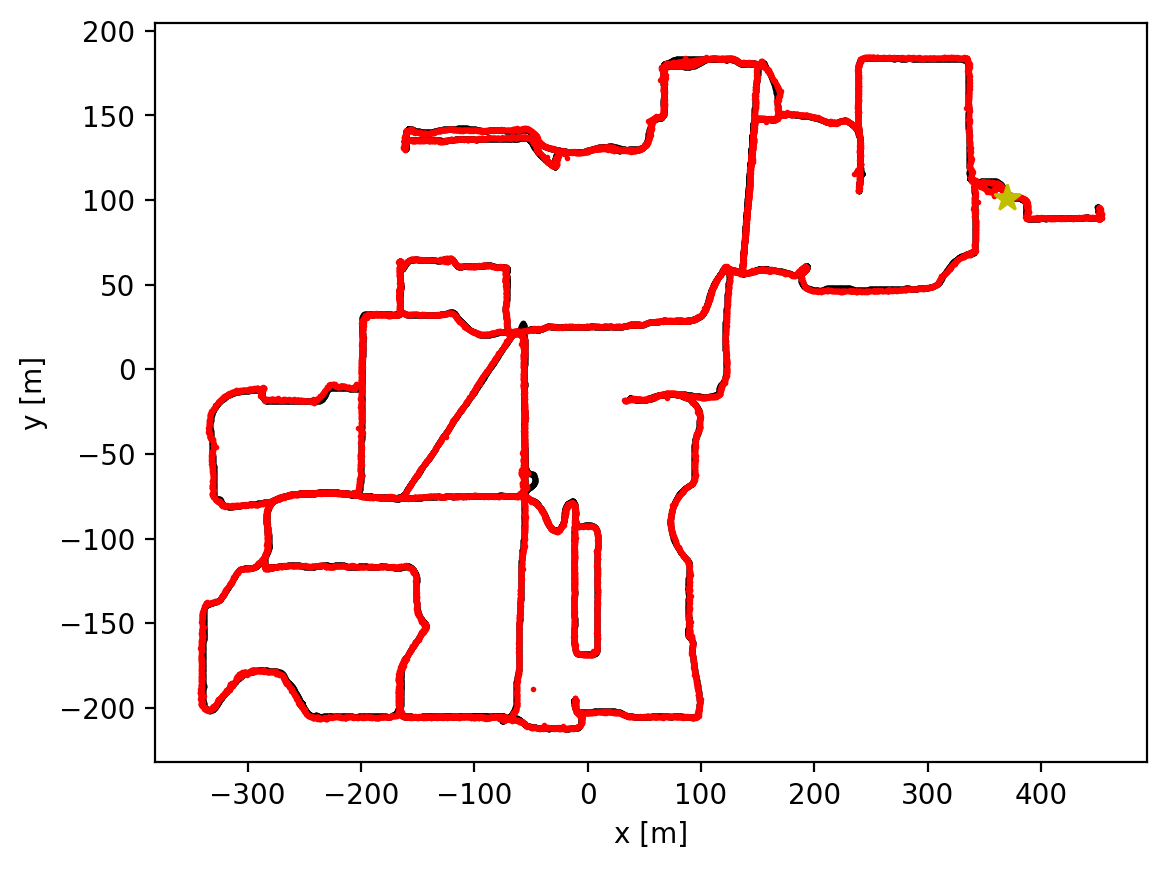};
      \caption{\footnotesize DiffLoc (\textcolor{softblue}{\textbf{0.99}}/\textcolor{pired}{\textbf{2.40}})}
    \end{subfigure}\hfill
    \begin{subfigure}{0.24\textwidth}
        \centering
        \includegraphics[width=\textwidth]{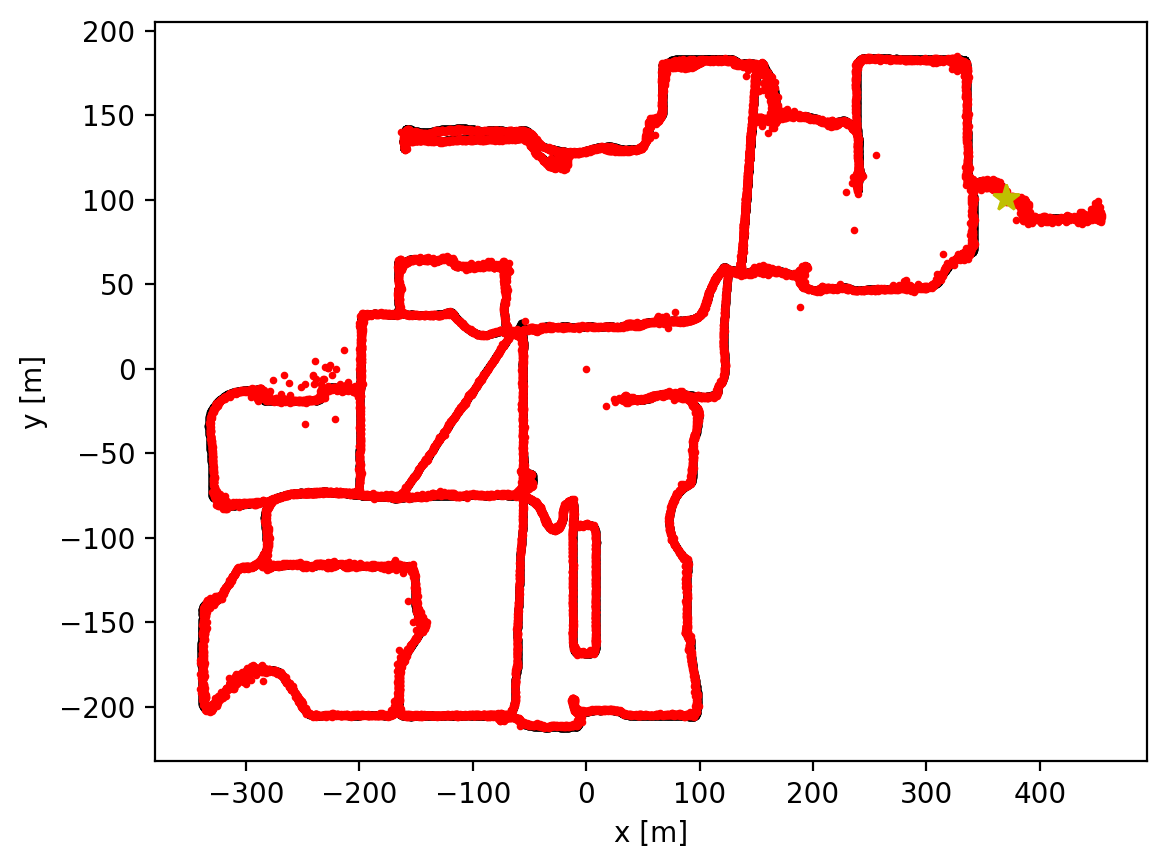}
        \caption{\footnotesize SGLoc (1.20/3.08)}
    \end{subfigure}\hfill
    \begin{subfigure}{0.24\textwidth}
        \centering
        \includegraphics[width=\textwidth]{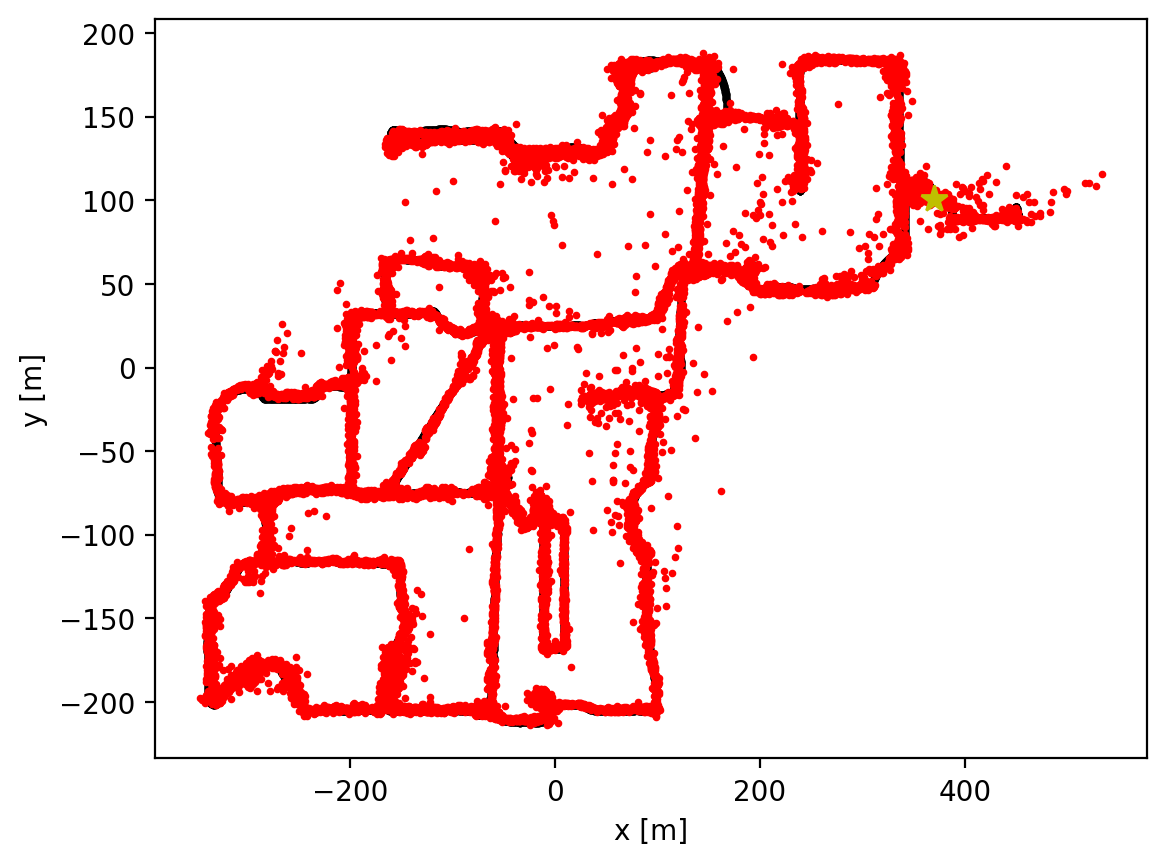}
        \caption{\footnotesize NIDALoc (4.48/3.59)}
    \end{subfigure}
    
    \par\bigskip 

    \begin{subfigure}{0.03\textwidth}
        \centering
        \raisebox{1.5cm}{\rotatebox{90}{\textbf{2012-02-19}}} 
    \end{subfigure}
    \hfill
    \begin{subfigure}{0.24\textwidth}
      \centering
      \includegraphics[width=\linewidth]{nclt_veloc_2012-02-19.png};
      \caption{\footnotesize \textcolor{pired}{\textbf{VeLoc(Ours)}} (\textcolor{pired}{\textbf{0.73}}/\textcolor{pired}{\textbf{2.12}})}
    \end{subfigure}\hfill
    \begin{subfigure}{0.24\textwidth}
      \centering
      \includegraphics[width=\linewidth]{nclt_diffloc_2012-02-19.png};
      \caption{\footnotesize DiffLoc (\textcolor{softblue}{\textbf{0.92}}/\textcolor{softblue}{\textbf{2.14}})}
    \end{subfigure}\hfill
    \begin{subfigure}{0.24\textwidth}
        \centering
        \includegraphics[width=\textwidth]{nclt_sgloc_2012-02-19_trajectory_1.4.png}
        \caption{\footnotesize SGLoc (1.20/3.05)}
    \end{subfigure}\hfill
    \begin{subfigure}{0.24\textwidth}
        \centering
        \includegraphics[width=\textwidth]{nclt_nidaloc_2012-02-19.png}
        \caption{\footnotesize NIDALoc (3.14/2.52)}
    \end{subfigure}
    
    \par\bigskip 

    \begin{subfigure}{0.03\textwidth}
        \centering
        \raisebox{1.5cm}{\rotatebox{90}{\textbf{2012-03-31}}} 
    \end{subfigure}
    \hfill
    \begin{subfigure}{0.24\textwidth}
      \centering
      \includegraphics[width=\linewidth]{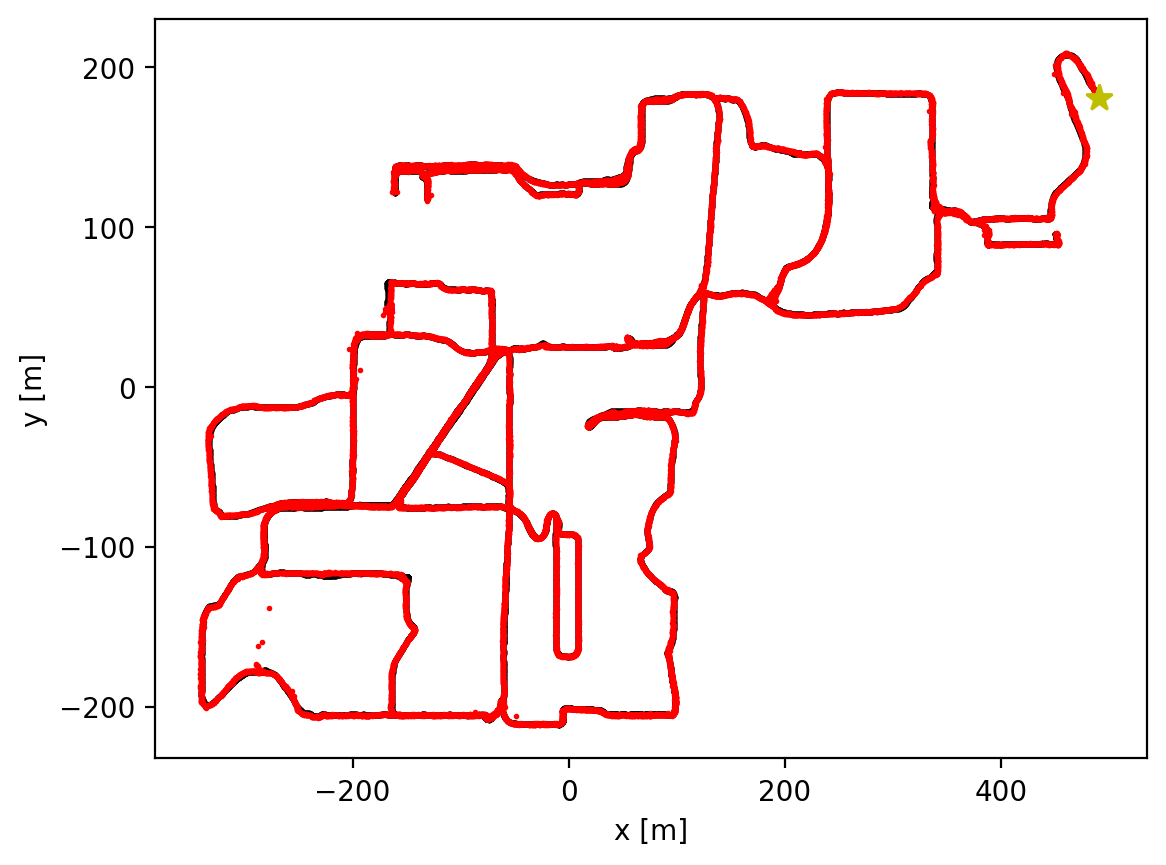};
      \caption{\footnotesize \textcolor{pired}{\textbf{VeLoc(Ours)}} (\textcolor{pired}{\textbf{0.77}}/\textcolor{pired}{\textbf{2.23}})}
    \end{subfigure}\hfill
    \begin{subfigure}{0.24\textwidth}
      \centering
      \includegraphics[width=\linewidth]{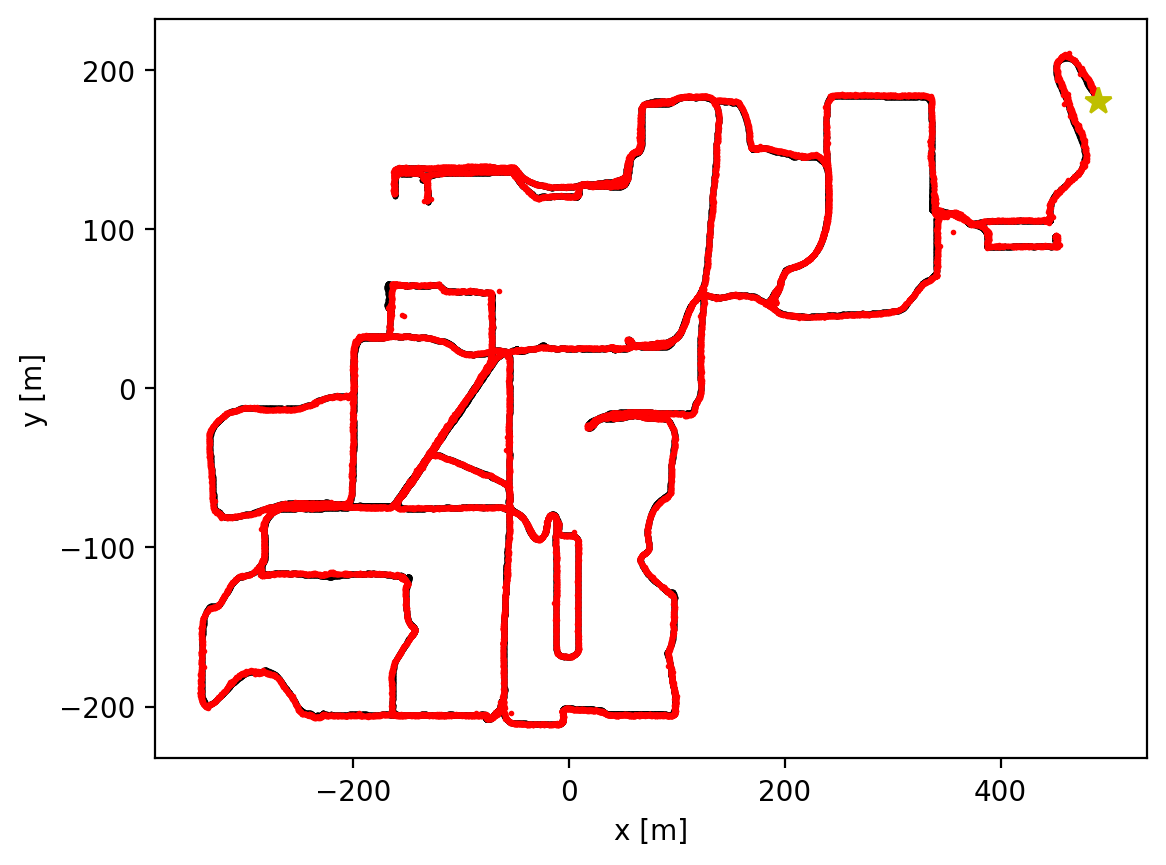};
      \caption{\footnotesize DiffLoc (\textcolor{softblue}{\textbf{0.98}}/\textcolor{softblue}{\textbf{2.27}})}
    \end{subfigure}\hfill
    \begin{subfigure}{0.24\textwidth}
        \centering
        \includegraphics[width=\textwidth]{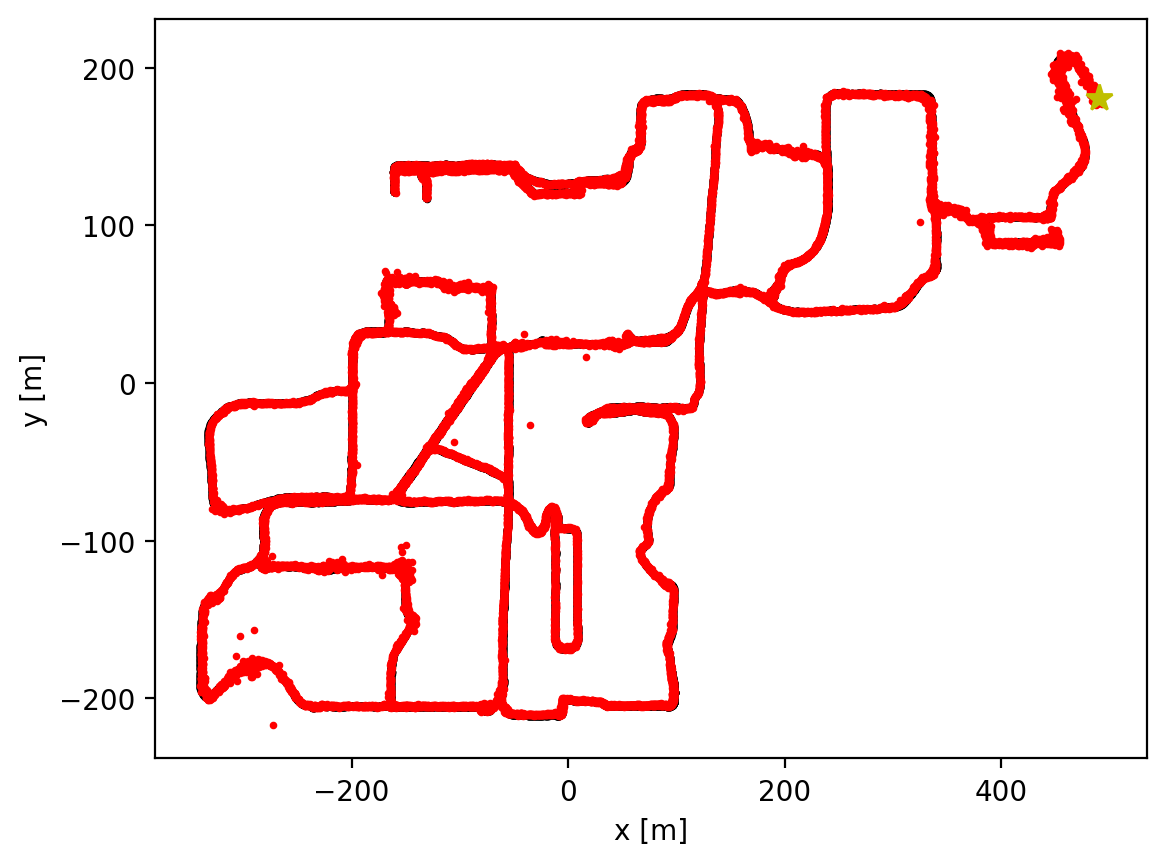}
        \caption{\footnotesize SGLoc (1.12/3.28)}
    \end{subfigure}\hfill
    \begin{subfigure}{0.24\textwidth}
        \centering
        \includegraphics[width=\textwidth]{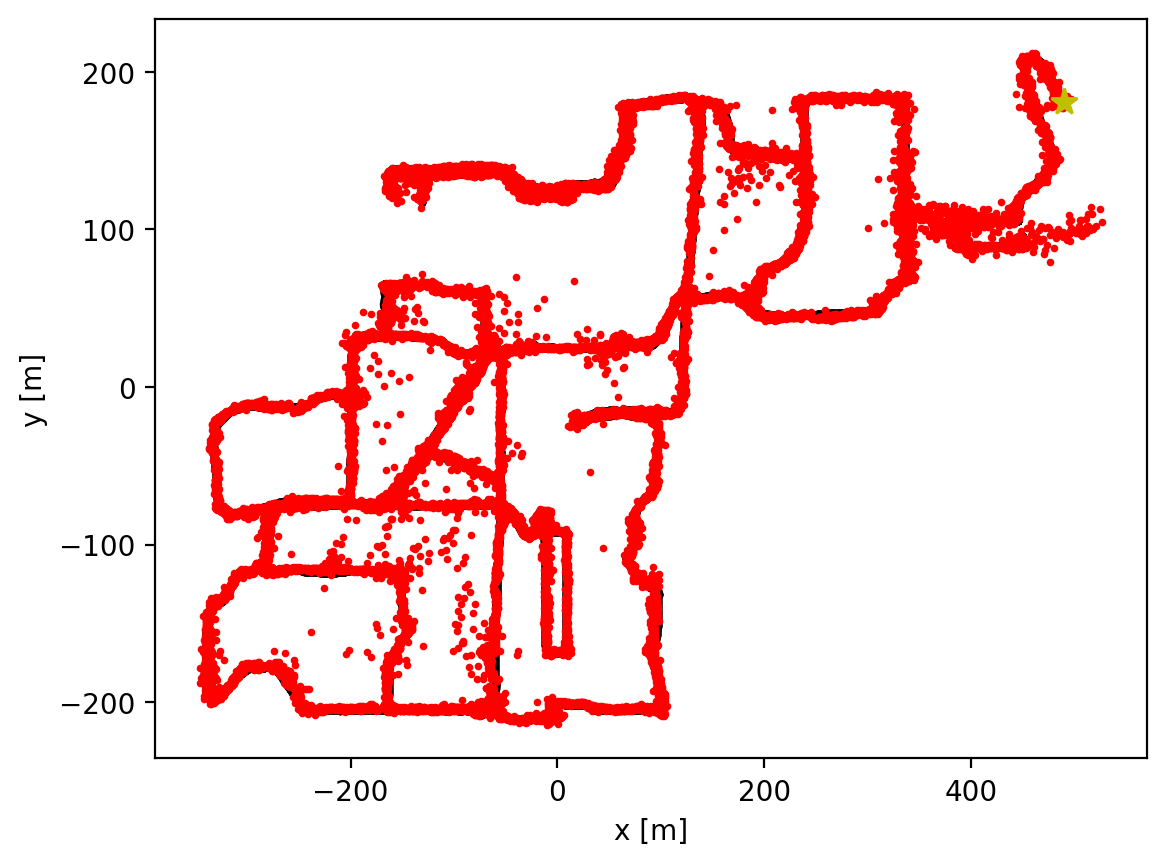}
        \caption{\footnotesize NIDALoc (3.67/3.46)}
    \end{subfigure}
    
    \par\bigskip 

    \begin{subfigure}{0.03\textwidth}
        \centering
        \raisebox{1.5cm}{\rotatebox{90}{\textbf{2012-05-26}}} 
    \end{subfigure}
    \hfill
    \begin{subfigure}{0.24\textwidth}
      \centering
      \includegraphics[width=\linewidth]{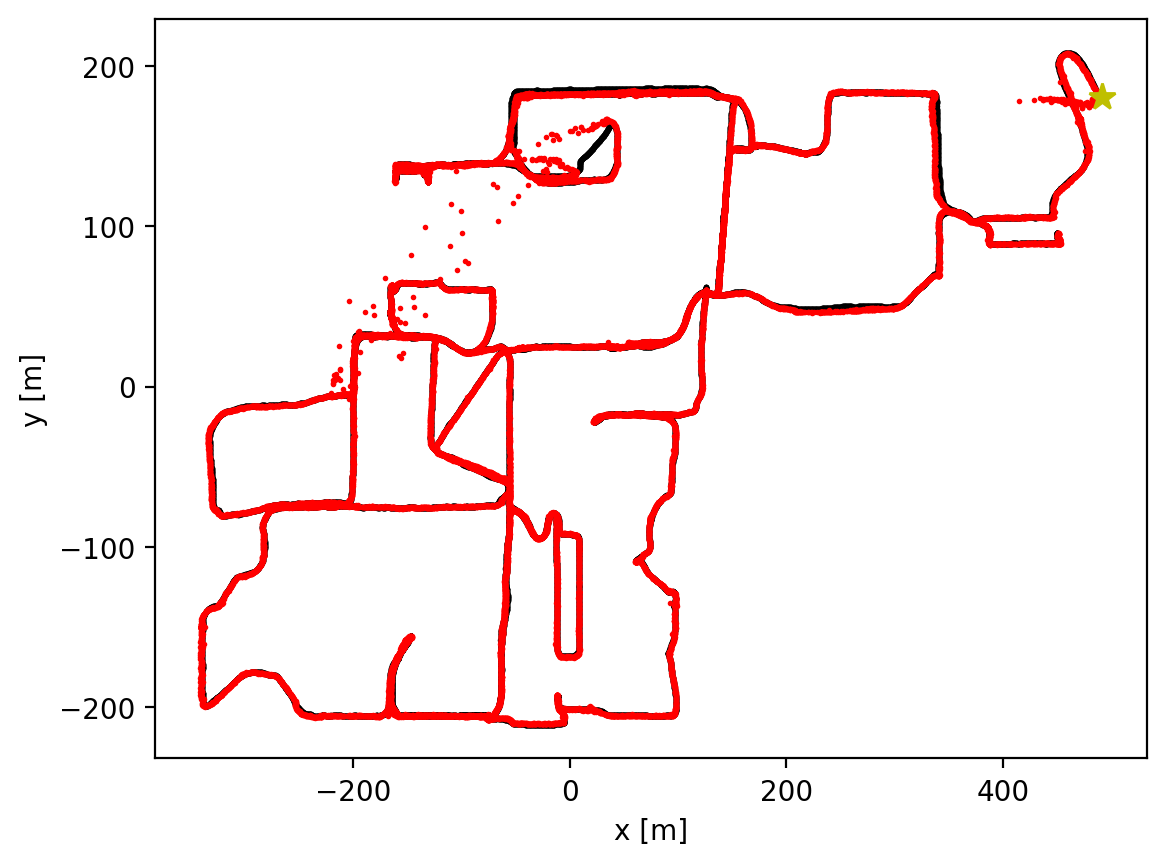};
      \caption{\footnotesize \textcolor{pired}{\textbf{VeLoc(Ours)}} (\textcolor{pired}{\textbf{1.78}}/\textcolor{pired}{\textbf{2.39}})}
    \end{subfigure}\hfill
    \begin{subfigure}{0.24\textwidth}
      \centering
      \includegraphics[width=\linewidth]{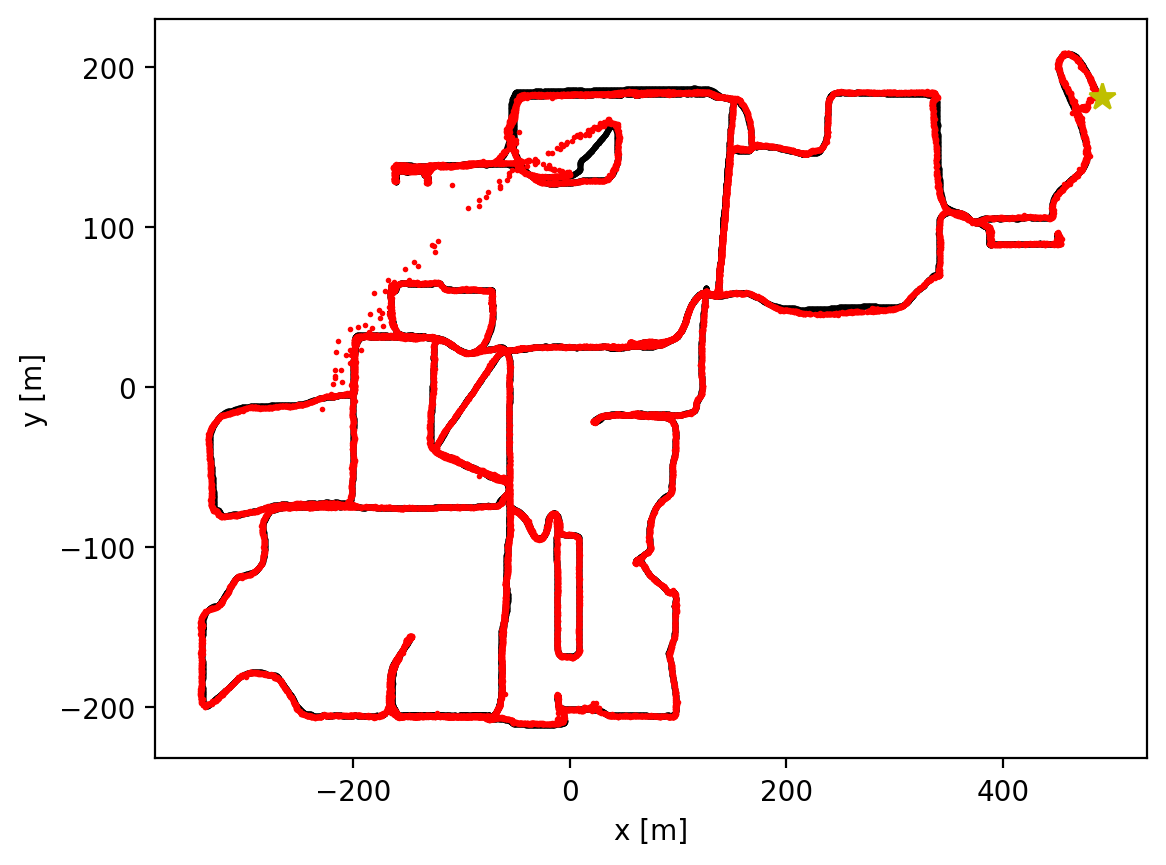};
      \caption{\footnotesize DiffLoc (\textcolor{softblue}{\textbf{1.88}}/\textcolor{softblue}{\textbf{2.43}})}
    \end{subfigure}\hfill
    \begin{subfigure}{0.24\textwidth}
        \centering
        \includegraphics[width=\textwidth]{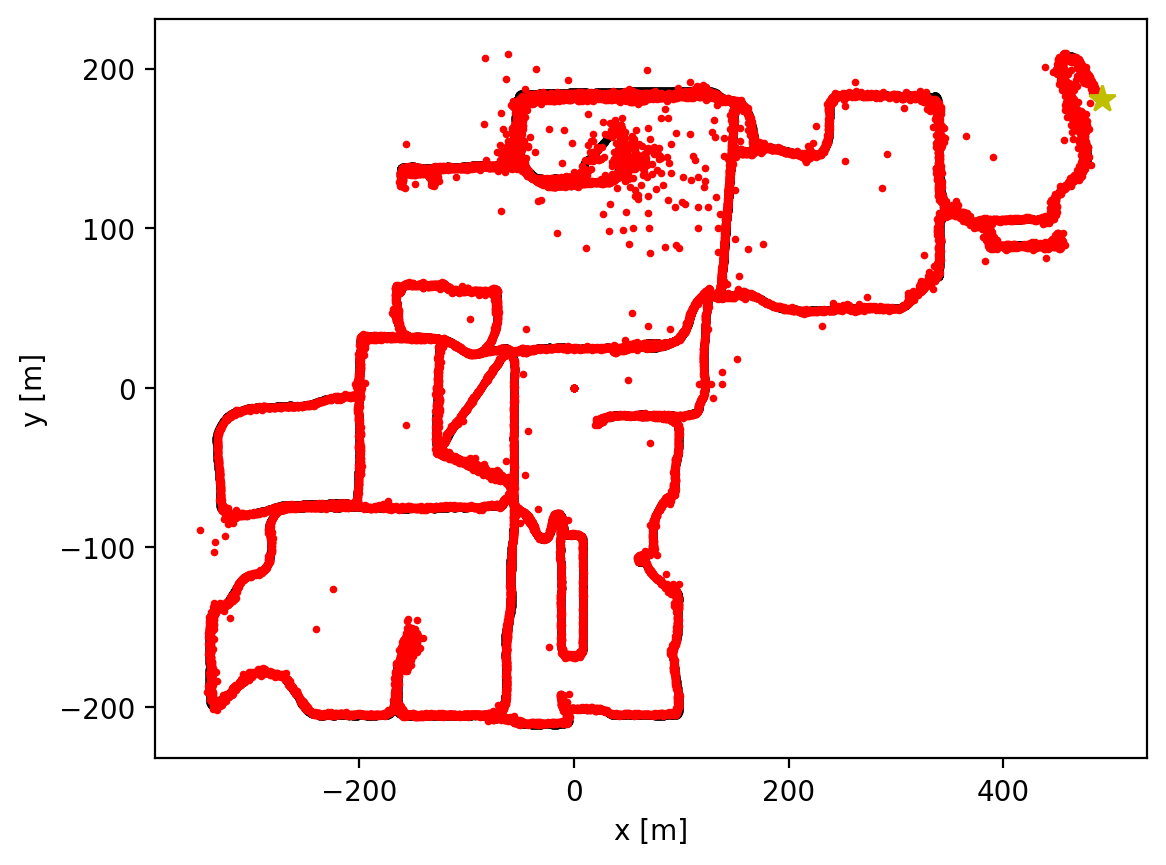}
        \caption{\footnotesize SGLoc (3.81/4.74)}
    \end{subfigure}\hfill
    \begin{subfigure}{0.24\textwidth}
        \centering
        \includegraphics[width=\textwidth]{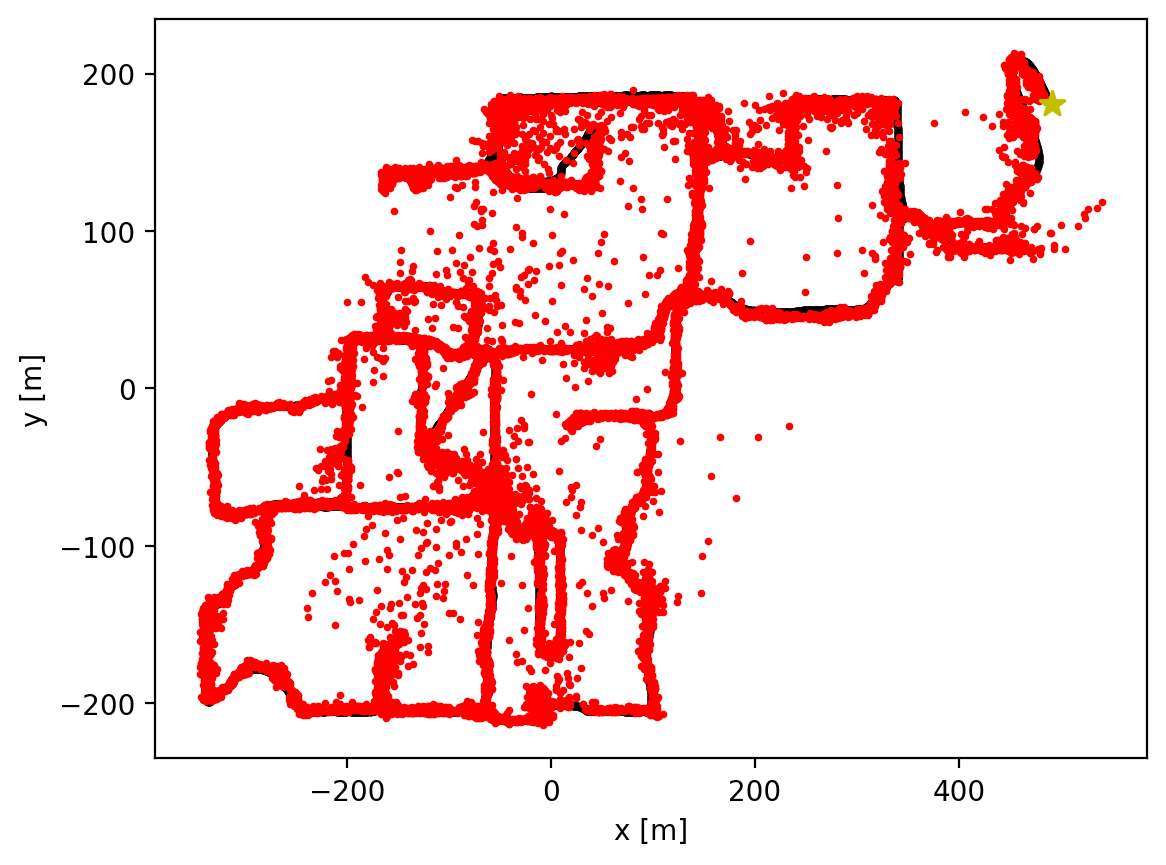}
        \caption{\footnotesize NIDALoc (6.60/4.56)}
    \end{subfigure}
    
    \par\bigskip 

    \caption{\textbf{Visualization results on 4 different NCLT sequences (rows). }The first column indicates the sequence name.}
    \label{fig:nclt_results_5cols}
\end{figure}

We show more visualization results of NIDALoc, DiffLoc, SGLoc, and the proposed VeLoc in \cref{fig:oxford_results_5cols} and \cref{fig:nclt_results_5cols} on the Oxford and NCLT datasets, respectively. 
It is important to note that on certain trajectories, VeLoc fails to achieve the best performance.
However, our method achieves the optimal balance when considering the overall latency and accuracy.

\clearpage

\clearpage

\end{document}